\pdfoutput=1
\documentclass[10pt,twocolumn,letterpaper]{article}

\usepackage[pagenumbers]{cvpr}

\usepackage{colortbl}
\newcommand{\method}{REEL}

\usepackage{multirow}
\usepackage{placeins}
\usepackage{float}
\usepackage{needspace}
\usepackage{booktabs}

\makeatletter
\newcommand{\TableCaptionType}{\def\@captype{table}\captionsetup{hypcap=false}}
\makeatother

\newcommand{\scorechange}[2]{%
  \begingroup
  \setbox0=\hbox{#1}%
  \setbox2=\hbox{\scriptsize (#2)}%
  \dimen0=\wd0
  \ifdim\wd2>\dimen0 \dimen0=\wd2\fi
  \setbox4=\hbox{\parbox[c]{\dimen0}{\centering #1\\[-1pt]{\scriptsize (#2)}}}%
  \raisebox{0pt}[\dimexpr\ht4+0.7pt\relax][\dimexpr\dp4+0.7pt\relax]{\copy4}%
  \endgroup
}

\definecolor{cvprblue}{rgb}{0.21,0.49,0.74}
\usepackage[pagebackref,breaklinks,colorlinks,allcolors=cvprblue]{hyperref}

\def\confName{CVPR}
\def\confYear{2027}

\title{REEL: Learning a Video Retriever to Match Event Order and Local Content}

\author{Seonwoo Choi$^{1*}$ \quad Dong-Hee Kim$^{1*}$ \quad Juyeon Ko$^{2}$ \quad Youngju Choi$^{2}$\\
Il Hyeon Mun$^{2}$ \quad Hyunwoo J. Kim$^{3}$ \quad Donghyun Kim$^{1\dagger}$\\[0.4em]
$^{1}$Korea University \qquad $^{2}$KT \qquad $^{3}$KAIST
}

\begin{document}
\twocolumn[{%
\renewcommand\twocolumn[1][]{#1}%
\maketitle
\begin{center}
\centering
\captionsetup{type=figure}
\includegraphics[width=\textwidth]{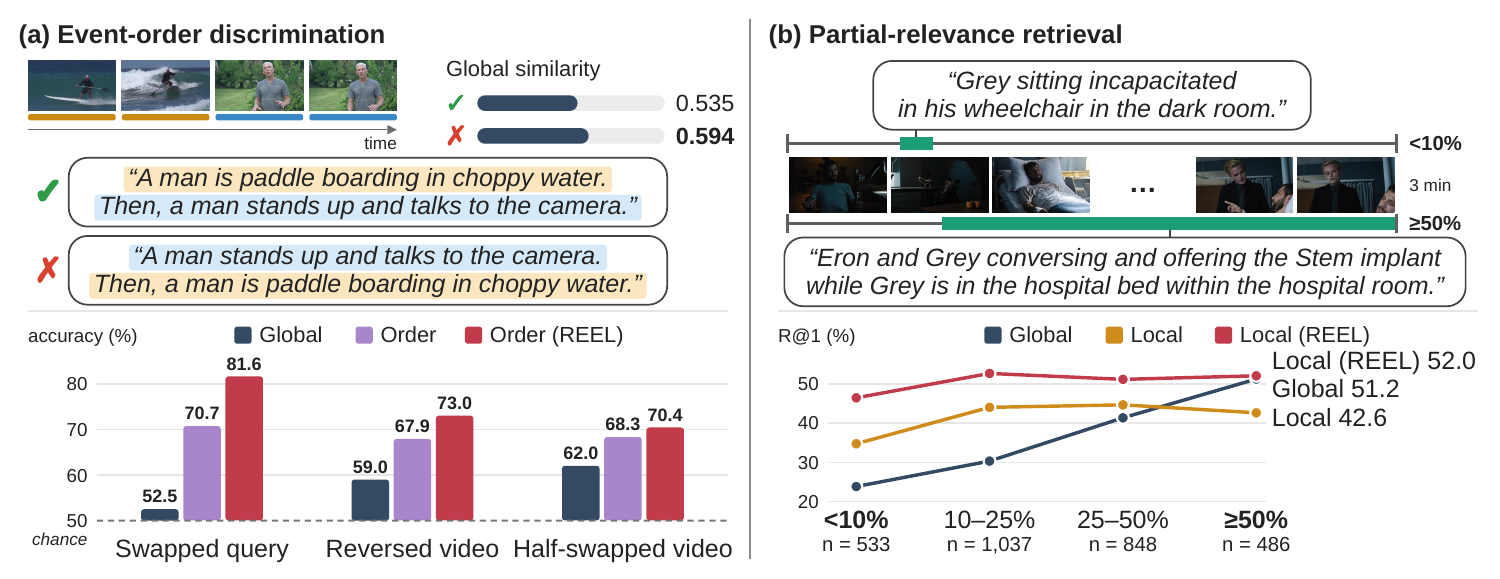}\par\vspace{-10pt}
\captionof{figure}{
Two challenging scenarios in text-video retrieval. (a) \textbf{Event-order discrimination:} The example compares the correct description with one that swaps its two events for the same video. Order similarity between query token and video segment representations improves event-order discrimination over global similarity (\cref{sec:diag_order}).  (b) \textbf{Partial-relevance retrieval:} Queries may describe only local content, rendering them partially relevant to a video. Local similarity between the query global embedding and video segment representations improves chunk retrieval for low-coverage queries, while global similarity remains useful at higher coverage (\cref{sec:diag_partial}). Order (Ours) and Local (Ours) compute the same similarities with our trained embedder.
}
\label{fig:diagnosis}
\end{center}%
}]
\begingroup
\renewcommand\thefootnote{}%
\footnotetext{$^{*}$Equal contribution.}%
\footnotetext{$^{\dagger}$Corresponding author: \texttt{d\_kim@korea.ac.kr}}%
\endgroup
\begin{abstract}
A video search query may specify the order of events or describe only local content, rendering it partially relevant to a video.
Embedding models built on multimodal large language models (MLLM embedders) compress each query and video into a single global embedding, typically the hidden state at a designated token, and rank videos by the cosine similarity between these embeddings (global similarity).
Our diagnosis shows that global similarity struggles with event-order discrimination and partial-relevance retrieval, whereas order and local similarity computed from query token and video segment representations of the same embedder complement it.
We propose \method{} (REtrieval with Event order and Local content), which trains the embedder to strengthen local similarity, sharpen order similarity with negative queries that reorder the same events, and keep the distribution of global similarity close to that of the original embedder.
Lightweight adaptive similarity fusion then combines them according to the query and its candidate videos.
For WeMM-Embedding-2B, \method{} improves event-order discrimination by up to 19.2 on VideoComp and partial-relevance retrieval by 10.7 in downstream CoM$^2$ temporal grounding mIoU, with consistent gains across different backbones and model sizes.
\end{abstract}
    
\section{Introduction}
\label{sec:intro}

Video retrieval connects natural-language requests to relevant visual evidence, from short clips to moments within long movies.
A query may specify event order~\cite{bagad2023tact,kim2025videocomp} or describe only local content, rendering it partially relevant to a video~\cite{dong2022prvr}.
In \cref{fig:diagnosis}a, a query about a man paddleboarding and then talking to the camera specifies the order of events.
Swapping the two events in the query changes the requested sequence while preserving the event content and keeping the video unchanged.
Ignoring event order can make a video appear relevant even when its events unfold in the wrong sequence.
In \cref{fig:diagnosis}b, a query about a person sitting in a wheelchair describes less than 10\% of a video.
Ignoring partial relevance can cause a retriever to miss a relevant video when only a brief moment matches the query, leaving that evidence unavailable to downstream video RAG~\cite{kim2026movierag}.

We study embedding models built on multimodal large language models (MLLMs) that use the hidden state at a designated token position (\eg the \texttt{<embedding>} token) as a global embedding for each input.
These models~\cite{li2026qwen3vl,guo2026gve,zhou2026wemm,kong2025unite,liu2025lamra,tzachor2026vidvec} rank videos by \emph{global similarity}, the cosine similarity between query and video global embeddings.
Prior work addresses event order through targeted supervision~\cite{bagad2023tact,bagad2026tara} and partial relevance through multi-scale matching~\cite{dong2022prvr,li2026dreamprvr}.
However, each targets only one of the two cases.
Other work~\cite{zhang2026smart} shows that the non-pooled hidden states of single-vector embedders can support fine-grained matching through late interaction.
This matching, however, selects the most similar video token for each query token independently, regardless of the order in which the matched content occurs.

Our diagnostics show that global similarity struggles with both event-order discrimination and partial-relevance retrieval (\cref{sec:diagnosis}).
In \cref{fig:diagnosis}a, global similarity prefers the correct query in only 52.5\% of swapped-query pairs, whereas \emph{order similarity} between query token and video segment representations reaches 70.7\%.
In \cref{fig:diagnosis}b, global R@1 falls from 51.2\% to 23.8\% when a query covers less than 10\% of a video, whereas \emph{local similarity} between the query global embedding and video segment representations raises it to 34.7\%.
Each similarity suits a different case: global similarity remains stronger when a query covers most of a video, local similarity when the query is only partially relevant, and only order similarity explicitly checks whether matched events occur in the requested order.
Thus, no single similarity suffices for all queries, which motivates combining the three.
Yet the original embedder's retrieval objective supervises only global similarity, leaving local and order similarity without explicit supervision.
Moreover, this objective typically uses unrelated videos as negatives, which can be rejected by content alone and thus provide little incentive to capture event order.
Training should therefore strengthen local and order similarity.

We propose \method{} (REtrieval with Event order and Local content), which trains an MLLM embedder to strengthen local and order similarity (\cref{sec:method}).
During training, local similarity shares the retrieval objective of global similarity, and order similarity learns from negative queries that reorder the same events (\cref{sec:method_training}).
Because fine-tuning can degrade the general retrieval accuracy of global similarity, we also keep its distribution over candidate videos close to that of the original embedder.
\method{} then adaptively combines the three similarities for each query.
Lightweight adaptive similarity fusion weights them from simple features of the query and its candidate videos, such as query length and the number of video segments, yielding a \emph{fused similarity}.

Experiments with WeMM-Embedding-2B~\cite{zhou2026wemm} show gains in both event-order discrimination and partial-relevance retrieval.
Relative to the original embedder, \method{} improves VideoComp-ANet and VideoComp-YC2~\cite{kim2025videocomp} by 17.1 and 19.2, respectively.
Partial-relevance retrieval with \method{} also improves downstream performance, increasing CoM$^2$~\cite{kim2026com2} temporal grounding mIoU by 10.7 and QA accuracy on MovieStory101~\cite{he2024storyteller} and LVBench~\cite{wang2025lvbench} by 5.5 and 2.2, respectively.
These gains hold across different backbones and model sizes.

In summary, our contributions are as follows:
\begin{itemize}
  \item We show that global similarity in MLLM embedders struggles with event-order discrimination and partial-relevance retrieval, whereas local and order similarity complement it.
  \item We propose \method{}, which trains the embedder to strengthen local and order similarity while regularizing the distribution of global similarity toward the original embedder, and combines the three similarities through lightweight adaptive similarity fusion.
  \item We demonstrate gains in event-order discrimination and in partial-relevance retrieval and its downstream temporal grounding and QA, across different backbones and model sizes, with ablations on each training loss and the fusion.
\end{itemize}
\section{Related Work}
\label{sec:related}

\paragraph{Retrieval with multimodal large language models.}
Multimodal large language models (MLLMs) have recently been adopted as retrieval embedders, independently encoding queries and candidate videos into a shared representation space for similarity search~\cite{li2026qwen3vl,guo2026gve,zhou2026wemm,kong2025unite,liu2025lamra,tzachor2026vidvec}.
Typically, each video or text query is represented by a single global embedding obtained through token pooling or from the hidden state at a designated token position (\eg the \texttt{<embedding>} token~\cite{zhou2026wemm}).
Other work~\cite{zhang2026smart} shows that non-pooled hidden states from these embedders also support fine-grained matching through late interaction.
However, their use for queries that specify event order or describe only local content remains underexplored.
To address this gap, we compute order and local similarity from hidden states for event-order discrimination and partial-relevance retrieval.

\paragraph{Understanding event order in video-text retrieval.}
Temporal event understanding in video-text retrieval requires distinguishing videos or descriptions that differ in event order or action direction despite sharing similar semantic content.
Evaluation benchmarks probe these distinctions: VideoComp and TemporalBench~\cite{kim2025videocomp,cai2024temporalbench} assess fine-grained temporal distinctions in video-text matching, while Chirality in Action~\cite{bagad2025lift} evaluates temporally opposite actions.
To improve these capabilities, prior work~\cite{bagad2023tact,kim2025videocomp,sethuramantv2026vitalx,bagad2026tara} trains with temporal hard negatives, such as reordered events, reversed or concatenated clips, and opposite actions, and learns temporal distinctions within a single global embedding.
Another line of work uses explicit sequence alignment: TempCLR~\cite{yang2023tempclr} applies dynamic time warping to clip and sentence sequences with a contrastive objective and uses the alignment distance for paragraph-to-video retrieval, Norton~\cite{lin2024norton} also evaluates alignment-based paragraph retrieval, and VT-TWINS~\cite{ko2022vttwins} and Drop-DTW~\cite{dvornik2021dropdtw} relax the alignment for weak or noisy correspondences.
These approaches either encode event order within a single global embedding or align sentence-level units, which requires splitting the query into sentences.
Within an MLLM embedder, we instead apply similar order supervision to a separate order similarity that matches query tokens to video segments in temporal order without sentence splitting.

\paragraph{Retrieving videos from partially relevant queries.}
Partially relevant video retrieval (PRVR) addresses queries that describe only a moment within an untrimmed video.
MS-SL~\cite{dong2022prvr} learns clip- and frame-scale similarities under a multiple-instance formulation, while HLFormer~\cite{li2025hlformer} and DreamPRVR~\cite{li2026dreamprvr} develop hierarchical and context-aware representations.
ITA~\cite{seong2026ita} adapts CLIP for temporal frame matching, while TF-PRVR~\cite{kim2026tfprvr} constructs adaptive multi-scale representations from frozen features.
Long-video retrieval faces the same setting when long videos are divided into chunks or scenes, each indexed by a single embedding, so that a query typically describes only part of a retrieval unit~\cite{kim2026movierag}.
However, PRVR models are specialized for partially relevant queries.
Movie RAG~\cite{kim2026movierag} relies on a fixed global embedding, which struggles with such queries.
We instead learn local similarity within an MLLM embedder and combine it with global similarity, which remains useful when a query covers most of a video.
\begin{figure*}[t]
\centering
\includegraphics[width=\textwidth]{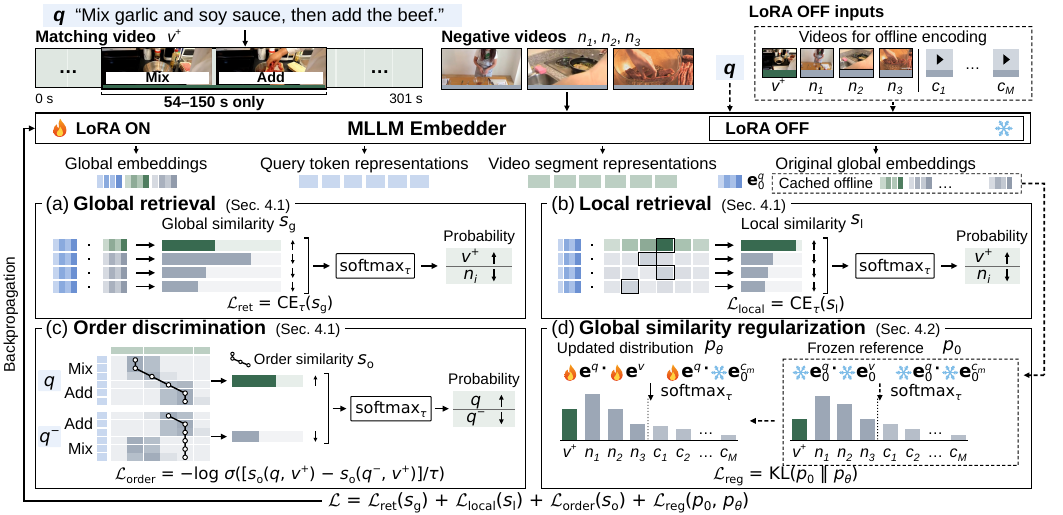}\par\vspace{-5pt}
\caption{Overview of \method{} training. With LoRA enabled, the MLLM embedder produces global embeddings, query token representations, and video segment representations in a single forward pass. (a, b) Retrieval objectives train global and local similarity to rank the matching video $v^{+}$ above negative videos $n_i$. (c) The order objective trains order similarity to prefer the query $q$ over a negative query $q^{-}$ that reorders its events. (d) Global similarity regularization keeps the distribution $p_\theta$ of global similarity close to the reference distribution $p_0$ of the original embedder, obtained with LoRA disabled and cached offline for additional videos $c_m$. Dashed paths indicate computations without gradients.}
\label{fig:method}
\vspace{-14pt}
\end{figure*}

\section{Do Global MLLM Embeddings Capture Event Order and Local Content?}
\label{sec:diagnosis}

MLLM embedders typically represent each video or text query with a single global embedding obtained through token pooling or from the hidden state at a designated token position.
A query, however, may specify the order of multiple events or describe only local content of a video.
We examine whether global embeddings capture event order and local content in text-to-video retrieval, and whether information missing from the global embedding remains accessible in the embedder's hidden states.
We use WeMM-Embedding-2B as the primary embedder and first evaluate each similarity with the original embedder, before comparing it with the embedder trained with \method{} (\cref{sec:method}).

\subsection{Representations and Similarities}
\label{sec:diag_setup}
\label{sec:method_repr}
\label{sec:method_scores}

\paragraph{Representations.}
We obtain the global embedding of each input with the backbone's native extraction rule, using the final hidden state at the \texttt{<embedding>} token for WeMM.
We denote the $\ell_2$-normalized global embeddings of a query $q$ and a video $v$ by $\mathbf{e}^{q}$ and $\mathbf{e}^{v}$.
From the same forward pass, we derive video segment and query token representations from the last-layer hidden states.
Let $\mathbf{h}^{v}_1, \dots, \mathbf{h}^{v}_N$ be the last-layer hidden states at the $N$ video token positions of $v$.
We divide the temporal positions into $K$ contiguous bins of equal size and pool all spatial video token hidden states within each bin.
Writing $\mathcal{B}_k$ for the token indices in bin $k$, we define the normalized pooled state $\mathbf{u}_k^v$ and the video segment representation $\mathbf{r}^{v}_k$ as
\begin{equation}
\begin{aligned}
  \mathbf{u}_k^v &= \operatorname{norm}\Big( \frac{1}{|\mathcal{B}_k|} \sum_{j \in \mathcal{B}_k} \mathbf{h}^{v}_j \Big), \\
  \mathbf{r}^{v}_k &= \operatorname{norm}(\mathbf{u}_k^v - \boldsymbol{\mu}^{v}),
\end{aligned}
  \label{eq:segment}
\end{equation}
where $\operatorname{norm}(\cdot)$ is $\ell_2$ normalization and $\boldsymbol{\mu}^{v}$ is the mean of normalized pooled segment states computed with the same embedder on training data.
The representations $\mathbf{r}^{v}_1, \dots, \mathbf{r}^{v}_K$ follow the video's temporal order, and $K$ is chosen according to the input sampling density.
For the query, let $\mathbf{h}^{q}_i$ denote the last-layer hidden state of its $i$-th token, excluding instruction and template tokens.
Using the corresponding training-data mean $\boldsymbol{\mu}^{q}$ of these hidden states, we define the query token representations
\begin{equation}
  \mathbf{t}^{q}_i = \operatorname{norm}(\mathbf{h}^{q}_i - \boldsymbol{\mu}^{q}), \qquad i = 1, \dots, n,
  \label{eq:query_tokens}
\end{equation}
where $n$ is the number of query tokens.

\paragraph{Similarities.}
\emph{Global similarity} is the cosine similarity between the query global embedding ($\mathbf{e}^{q}$) and the video global embedding ($\mathbf{e}^{v}$), which reflects the gist of the whole video:
\begin{equation}
  s_\mathrm{g}(q, v) = (\mathbf{e}^{q})^\top \mathbf{e}^{v}.
  \label{eq:global}
\end{equation}
\emph{Local similarity} keeps the video segment representation ($\mathbf{r}^{v}_k$) that best matches the query global embedding ($\mathbf{e}^{q}$), targeting queries that describe only local content:
\begin{equation}
  s_\mathrm{l}(q, v) = \max_{k} (\mathbf{e}^{q})^\top \mathbf{r}^{v}_k.
  \label{eq:local}
\end{equation}
\emph{Order similarity} matches the query token representations ($\mathbf{t}^{q}_i$) to the video segment representations ($\mathbf{r}^{v}_k$) in temporal order:
\begin{equation}
  s_\mathrm{o}(q, v) = \frac{1}{n} \max_{k_1 \le \dots \le k_n} \sum_{i=1}^{n} (\mathbf{t}^{q}_i)^\top \mathbf{r}^{v}_{k_i},
  \label{eq:order}
\end{equation}
computed by dynamic programming in $O(nK)$.
The constraint $k_1 \le \dots \le k_n$ requires the matched segments to follow the order of the query tokens.
Consecutive tokens may match the same segment, and segments not described by the query may remain unmatched.
This is a token-level form of the order-preserving alignment used in prior video-text work~\cite{yang2023tempclr,dvornik2021dropdtw}.

\subsection{Do Global Embeddings Capture Event Order?}
\label{sec:diag_order}

We use the human-annotated event captions of ActivityNet Captions~\cite{krishna2017dense} (4,058 validation videos) and form 23,186 swapped-query pairs, each consisting of the query ``A. Then, B.'' for two non-overlapping events and its swapped counterpart ``B. Then, A.''.
We also compare each original video with its reversed video, whose frames play in reverse order, and with its half-swapped video, in which the second half is played first.
For half-swapped videos, we use the 8,827 pairs whose two events lie in different halves, so that the swap reverses their order.
Accuracy measures whether the correct query or the original video has a strictly higher score, with a chance level of 50\%.
For a video of duration $d$, we use $K=\operatorname{round}(d/10\,\mathrm{s})$ segments, clipped to $[1,18]$, yielding 12.9 segments per video on average.

Global similarity selects the correct query in only 52.5\% of swapped-query pairs and the original video in 59.0\% of reversed-video and 62.0\% of half-swapped-video pairs (\cref{fig:diagnosis}a).
Order similarity instead reaches 70.7\%, 67.9\%, and 68.3\% on swapped queries, reversed videos, and half-swapped videos, respectively.
\textit{These results indicate that the global embedding is weakly sensitive to the queried event order, while order similarity between query tokens and video segments exposes information about event order available in the embedder's hidden states.
}This weakness of global similarity holds across backbones and model sizes (Supp.~\cref{sec:supp_embedders}).

With the embedder trained by \method{}, order similarity reaches 81.6\% on swapped queries, 73.0\% on reversed videos, and 70.4\% on half-swapped videos (\cref{fig:diagnosis}a), improving over the original embedder by 10.9, 5.1, and 2.1, respectively.
These are single-similarity results without adaptive similarity fusion.
Reversed and half-swapped videos keep the query fixed and provide more direct evidence of sensitivity to video event order.

\subsection{Can Global Embeddings Retrieve Local Content?}
\label{sec:diag_partial}

CoM$^2$~\cite{kim2026com2} is a movie temporal grounding benchmark that evaluates whether a model can localize the moment described by a text query.
Following the retrieve-then-localize setup of CoM$^2$, we divide each movie into non-overlapping three-minute chunks, each with 18 segments, and retrieve the chunk with the greatest temporal overlap with the annotated moment from among chunks of the same movie.
For 2,904 queries with annotated durations no longer than 180\,s, we define a coverage proxy as the annotated duration divided by 180\,s.
This duration-based grouping measures how much of a nominal chunk the query describes.
We use four groups ($<10\%$, 10--25\%, 25--50\%, and $\geq50\%$).
The highest-coverage group combines the two sparse tail bins and contains 486 queries.

Global R@1 falls from 51.2\% at coverage of at least 50\% to 30.3\% at 10--25\% and 23.8\% below 10\% coverage (\cref{fig:diagnosis}b), \textit{suggesting that global similarity struggles when the query is relevant to only a small portion of the video.}
Local similarity raises these two low-coverage groups to 44.0\% and 34.7\%, but reaches only 42.6\% at coverage of at least 50\%, below global similarity.
Thus, local similarity helps when a query describes a small part of a chunk, but does not replace global similarity.
With the trained embedder, local similarity without adaptive similarity fusion further improves the below-10\% group to 46.4\% and reaches 52.0\% at coverage of at least 50\%, above the original embedder's global similarity (\cref{fig:diagnosis}b).

\section{Our Method: \method{}}
\label{sec:method}

\Cref{sec:diagnosis} shows that local and order similarity complement global similarity, but no single similarity suffices for all queries.
However, the original embedder is trained only through global similarity, leaving local and order similarity without explicit supervision.
\method{} therefore trains the embedder with retrieval objectives on global and local similarity and an order objective on order similarity (\cref{sec:method_training}), regularizes global similarity to keep its retrieval behavior from drifting away from that of the original embedder during this training (\cref{sec:method_distill}), and combines the three similarities with adaptive similarity fusion (\cref{sec:method_router}).
We fine-tune the language model with LoRA~\cite{hu2022lora}, keeping the vision encoder frozen.

\begin{table*}[t]
  \centering
  \caption{Performance on event-order discrimination (\%). CiA reports chiral mAP for action direction.
  External methods retain their native training protocols.
  Best reported values are bold.
  Parentheses show percentage-point changes from the corresponding original backbone.
  Retrieval FT denotes standard retrieval fine-tuning of the corresponding backbone.}
  \label{tab:exp_temporal}
  \vspace{-7pt}
  \small
  \setlength{\tabcolsep}{3.3pt}

  \newcommand{\temporalscore}[2]{%
    \mbox{#1\,{\scriptsize(#2)}}%
  }
  \newcommand{\temporalrowcolor}{%
    \rowcolor{gray!12}%
      [\dimexpr\tabcolsep+0.2pt\relax]%
      [\dimexpr\tabcolsep+0.2pt\relax]%
  }

  \begin{tabular}{lccccccc}
    \toprule
    Retriever & Size & VC-ANet & VC-YC2 & TB-short & TB-long & CiA & Avg. \\
    \midrule

    \hspace{0.6em}SigLIP 2~\cite{tschannen2025siglip2}     & 0.9B & 16.0 & 19.3 & 52.9 & 50.3 & 52.2 & 38.1 \\
    \hspace{0.6em}PE-Core G~\cite{bolya2025perception}    & 2.4B & 22.2 & 16.6 & 54.9 & 51.7 & 52.7 & 39.6 \\
    \hspace{0.6em}SMART~\cite{zhang2026smart}        & 2B   & 29.1 & 31.2 & 61.4 & 54.3 & 54.6 & 46.1 \\
    \hspace{0.6em}TARA~\cite{bagad2026tara}         & 7B   & 33.3 & 32.2 & 62.6 & 58.5 & 70.5 & 51.4 \\
    \hspace{0.6em}TACT~\cite{bagad2023tact}         & 0.2B & 20.6 & 23.8 & 51.4 & 49.1 & 52.4 & 39.5 \\
    \midrule
    \hspace{0.6em}Qwen3-VL-Emb. & 2B & 24.0 & 26.5 & 59.9 & 53.0 & 55.0 & 43.7 \\
    \hspace{0.5em}+ Retrieval FT &  & 24.7 & 28.1 & 58.6 & 52.0 & 77.7 & 48.2 \\
    \temporalrowcolor
    \hspace{0.5em}\textbf{+ \method{} (Ours)} & {}
      & \temporalscore{44.9}{+20.9}
      & \temporalscore{48.6}{+22.1}
      & \temporalscore{63.0}{+3.1}
      & \temporalscore{56.8}{+3.8}
      & \temporalscore{74.8}{+19.8}
      & \temporalscore{57.6}{+13.9} \\
    \midrule
    \hspace{0.6em}Qwen3-VL-Emb. & 8B & 26.5 & 32.1 & 60.8 & 55.0 & 62.1 & 47.3 \\
    \temporalrowcolor
    \hspace{0.5em}\textbf{+ \method{} (Ours)} & {}
      & \temporalscore{50.7}{+24.2}
      & \temporalscore{57.7}{+25.6}
      & \temporalscore{67.4}{+6.6}
      & \temporalscore{58.9}{+3.9}
      & \temporalscore{78.8}{+16.7}
      & \temporalscore{62.7}{+15.4} \\

    \midrule
    \hspace{0.6em}WeMM & 2B & 32.7 & 29.3 & 63.1 & 48.4 & 61.9 & 47.1 \\
    \hspace{0.5em}+ Retrieval FT &  & 33.7 & 27.3 & 58.6 & 47.5 & 80.1 & 49.4 \\
    \temporalrowcolor
    \hspace{0.5em}\textbf{+ \method{} (Ours)} & {}
      & \temporalscore{49.8}{+17.1}
      & \temporalscore{48.5}{+19.2}
      & \temporalscore{66.5}{+3.4}
      & \temporalscore{\textbf{63.3}}{+14.9}
      & \temporalscore{78.9}{+17.0}
      & \temporalscore{61.4}{+14.3} \\

    \midrule
    \hspace{0.6em}WeMM & 9B & 38.3 & 37.5 & 69.0 & 47.8 & 65.6 & 51.6 \\
    \temporalrowcolor
    \hspace{0.5em}\textbf{+ \method{} (Ours)} & {}
      & \temporalscore{\textbf{54.9}}{+16.6}
      & \temporalscore{\textbf{62.3}}{+24.8}
      & \temporalscore{\textbf{71.4}}{+2.4}
      & \temporalscore{58.5}{+10.7}
      & \temporalscore{\textbf{81.9}}{+16.3}
      & \temporalscore{\textbf{65.8}}{+14.2} \\
    \bottomrule
  \end{tabular}\par\vspace{-13pt}

\end{table*}

\subsection{Retrieval and Order Objectives}
\label{sec:method_training}

\paragraph{Global retrieval.}
Each sample has a query $q$ and candidates $\mathcal{C}$ with one matching video $v^{+}$.
For a similarity $s$, we define the retrieval cross-entropy as
\begin{equation}
  \mathrm{CE}_\tau(s) = -\log \frac{\exp(s(q,v^{+})/\tau)}{\sum_{v\in\mathcal{C}}\exp(s(q,v)/\tau)}.
  \label{eq:retrieval_ce}
\end{equation}
Here, $\tau$ denotes a temperature parameter.
We supervise the global embeddings with
\begin{equation}
  \mathcal{L}_\mathrm{ret} = \mathrm{CE}_{\tau}(s_\mathrm{g}),
  \label{eq:loss_global}
\end{equation}
encouraging the matching video to score above negative candidates under global similarity.

\paragraph{Local retrieval.}
To learn video segment representations for partial-relevance retrieval, we apply the same retrieval objective to local similarity:
\begin{equation}
  \mathcal{L}_\mathrm{local} = \mathrm{CE}_{\tau}(s_\mathrm{l}).
  \label{eq:loss_local}
\end{equation}
This encourages the best-matching segment in the positive video to score above those in negative videos, using video-level matches without segment annotations.

\paragraph{Order discrimination.}
Retrieval among different videos rarely requires reading the order of events within one video.
$\mathcal{L}_\mathrm{order}$ therefore compares two queries for $v^{+}$: the query $q$ and a negative query $q^{-}$ constructed by reordering the events in $q$ while preserving their content.
During training, we replace each maximum operation in $s_\mathrm{o}$ with the smooth approximation $\gamma\log\sum_j\exp(a_j/\gamma)$~\cite{mensch2018differentiable}, where $a_j$ are the values over which the maximum is taken.
The parameter $\gamma>0$ controls the smoothness, with smaller values giving a closer approximation to the maximum.
We retain the notation $s_\mathrm{o}$ for this training similarity, while inference uses the original maximum operations in \cref{eq:order}.
The order loss is
\begin{equation}
  \mathcal{L}_\mathrm{order} = -\log \sigma\!\left(
  \frac{s_\mathrm{o}(q,v^{+})-s_\mathrm{o}(q^{-},v^{+})}{\tau}\right),
  \label{eq:loss_order}
\end{equation}
where $\sigma$ denotes the sigmoid function.

\subsection{Global Similarity Regularization}
\label{sec:method_distill}

Fine-tuning the embedder with these objectives can alter the retrieval behavior of global similarity learned by the original embedder.
To limit these changes, we keep the distribution of global similarity over candidate videos close to that of the original embedder.
Let $\mathbf{e}^{q}_0$ and $\mathbf{e}^{v}_0$ denote the query and video global embeddings of the original embedder, where the video embeddings are precomputed and cached.
We extend the candidates $\mathcal{C}$ of each sample with $M$ additional videos $c_1,\dots,c_M$ sampled from the same training pool, giving $\bar{\mathcal{C}} = \mathcal{C} \cup \{c_1,\dots,c_M\}$.
Only the videos in $\mathcal{C}$ are encoded by the updated embedder; the additional videos keep their cached original embeddings $\mathbf{e}^{v}_0$, which enlarges the candidate set without encoding more videos.
The distribution of the updated embedder is
\begin{equation}
  p_\theta(v \mid q) = \frac{\exp(s_\mathrm{g}(q,v)/\tau)}{\sum_{v' \in \bar{\mathcal{C}}} \exp(s_\mathrm{g}(q,v')/\tau)}, \qquad v \in \bar{\mathcal{C}},
  \label{eq:reg_dist}
\end{equation}
and $p_0$ is defined in the same way from the original embeddings $\mathbf{e}^{q}_0$ and $\mathbf{e}^{v}_0$.
The regularization loss is
\begin{equation}
  \mathcal{L}_\mathrm{reg} = \mathrm{KL}(p_0 \,\|\, p_\theta).
  \label{eq:loss_distill}
\end{equation}
We refer to this term as global similarity regularization and implement it as distillation from the original embedder.
$\mathcal{L}_\mathrm{ret}$ only requires the matching video to score above the other candidates, whereas $\mathcal{L}_\mathrm{reg}$ keeps the relative similarities among all candidates close to those of the original embedder.
We apply this loss only to samples from standard video-text datasets, which are listed in Supp.~\cref{sec:supp_training_data}.
The total training objective is
\begin{equation}
  \begin{aligned}
    \mathcal{L} ={}& \mathcal{L}_\mathrm{ret}(s_\mathrm{g}) + \mathcal{L}_\mathrm{local}(s_\mathrm{l}) \\
    &+ \mathcal{L}_\mathrm{order}(s_\mathrm{o}) + \mathcal{L}_\mathrm{reg}(p_0,p_\theta).
  \end{aligned}
  \label{eq:loss_total}
\end{equation}

\subsection{Adaptive Similarity Fusion}
\label{sec:method_router}

\Cref{sec:diagnosis} shows that local similarity helps at low query coverage but can underperform global similarity at higher coverage, and that order similarity improves event-order discrimination but remains imperfect.
These findings motivate combining the three similarities rather than relying on any one alone.
We use adaptive similarity fusion to adjust their contributions according to the query and its candidate videos.

To make the three similarities comparable before fusion, we standardize each:
\begin{equation}
  z_m(q,v)=\frac{s_m(q,v)-\mu_m}{\sigma_m+\epsilon},
  \qquad m\in\{\mathrm{g},\mathrm{l},\mathrm{o}\}.
  \label{eq:score_standardization}
\end{equation}
Here $\mu_m$ and $\sigma_m$ are fixed per-similarity statistics computed from the fusion-training splits with equal weight per split.
These scalar statistics are distinct from the representation means $\boldsymbol{\mu}^{q}$ and $\boldsymbol{\mu}^{v}$ in \cref{sec:diag_setup}.
The constant $\epsilon$ ensures numerical stability.
\emph{Fused similarity} is
\begin{equation}
\begin{aligned}
  s(q, v) &= \textstyle\sum_{m} w_m(q, \mathcal{C})\, z_m(q, v), \\
  \mathbf{w}(q, \mathcal{C}) &= \operatorname{softmax}\big(h_\psi(\mathbf{f}(q, \mathcal{C}))\big),
\end{aligned}
  \label{eq:fusion}
\end{equation}
where $\mathbf{f}(q,\mathcal{C})\in\mathbb{R}^{8}$ is a feature vector describing query structure, video granularity, and candidate-set structure, and $h_\psi$ is a lightweight two-layer MLP that maps these features to three weight logits.
These comprise query length, sentence count, an order-word indicator, segment count, candidate count, and a three-dimensional task-format indicator.
Feature definitions and preprocessing are provided in Supp.~\cref{sec:supp_fusion}.
We train $h_\psi$ with the trained embedder kept fixed, by a listwise cross-entropy over the fused similarity on training videos held out from fine-tuning, and apply the same adaptive similarity fusion to all benchmarks.

\section{Experiments}
\label{sec:experiments}
We evaluate whether learning local content and event order improves retrieval across backbones, and use ablations and controlled analyses to examine the contributions of training objectives, similarities, and fusion.

\subsection{Experimental Setup}
\label{sec:exp_setup}

\paragraph{Baselines and Benchmarks.}
We use WeMM-Embedding-2B (WeMM in tables) as the primary backbone to evaluate event-order discrimination, partial-relevance retrieval and its use in downstream temporal grounding and question answering.
We additionally evaluate WeMM-Embedding-9B, Qwen3-VL-Embedding-2B, and Qwen3-VL-Embedding-8B (Qwen3-VL-Emb. in tables) to examine transfer across backbones and model sizes.
For each backbone, we train one embedder, then fit adaptive similarity fusion on top of it, and use both for all benchmarks without benchmark-specific tuning.
Unless otherwise stated, VideoComp and TemporalBench use their All metrics, which are omitted from table headers.
Videos of duration $d$ sampled at approximately one frame per second use $K=\operatorname{round}(d/10\,\mathrm{s})$, clipped to $[1,18]$.
Short clips use 16 uniformly sampled frames and $K=4$.
For partial-relevance retrieval, each long video is divided into non-overlapping three-minute chunks, which serve as retrieval units, as in \cref{sec:diag_partial}.
The top-1 retrieved chunk is passed to a fixed downstream model: TimeLens2-8B~\cite{zhu2026timelens2} for temporal grounding on CoM$^2$ and Qwen3-VL-8B-Instruct~\cite{bai2025qwen3vl} for question answering on MovieStory101 and LVBench.
Baseline configurations, evaluation datasets and metrics, and benchmark protocols are detailed in Supp.~\cref{sec:supp_benchmarks}.

\paragraph{Training Details.}
We combine public training datasets with segment descriptions generated by Qwen3.8-27B~\cite{qwen2026qwen38} from the CoM$^2$ training movies.
We fine-tune the language model with rank-16 LoRA while freezing the vision encoder, using all four objectives in \cref{eq:loss_total} with unit weights.
Training uses an effective batch size of 32 for 750 updates.
Adaptive similarity fusion is fitted with the trained embedder kept fixed, using training videos held out from fine-tuning.
Training data sources and construction, implementation details, hyper-parameters, and statistical reporting are provided in Supp.~\cref{sec:supp_implementation}.

\begin{figure*}[!t]
\centering
\includegraphics[width=\textwidth]{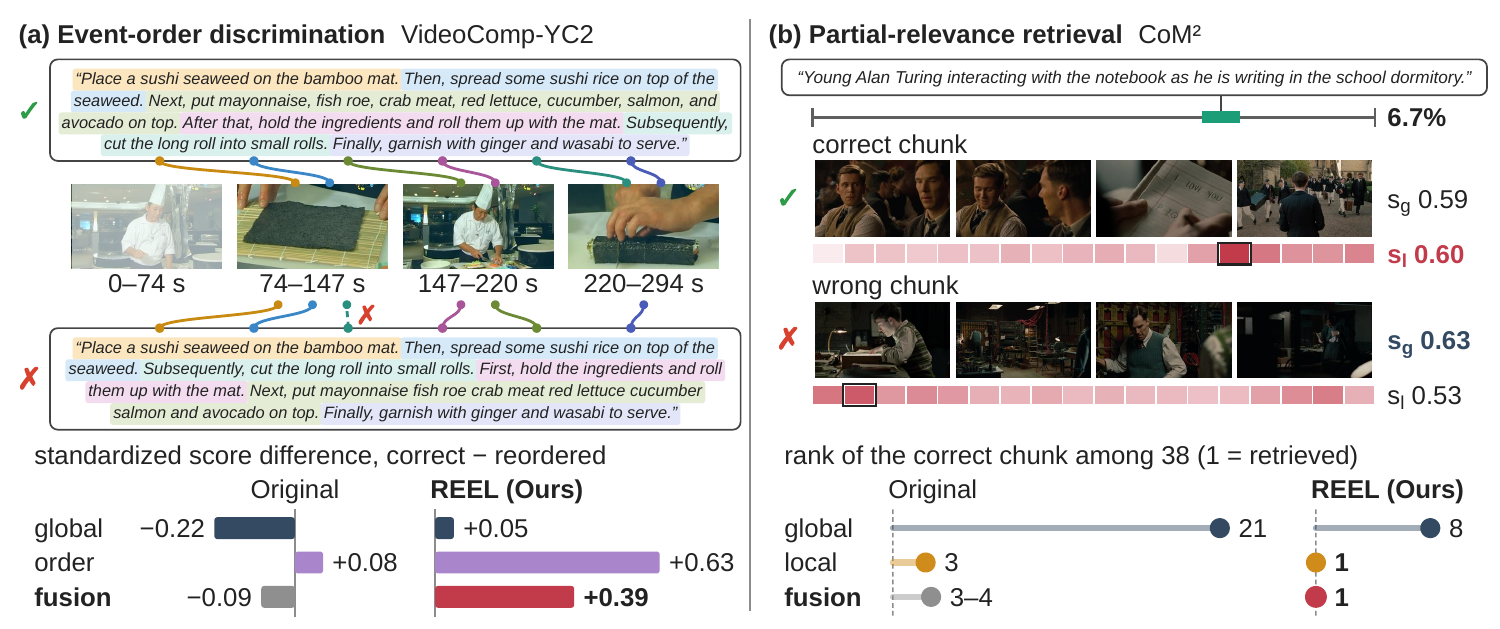}\par\vspace{-10pt}
\caption{Qualitative examples of \method{} with WeMM 2B. (a) Order similarity and adaptive similarity fusion favor the correct event order. Bars show standardized correct-minus-reordered similarity differences. (b) Local similarity highlights evidence occupying 6.7\% of a CoM$^2$ chunk, and adaptive similarity fusion retrieves the correct chunk. Outlines mark maximum local similarity.}
\label{fig:qualitative}
\vspace{-10pt}
\end{figure*}

\subsection{Performance Comparisons}
\label{sec:exp_main}
We evaluate event-order discrimination and partial-relevance retrieval through downstream temporal grounding and question answering.

\paragraph{Event-order discrimination.}
This comparison tests whether \method{} can distinguish queries or videos that contain the same events in a different order.
\cref{tab:exp_temporal} shows that \method{} improves all VideoComp and TemporalBench metrics on all four backbones, with gains of 17.1 and 19.2 on VC-ANet and VC-YC2 for WeMM 2B.
Retrieval FT with matched data and update budgets changes VideoComp by at most 2.0 on both 2B backbones, and SMART, which applies late interaction to the hidden states of the same Qwen 2B backbone, improves it by only 5.1 and 4.7 on VC-ANet and VC-YC2.
These results indicate that the gains are not explained by additional training data or by order-agnostic late interaction.
On CiA, \method{} improves all four backbones, with WeMM 2B and 9B reaching 78.9 and 81.9 mAP, respectively, compared with 70.5 for TARA 7B.
Retrieval FT reaches comparable or higher CiA scores, suggesting that these gains mainly come from retrieval training rather than order supervision, as CiA distinguishes the direction of a single action rather than the order of multiple events.
Detailed results are provided in Supp.~\cref{sec:supp_temporal_details}.

\begin{table}[t]
\centering
\caption{Performance on temporal grounding and QA with partial-relevance retrieval (\%). MS101 denotes MovieStory101. Avg. is the mean of the three metrics. Parentheses show percentage-point gains over the corresponding original backbone.}
\label{tab:exp_partial}
\label{tab:exp_downstream_main}
\vspace{-4pt}
\small
\setlength{\tabcolsep}{3.7pt}
\begin{tabular}{lccccc}
\toprule
Retriever & Size & CoM$^2$ & MS101 & LVBench & Avg. \\
 & & mIoU & QA Acc. & QA Acc. & \\
\midrule
SigLIP 2~\cite{tschannen2025siglip2} & 0.9B & 13.8 & 32.3 & 40.9 & 29.0 \\
PE-Core G~\cite{bolya2025perception} & 2.4B & 16.6 & 31.6 & 41.9 & 30.0 \\
SMART~\cite{zhang2026smart} & 2B & 21.3 & 40.6 & 45.1 & 35.7 \\
MS-SL~\cite{dong2022prvr} & 0.4B & 6.4 & 28.5 & 36.8 & 23.9 \\
DreamPRVR~\cite{li2026dreamprvr} & 0.4B & 6.7 & 28.6 & 38.2 & 24.5 \\
TF-PRVR~\cite{kim2026tfprvr} & 0.4B & 22.9 & 36.7 & 44.5 & 34.7 \\
\midrule
Qwen3-VL-Emb. & 2B & 19.9 & 42.6 & 44.3 & 35.6 \\
\hspace{0.5em}+ Retrieval FT &  & 21.2 & 37.6 & 41.8 & 33.5 \\
\rowcolor{gray!12}
\hspace{0.5em}\textbf{+ \method{} (Ours)} &  & \scorechange{30.1}{+10.2} & \scorechange{43.2}{+0.6} & \scorechange{45.1}{+0.8} & 39.5 \\
\midrule
Qwen3-VL-Emb. & 8B & 23.3 & 43.4 & 46.8 & 37.8 \\
\rowcolor{gray!12}
\hspace{0.5em}\textbf{+ \method{} (Ours)} &  & \scorechange{33.4}{+10.1} & \scorechange{44.7}{+1.3} & \scorechange{47.4}{+0.6} & 41.8 \\
\midrule
WeMM & 2B & 20.4 & 40.6 & 44.6 & 35.2 \\
\hspace{0.5em}+ Retrieval FT &  & 22.0 & 43.1 & 43.6 & 36.2 \\
\rowcolor{gray!12}
\hspace{0.5em}\textbf{+ \method{} (Ours)} &  & \scorechange{31.1}{+10.7} & \scorechange{46.1}{+5.5} & \scorechange{46.8}{+2.2} & 41.3 \\
\midrule
WeMM & 9B & 24.0 & 44.1 & 46.9 & 38.3 \\
\rowcolor{gray!12}
\hspace{0.5em}\textbf{+ \method{} (Ours)} &  & \scorechange{\textbf{34.7}}{+10.7} & \scorechange{\textbf{48.9}}{+4.8} & \scorechange{\textbf{48.4}}{+1.5} & \textbf{44.0} \\
\bottomrule
\end{tabular}\par\vspace{-13pt}
\end{table}

\paragraph{Temporal grounding and question answering with partial-relevance retrieval.}
This comparison tests whether better partial-relevance retrieval provides better evidence to downstream models, as in video RAG.
\cref{tab:exp_partial} shows that, with WeMM 2B, \method{} improves CoM$^2$ mIoU by 10.7 and QA accuracy by 5.5 and 2.2 on MovieStory101 and LVBench, exceeding Retrieval FT, SMART, and the PRVR baselines on all three tasks.
CoM$^2$ mIoU improves by 10.1--10.7 on all four backbones, QA accuracy improves on every backbone, and WeMM 9B achieves the best results on all three tasks.
Since the downstream models are fixed, these gains come from better retrieved chunks, as reflected in higher chunk retrieval R@1 (Supp.~\cref{sec:supp_downstream}).

Additional clip and paragraph retrieval results are provided in Supp.~\cref{sec:supp_clip_paragraph}.

\subsection{Ablation Studies}
\label{sec:exp_ablation}

\begin{table}[t]
\centering
\caption{Ablations of \method{} with WeMM 2B (\%). Training objectives: each variant retrains the embedder without one loss. Similarities and fusion: each variant keeps the trained embedder fixed and removes one similarity or replaces adaptive similarity fusion with equal or fixed weights.}
\label{tab:exp_losses}
\label{tab:exp_fusion}
\vspace{-7pt}
\small
\setlength{\tabcolsep}{1pt}
\begin{tabular*}{\columnwidth}{@{\extracolsep{\fill}}lccccc@{}}
\toprule
Configuration & VC-YC2 & \shortstack{CoM$^2$\\mIoU} & \shortstack{DiDeMo\\R@1} & \shortstack{CiA\\mAP} & Avg. \\
\midrule
\multicolumn{6}{l}{\textit{Training objectives}} \\
w/o $\mathcal{L}_\mathrm{ret}$ & 47.8 & 31.9 & \textbf{71.9} & 70.5 & 55.5 \\
w/o $\mathcal{L}_\mathrm{local}$ & \textbf{52.5} & 26.2 & 69.6 & 78.1 & 56.6 \\
w/o $\mathcal{L}_\mathrm{order}$ & 30.9 & \textbf{32.0} & 70.9 & 78.3 & 53.0 \\
w/o $\mathcal{L}_\mathrm{reg}$ & 47.7 & 30.7 & 67.9 & 78.6 & 56.2 \\
\midrule
\multicolumn{6}{l}{\textit{Similarities and fusion (trained embedder fixed)}} \\
w/o local similarity & 48.8 & 28.1 & 69.2 & \textbf{78.9} & 56.2 \\
w/o order similarity & 31.5 & 30.9 & 70.0 & \textbf{78.9} & 52.8 \\
Equal fusion & 44.1 & 31.7 & 68.9 & 77.2 & 55.5 \\
Fixed fusion & 44.2 & 31.7 & 69.3 & 77.4 & 55.7 \\
\midrule
\textbf{\method{} (Ours)} & 48.5 & 31.1 & 68.6 & \textbf{78.9} & \textbf{56.8} \\
\bottomrule
\end{tabular*}\par\vspace{-13pt}
\end{table}

Using WeMM-Embedding-2B, we separate the effects of embedder training from similarities and fusion: loss ablations retrain the embedder after removing one objective, whereas similarity and fusion ablations keep the trained embedder fixed.
\cref{tab:exp_losses} shows that removing order supervision lowers VC-YC2 by 17.6 and removing global retrieval supervision lowers CiA by 8.4.
Removing local supervision lowers CoM$^2$ temporal grounding mIoU by 4.9, while removing global similarity regularization lowers DiDeMo R@1 by 0.7.
These results indicate complementary contributions rather than consistent gains from every objective on every task.
With the trained embedder fixed, removing order similarity lowers VC-YC2 by 17.0, and adaptive similarity fusion achieves the highest average across the four metrics.
Full ablation results and protocols are provided in Supp.~\cref{sec:supp_extended_results}.

\subsection{Additional Analyses}
\label{sec:exp_analysis}

\begin{figure}[t]
\centering
\includegraphics[width=\columnwidth]{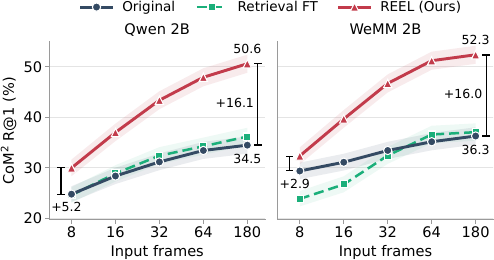}\par\vspace{-7pt}
\caption{CoM$^2$ R@1 versus the number of frames sampled per 3-minute chunk. Original and Retrieval FT use global similarity, and \method{} uses fused similarity.}
\label{fig:framesweep}
\vspace{-14pt}
\end{figure}

\cref{fig:framesweep} varies the number of frames sampled per 3-minute chunk on CoM$^2$.
The gain of \method{} over the original embedder grows from 5.2 to 16.1 on Qwen 2B and from 2.9 to 16.0 on WeMM 2B between 8 and 180 frames.
The margin-bin analysis is provided in Supp.~\cref{sec:supp_analysis}.

\cref{fig:qualitative} illustrates how order and local similarity complement global similarity.
In (a), the original global similarity favors the reordered query, whereas the trained order similarity and adaptive similarity fusion favor the correct one.
In (b), where the query covers 6.7\% of the chunk, global similarity ranks the correct chunk 8th among 38, whereas local similarity and adaptive similarity fusion rank it first.
Additional qualitative examples are provided in Supp.~\cref{sec:supp_qualitative}.

\section{Conclusion}
\label{sec:conclusion}

We presented \method{}, a video retrieval method for queries that specify event order or describe only local content.
Since global similarity struggles with both cases, \method{} trains an MLLM embedder to strengthen order and local similarity while regularizing the distribution of global similarity toward that of the original embedder, and combines the three similarities with adaptive similarity fusion.
It improves event-order discrimination and partial-relevance retrieval, and its retrieval gains carry over to downstream temporal grounding and question answering, across different backbones and model sizes.

\FloatBarrier
\section*{LLM Usage Statement}
The authors take full responsibility for all submitted content, regardless of any LLM or AI-tool use.
LLMs were used only to assist by editing or refining author-produced content in writing and editing text, related work and citations, code and implementation, experiments, figures, and data preparation.
LLMs were not used to generate research ideas, hypotheses, claims, or conclusions, and the manuscript was not provided to an LLM provider to obtain reviewer-style feedback.
The authors reviewed and verified all content produced with LLM assistance.
Separately, Qwen3.8-27B is part of our training-data pipeline and generates segment descriptions from the CoM$^2$ training movies, as described in \cref{sec:exp_setup}.

{
    \small
    \bibliographystyle{ieeenat_fullname}
    \bibliography{main}

@String(CVPR  = {CVPR})

@String(ICLR  = {ICLR})

@inproceedings{hu2022lora,
  title     = {{LoRA}: Low-Rank Adaptation of Large Language Models},
  author    = {Hu, Edward J. and Shen, Yelong and Wallis, Phillip and Allen-Zhu, Zeyuan and Li, Yuanzhi and Wang, Shean and Wang, Lu and Chen, Weizhu},
  booktitle = ICLR,
  year      = {2022}
}

@inproceedings{kim2025videocomp,
  title     = {{VideoComp}: Advancing Fine-Grained Compositional and Temporal Alignment in Video-Text Models},
  author    = {Kim, Dahun and Piergiovanni, AJ and Mallya, Ganesh and Angelova, Anelia},
  booktitle = CVPR,
  year      = {2025}
}

@article{li2026qwen3vl,
  title = {{Qwen3-VL-Embedding and Qwen3-VL-Reranker: A Unified Framework for State-of-the-Art Multimodal Retrieval and Ranking}},
  author = {Li, Mingxin and Zhang, Yanzhao and Long, Dingkun and Chen, Keqin and Song, Sibo and Bai, Shuai and Yang, Zhibo and Xie, Pengjun and Yang, An and Liu, Dayiheng and Zhou, Jingren and Lin, Junyang},
  journal = {arXiv preprint arXiv:2601.04720},
  year = {2026},
  url = {https://arxiv.org/abs/2601.04720},
}

@article{zhou2026wemm,
  title = {{WeMM-Embedding}: {WeChat} Multi-Modal Embedding Technical Report},
  author = {Zhou, Junjie and Mei, Ke and Li, Lei and Wang, Tianyi and Rao, Fengyun and Lyu, Jing},
  journal = {arXiv preprint arXiv:2608.24053},
  year = {2026},
  url = {https://arxiv.org/abs/2608.24053},
}

@article{sethuramantv2026vitalx,
  title = {{ViTAL-X}: Video-Text Alignment with Cross-Modal Temporal Edits},
  author = {{Sethuraman T V} and Khosla, Savya and Susladkar, Onkar Kishor and Tiwari, Aditi and Oh, Seoung Wug and Kafle, Kushal and Lee, Joon-Young and Hoiem, Derek and Jenni, Simon},
  journal = {arXiv preprint arXiv:2609.00505},
  year = {2026},
  url = {https://arxiv.org/abs/2609.00505},
}

@article{zhang2026smart,
  title = {{Your Embedding Model is SMARTer Than You Think}},
  author = {Zhang, Jianrui and Lee, Hyun Jung and Ganguly, Sukanta and Kam, Tae-Eui and Kim, Donghyun and Lee, Yong Jae},
  journal = {arXiv preprint arXiv:2605.24938},
  year = {2026},
  url = {https://arxiv.org/abs/2605.24938},
}

@inproceedings{bagad2023tact,
  title = {{Test of Time: Instilling Video-Language Models with a Sense of Time}},
  author = {Bagad, Piyush and Tapaswi, Makarand and Snoek, Cees G. M.},
  booktitle = {IEEE/CVF Conference on Computer Vision and Pattern Recognition},
  year = {2023},
  url = {https://arxiv.org/abs/2301.02074},
}

@article{cai2024temporalbench,
  title = {{TemporalBench: Benchmarking Fine-grained Temporal Understanding for Multimodal Video Models}},
  author = {Cai, Mu and Tan, Reuben and Zhang, Jianrui and Zou, Bocheng and Zhang, Kai and Yao, Feng and Zhu, Fangrui and Gu, Jing and Zhong, Yiwu and Shang, Yuzhang and Dou, Yao and Park, Jaden and Gao, Jianfeng and Lee, Yong Jae and Yang, Jianwei},
  journal = {arXiv preprint arXiv:2410.10818},
  year = {2024},
  url = {https://arxiv.org/abs/2410.10818},
}

@article{bagad2025lift,
  title = {{Chirality in Action: Time-Aware Video Representation Learning by Latent Straightening}},
  author = {Bagad, Piyush and Zisserman, Andrew},
  journal = {arXiv preprint arXiv:2509.08502},
  year = {2025},
  url = {https://arxiv.org/abs/2509.08502},
}

@inproceedings{yang2023tempclr,
  title = {{TempCLR: Temporal Alignment Representation with Contrastive Learning}},
  author = {Yang, Yuncong and Ma, Jiawei and Huang, Shiyuan and Chen, Long and Lin, Xudong and Han, Guangxing and Chang, Shih-Fu},
  booktitle = {International Conference on Learning Representations},
  year = {2023},
  url = {https://arxiv.org/abs/2212.13738},
}

@inproceedings{ko2022vttwins,
  title = {{Video-Text Representation Learning via Differentiable Weak Temporal Alignment}},
  author = {Ko, Dohwan and Choi, Joonmyung and Ko, Juyeon and Noh, Shinyeong and On, Kyoung-Woon and Kim, Eun-Sol and Kim, Hyunwoo J.},
  booktitle = {IEEE/CVF Conference on Computer Vision and Pattern Recognition},
  year = {2022},
  url = {https://arxiv.org/abs/2203.16784},
}

@inproceedings{dvornik2021dropdtw,
  title = {{Drop-DTW: Aligning Common Signal Between Sequences While Dropping Outliers}},
  author = {Dvornik, Nikita and Hadji, Isma and Derpanis, Konstantinos G. and Garg, Animesh and Jepson, Allan D.},
  booktitle = {Advances in Neural Information Processing Systems},
  year = {2021},
  url = {https://arxiv.org/abs/2108.11996},
}

@inproceedings{guo2026gve,
  title = {Towards Universal Video Retrieval: Generalizing Video Embedding via Synthesized Multimodal Pyramid Curriculum},
  author = {Guo, Zhuoning and Li, Mingxin and Zhang, Yanzhao and Long, Dingkun and Xie, Pengjun and Chu, Xiaowen},
  booktitle = {ACM International Conference on Multimedia},
  year = {2026},
  url = {https://arxiv.org/abs/2510.27571}
}

@inproceedings{bagad2026tara,
  title = {Adapting {MLLMs} for Nuanced Video Retrieval},
  author = {Bagad, Piyush and Zisserman, Andrew},
  booktitle = {European Conference on Computer Vision},
  year = {2026},
  url = {https://arxiv.org/abs/2512.13511}
}

@inproceedings{dong2022prvr,
  title = {Partially Relevant Video Retrieval},
  author = {Dong, Jianfeng and Chen, Xianke and Zhang, Minsong and Yang, Xun and Chen, Shujie and Li, Xirong and Wang, Xun},
  booktitle = {ACM International Conference on Multimedia},
  year = {2022},
  doi = {10.1145/3503161.3547976},
  url = {https://arxiv.org/abs/2208.12510v1}
}

@article{kim2026movierag,
  title = {Beyond Visual Boundaries: Rethinking Scene Segmentation for Movie {RAG}},
  author = {Kim, Dong-Hee and Choi, Seonwoo and Kim, Changbeen and Wi, Jungmyung and Ko, Juyeon and Choi, Youngju and Mun, Il Hyeon and Kim, Hyunwoo J. and Kim, Donghyun},
  journal = {arXiv preprint arXiv:2608.28699},
  year = {2026},
  url = {https://arxiv.org/abs/2608.28699}
}

@inproceedings{lin2024norton,
  title = {Multi-granularity Correspondence Learning from Long-term Noisy Videos},
  author = {Lin, Yijie and Zhang, Jie and Huang, Zhenyu and Liu, Jia and Wen, Zujie and Peng, Xi},
  booktitle = {International Conference on Learning Representations},
  year = {2024},
  url = {https://arxiv.org/abs/2401.16702}
}

@inproceedings{krishna2017dense,
  title     = {Dense-Captioning Events in Videos},
  author    = {Krishna, Ranjay and Hata, Kenji and Ren, Frederic and Fei-Fei, Li and Niebles, Juan Carlos},
  booktitle = {Proceedings of the IEEE International Conference on Computer Vision (ICCV)},
  year      = {2017}
}

@inproceedings{li2025hlformer,
  title = {Enhancing Partially Relevant Video Retrieval with Hyperbolic Learning},
  author = {Li, Jun and Wang, Jinpeng and Tan, Chaolei and Lian, Niu and Chen, Long and Wang, Yaowei and Zhang, Min and Xia, Shu-Tao and Chen, Bin},
  booktitle = {IEEE/CVF International Conference on Computer Vision},
  year = {2025},
  pages = {23074--23084},
  url = {https://openaccess.thecvf.com/content/ICCV2025/html/Li_Enhancing_Partially_Relevant_Video_Retrieval_with_Hyperbolic_Learning_ICCV_2025_paper.html}
}

@inproceedings{li2026dreamprvr,
  title = {Imagine Before Concentration: Diffusion-Guided Registers Enhance Partially Relevant Video Retrieval},
  author = {Li, Jun and Lou, Xuhang and Wang, Jinpeng and Wang, Yuting and Wang, Yaowei and Xia, Shu-Tao and Chen, Bin},
  booktitle = {IEEE/CVF Conference on Computer Vision and Pattern Recognition},
  year = {2026},
  pages = {9710--9721},
  url = {https://arxiv.org/abs/2604.03653}
}

@article{seong2026ita,
  title = {Intrinsic Temporal Adaptation of {CLIP} for Partially Relevant Video Retrieval},
  author = {Seong, Hyun Seok and Jun, Woojin and Lee, SuBeen and Heo, Jae-Pil},
  journal = {arXiv preprint arXiv:2609.04800},
  year = {2026},
  url = {https://arxiv.org/abs/2609.04800}
}

@article{kim2026tfprvr,
  title = {{TF-PRVR}: Training-Free Partially Relevant Video Retrieval},
  author = {Kim, Giyeol and Eom, Chanho},
  journal = {arXiv preprint arXiv:2610.07925},
  year = {2026},
  url = {https://arxiv.org/abs/2610.07925}
}

@article{kim2026com2,
  title = {Grounding Confusable Movie Moments},
  author = {Kim, Dong-Hee and Choi, Seonwoo and Kim, Changbeen and Ko, Juyeon and Choi, Youngju and Mun, Il Hyeon and Kim, Hyunwoo J. and Kim, Donghyun},
  journal = {arXiv preprint arXiv:2610.23910},
  year = {2026},
  url = {https://arxiv.org/abs/2610.23910}
}

@article{he2024storyteller,
  title = {{StoryTeller}: Improving Long Video Description through Global Audio-Visual Character Identification},
  author = {He, Yichen and Lin, Yuan and Wu, Jianchao and Zhang, Hanchong and Zhang, Yuchen and Le, Ruicheng},
  journal = {arXiv preprint arXiv:2411.07076},
  year = {2024},
  url = {https://arxiv.org/abs/2411.07076}
}

@inproceedings{wang2025lvbench,
  title = {{LVBench}: An Extreme Long Video Understanding Benchmark},
  author = {Wang, Weihan and He, Zehai and Hong, Wenyi and Cheng, Yean and Zhang, Xiaohan and Qi, Ji and Ding, Ming and Gu, Xiaotao and Huang, Shiyu and Xu, Bin and Dong, Yuxiao and Tang, Jie},
  booktitle = {IEEE/CVF International Conference on Computer Vision},
  year = {2025},
  url = {https://arxiv.org/abs/2406.08035}
}

@inproceedings{xu2016msrvtt,
  title = {{MSR-VTT}: A Large Video Description Dataset for Bridging Video and Language},
  author = {Xu, Jun and Mei, Tao and Yao, Ting and Rui, Yong},
  booktitle = {IEEE Conference on Computer Vision and Pattern Recognition},
  year = {2016},
  url = {https://openaccess.thecvf.com/content_cvpr_2016/papers/Xu_MSR-VTT_A_Large_CVPR_2016_paper.pdf}
}

@inproceedings{chen2011msvd,
  title = {Collecting Highly Parallel Data for Paraphrase Evaluation},
  author = {Chen, David and Dolan, William},
  booktitle = {Annual Meeting of the Association for Computational Linguistics: Human Language Technologies},
  year = {2011},
  url = {https://aclanthology.org/P11-1020/}
}

@inproceedings{hendricks2017didemo,
  title = {Localizing Moments in Video with Natural Language},
  author = {Hendricks, Lisa Anne and Wang, Oliver and Shechtman, Eli and Sivic, Josef and Darrell, Trevor and Russell, Bryan},
  booktitle = {IEEE International Conference on Computer Vision},
  year = {2017},
  url = {https://arxiv.org/abs/1708.01641}
}

@inproceedings{sigurdsson2016charades,
  title = {Hollywood in Homes: Crowdsourcing Data Collection for Activity Understanding},
  author = {Sigurdsson, Gunnar A. and Varol, Gul and Wang, Xiaolong and Farhadi, Ali and Laptev, Ivan and Gupta, Abhinav},
  booktitle = {European Conference on Computer Vision},
  year = {2016},
  url = {https://arxiv.org/abs/1604.01753}
}

@inproceedings{gao2017tall,
  title = {{TALL}: Temporal Activity Localization via Language Query},
  author = {Gao, Jiyang and Sun, Chen and Yang, Zhenheng and Nevatia, Ram},
  booktitle = {IEEE International Conference on Computer Vision},
  year = {2017},
  url = {https://arxiv.org/abs/1705.02101}
}

@inproceedings{damen2018epickitchens,
  title = {Scaling Egocentric Vision: The {EPIC-KITCHENS} Dataset},
  author = {Damen, Dima and Doughty, Hazel and Farinella, Giovanni Maria and Fidler, Sanja and Furnari, Antonino and Kazakos, Evangelos and Moltisanti, Davide and Munro, Jonathan and Perrett, Toby and Price, Will and Wray, Michael},
  booktitle = {European Conference on Computer Vision},
  year = {2018},
  url = {https://arxiv.org/abs/1804.02748}
}

@article{kong2025unite,
  title = {Modality Curation: Building Universal Embeddings for Advanced Multimodal Information Retrieval},
  author = {Kong, Fanheng and Zhang, Jingyuan and Liu, Yahui and Zhang, Hongzhi and Feng, Shi and Yang, Xiaocui and Wang, Daling and Tian, Yu and {Victoria W.} and Zhang, Fuzheng and Zhou, Guorui},
  journal = {arXiv preprint arXiv:2505.19650},
  year = {2025},
  url = {https://arxiv.org/abs/2505.19650},
}

@inproceedings{liu2025lamra,
  title = {{LamRA}: Large Multimodal Model as Your Advanced Retrieval Assistant},
  author = {Liu, Yikun and Zhang, Yajie and Cai, Jiayin and Jiang, Xiaolong and Hu, Yao and Yao, Jiangchao and Wang, Yanfeng and Xie, Weidi},
  booktitle = {IEEE/CVF Conference on Computer Vision and Pattern Recognition},
  pages = {4015--4025},
  year = {2025},
  url = {https://openaccess.thecvf.com/content/CVPR2025/html/Liu_LamRA_Large_Multimodal_Model_as_Your_Advanced_Retrieval_Assistant_CVPR_2025_paper.html},
}

@article{tzachor2026vidvec,
  title = {{VidVec}: Unlocking Video {MLLM} Embeddings for Video--Text Retrieval},
  author = {Tzachor, Issar and Samuel, Dvir and Ben-Ari, Rami},
  journal = {arXiv preprint arXiv:2602.08099},
  year = {2026},
  url = {https://arxiv.org/abs/2602.08099},
}

@article{tschannen2025siglip2,
  title = {{SigLIP 2}: Multilingual Vision-Language Encoders with Improved Semantic Understanding, Localization, and Dense Features},
  author = {Tschannen, Michael and Gritsenko, Alexey and Wang, Xiao and Naeem, Muhammad Ferjad and Alabdulmohsin, Ibrahim and Parthasarathy, Nikhil and Evans, Talfan and Beyer, Lucas and Xia, Ye and Mustafa, Basil and H{\'e}naff, Olivier and Harmsen, Jeremiah and Steiner, Andreas and Zhai, Xiaohua},
  journal = {arXiv preprint arXiv:2502.14786},
  year = {2025},
  url = {https://arxiv.org/abs/2502.14786},
}

@article{bolya2025perception,
  title = {Perception Encoder: The Best Visual Embeddings Are Not at the Output of the Network},
  author = {Bolya, Daniel and Huang, Po-Yao and Sun, Peize and Cho, Jang Hyun and Madotto, Andrea and Wei, Chen and Ma, Tengyu and Zhi, Jiale and Rajasegaran, Jathushan and Rasheed, Hanoona and Wang, Junke and Monteiro, Marco and Xu, Hu and Dong, Shiyu and Ravi, Nikhila and Li, Daniel and Doll{\'a}r, Piotr and Feichtenhofer, Christoph},
  journal = {arXiv preprint arXiv:2504.13181},
  year = {2025}
}

@article{zhu2026timelens2,
  title = {{TimeLens2}: Generalist Video Temporal Grounding with Multimodal {LLMs}},
  author = {Zhu, Yuhan and Ma, Changlian and Zeng, Xiangyu and Li, Xinhao and Zhang, Zhiqiu and Li, Songze and Zhang, Jun and Jiang, Tianxiang and Yang, Yuandong and Yan, Ziang and Wang, Zikang and Chen, Xinyu and Chen, Haoran and Zhang, Shaowei and Wang, Limin},
  journal = {arXiv preprint arXiv:2607.17423},
  year = {2026},
  url = {https://arxiv.org/abs/2607.17423},
}

@article{bai2025qwen3vl,
  title = {{Qwen3-VL} Technical Report},
  author = {Bai, Shuai and Cai, Yuxuan and Chen, Ruizhe and Chen, Keqin and Chen, Xionghui and Cheng, Zesen and Deng, Lianghao and Ding, Wei and Gao, Chang and Ge, Chunjiang and Ge, Wenbin and Guo, Zhifang and Huang, Qidong and Huang, Jie and Huang, Fei and Hui, Binyuan and Jiang, Shutong and Li, Zhaohai and Li, Mingsheng and Li, Mei and Li, Kaixin and Lin, Zicheng and Lin, Junyang and Liu, Xuejing and Liu, Jiawei and Liu, Chenglong and Liu, Yang and Liu, Dayiheng and Liu, Shixuan and Lu, Dunjie and Luo, Ruilin and Lv, Chenxu and Men, Rui and Meng, Lingchen and Ren, Xuancheng and Ren, Xingzhang and Song, Sibo and Sun, Yuchong and Tang, Jun and Tu, Jianhong and Wan, Jianqiang and Wang, Peng and Wang, Pengfei and Wang, Qiuyue and Wang, Yuxuan and Xie, Tianbao and Xu, Yiheng and Xu, Haiyang and Xu, Jin and Yang, Zhibo and Yang, Mingkun and Yang, Jianxin and Yang, An and Yu, Bowen and Zhang, Fei and Zhang, Hang and Zhang, Xi and Zheng, Bo and Zhong, Humen and Zhou, Jingren and Zhou, Fan and Zhou, Jing and Zhu, Yuanzhi and Zhu, Ke},
  journal = {arXiv preprint arXiv:2511.21631},
  year = {2025},
  url = {https://arxiv.org/abs/2511.21631},
}

@misc{qwen2026qwen38,
  title = {{Qwen3.8-27B}},
  author = {{Qwen Team}},
  howpublished = {Hugging Face model card},
  year = {2026},
  url = {https://huggingface.co/Qwen/Qwen3.8-27B},
}

@inproceedings{mensch2018differentiable,
  title = {Differentiable Dynamic Programming for Structured Prediction and Attention},
  author = {Mensch, Arthur and Blondel, Mathieu},
  booktitle = {International Conference on Machine Learning},
  pages = {3462--3471},
  volume = {80},
  series = {Proceedings of Machine Learning Research},
  publisher = {PMLR},
  year = {2018},
  url = {https://proceedings.mlr.press/v80/mensch18a.html},
}
}

\clearpage
\setcounter{section}{0}
\setcounter{table}{0}
\setcounter{figure}{0}
\renewcommand{\thetable}{\Alph{table}}
\renewcommand{\thefigure}{\Alph{figure}}
\renewcommand{\theHtable}{supp.\arabic{table}}
\renewcommand{\theHfigure}{supp.\arabic{figure}}
\renewcommand{\thesection}{\Alph{section}}
\renewcommand{\thesubsection}{\thesection.\arabic{subsection}}
\renewcommand{\theHsection}{supp.\Alph{section}}
\renewcommand{\theHsubsection}{\theHsection.\arabic{subsection}}
\setcounter{tocdepth}{2}
\let\SupplementAddContentsLine\addcontentsline
\renewcommand{\addcontentsline}[3]{%
  \ifstrequal{#1}{toc}{\SupplementAddContentsLine{stoc}{#2}{#3}}{\SupplementAddContentsLine{#1}{#2}{#3}}%
}
\makeatletter
\newcommand{\SupplementContents}{\@starttoc{stoc}}
\makeatother
\twocolumn[{%
\begingroup
\centering\Large
\textbf{\thetitle}\\
\vspace{0.5em}Supplementary Material\\
\vspace{1.0em}\par
\endgroup
\section*{Contents}
\begingroup
\small
\SupplementContents
\endgroup
\par\medskip
}]

\section{Implementation Details}
\label{sec:supp_implementation}

\subsection{Training Data}
\label{sec:supp_training_data}
As in the evaluation setup (\cref{sec:diag_partial}), we divide each training movie into non-overlapping three-minute chunks.
Since these chunks lack segment-level descriptions, we generate them with Qwen3.8-27B~\cite{qwen2026qwen38} for 58 training movies disjoint from the CoM$^2$ test movies.
The model describes each 10-second segment within a chunk from its ten frames sampled at 1 fps, three context frames from each neighboring segment, and subtitles within the target segment.
Although the subtitles are provided as input, the prompt instructs the model to describe only what is visible, without using dialogue content or character names.

We use three movie sample types (\cref{tab:train_samples}): segment descriptions and CoM$^2$ training queries~\cite{kim2026com2}, each paired with its three-minute chunk, and 40-second clips described by four consecutive segment descriptions.
For the two chunk-level types, order supervision joins two segment descriptions of the matching chunk in temporal order with a randomly chosen connective (\eg ``Then,'') and swaps them to form the negative query.
This separately constructed two-event query is used for the order objective, while retrieval uses the segment description or CoM$^2$ query of the sample.
For 40-second clips, the four descriptions are joined in the same way and shuffled to form the negative query.
We combine these movie samples with the training splits of VideoComp-ANet~\cite{kim2025videocomp}, ActivityNet Captions~\cite{krishna2017dense}, MSR-VTT~\cite{xu2016msrvtt}, MSVD~\cite{chen2011msvd}, and CiA-Charades~\cite{bagad2025lift}.
\cref{tab:train_samples} lists the query, video input, negative videos, and negative query of each sample type.
VideoComp-ANet uses its provided negative paragraphs. MSR-VTT and MSVD have no negative query and do not contribute to $\mathcal{L}_\mathrm{order}$.
For ActivityNet Captions, we swap two non-overlapping event captions.
We first discard pairs in which either caption contains an explicit order cue (an initial temporal adverb or pronoun, or words such as ``again'' and ``finally'') or whose captions begin with different article types.
We then remove the pairs that a text-only linear probe on the query embeddings of the original embedder orders most confidently, until its cross-validated accuracy falls to 52\%.
The three movie types and the five public-data types are sampled with equal probability.

For the two chunk-level movie types, the three negative videos are hard-negative chunks of the same movie mined once before fine-tuning, and the remaining chunks of that movie are added as candidates through cached global embeddings and segment representations of the original embedder, without gradients.
The same samples and negatives are used for all backbones.

We reserve approximately 10\% of the training units for fitting adaptive similarity fusion, using movie chunks and source videos for the other datasets as the holdout units.
Movie queries are excluded from embedder training if their positive or selected hard-negative chunks belong to this holdout, leaving 25,597 generated single-segment queries and 3,463 CoM$^2$ queries in the sampling pools.
Held-out chunks may still appear as additional candidates through fixed cached representations of the original embedder.

\begin{table*}[t]
\centering
\caption{Training sample types. Every sample has one matching video and three negative videos encoded by the updated embedder. Negative videos are sampled randomly except for the hard-negative chunks. Size is the number of sampling units after removing the fusion holdout. Negative query is $q^{-}$ in $\mathcal{L}_\mathrm{order}$.}
\label{tab:train_samples}
\setlength{\tabcolsep}{4pt}
\resizebox{\textwidth}{!}{%
\begin{tabular}{lllllr}
\toprule
Sample type & Query & Video input & Negative videos & Negative query & Size \\
\midrule
Movie: segment desc. & one segment description & 3-min chunk, 180 fr., $K{=}18$ & 3 hard-negative chunks, same movie & two descriptions, swapped & 25,597 queries \\
Movie: CoM$^2$ query & CoM$^2$ training query & 3-min chunk, 180 fr., $K{=}18$ & 3 hard-negative chunks, same movie & two descriptions, swapped & 3,463 queries \\
Movie: 40-s clip & four consecutive descriptions & 40-s clip, 16 of 40 fr. (uniform), $K{=}4$ & 3 clips from other chunks, same movie & the four descriptions, shuffled & 1,978 chunks \\
\midrule
VideoComp-ANet & positive paragraph & annotated clip, 16 fr., $K{=}4$ & 3 clips from other videos & VideoComp negative paragraph & 14,496 items \\
ActivityNet Captions & paragraph of all event captions & full video, 16--180 fr., $K$ as in \cref{sec:supp_input} & 3 other videos & two event captions, swapped & 1,601 videos \\
MSR-VTT & one caption & full clip, 16 fr., $K{=}4$ & 3 other videos & none & 2,700 videos \\
MSVD & one caption & full clip, 16 fr., $K{=}4$ & 3 other videos & none & 1,080 videos \\
CiA-Charades & action description & action clip, 16 fr., $K{=}4$ & 1 opposite-action clip, 2 other-action clips & opposite action description & 14,410 clips \\
\bottomrule
\end{tabular}}
\end{table*}

\subsection{Input Sampling and Segments}
\label{sec:supp_input}
Video segment representations follow \cref{sec:diag_setup}.
Videos are sampled uniformly over their full duration at approximately one frame per second, with the frame count limited to between 16 and 180, so that videos longer than three minutes are sampled more sparsely.
For a video of duration $d$, we target a segment duration of 10\,s and set $K = \operatorname{round}(d / 10\,\mathrm{s})$, clipped to $[1,18]$.
A three-minute chunk therefore has 18 segments, and the upper bound yields longer segments for longer inputs.
Each of the $K$ segments pools the video tokens of a contiguous range of temporal positions, with boundaries at $\operatorname{round}(kT/K)$ for $T$ temporal positions.
Frame counts for each training sample type are listed in \cref{tab:train_samples}.
For short-clip benchmarks using 16 uniformly sampled frames, we use $K = 4$ to retain multiple temporal positions per segment under the sparser sampling.

\subsection{Embedder Training}
\label{sec:supp_training}
We use $\tau=0.05$ for global retrieval, local retrieval, and global similarity regularization, and $\tau=0.03$ for order discrimination. The smooth-alignment parameter is $\gamma=0.02$.
For global similarity regularization, we use $M=64$ additional cached videos alongside the four encoded candidates.
It is applied to samples from the five public datasets in \cref{sec:supp_training_data} (VideoComp-ANet, ActivityNet Captions, MSR-VTT, MSVD, and CiA-Charades) and not to the three movie sample types.
All four loss terms have unit weight.
LoRA uses rank 16, scaling $\alpha=32$, and dropout 0.05.
For both Qwen and WeMM, we adapt the attention query, key, value, and output projections and the MLP gate, up, and down projections.
For WeMM's linear-attention layers, we additionally target the \texttt{in\_proj\_qkv}, \texttt{in\_proj\_z}, and \texttt{out\_proj} modules.
The vision encoder is frozen.
We use AdamW with learning rate $2.8\times10^{-4}$, zero weight decay, 25 warmup steps followed by linear decay, and gradient clipping at 1.0.
Training runs for 750 updates with an effective batch size of 32.

\subsection{Adaptive Similarity Fusion and Evaluation}
\label{sec:supp_fusion}
\cref{tab:fusion_features} lists the eight fusion features: five scalar features and a three-dimensional one-hot indicator of the matching format (video retrieval, classification, or selection between two descriptions of a video).
The format identifies the candidate arrangement rather than a benchmark identity and is also defined for fusion-training samples.
The features are computed once for each query and its candidate set, not separately for each candidate, because the same weights $\mathbf{w}(q,\mathcal{C})$ in \cref{eq:fusion} are applied to all candidates.
When the candidate videos have different numbers of segments, the segment-count feature is the mean number of segments over the candidates.
When the candidates are descriptions rather than videos, as in VideoComp and TemporalBench, the three text features (query length, sentence count, and order word) are averaged over the candidate descriptions.
The resulting feature vectors are standardized using means and standard deviations from the fusion-training data.
\begin{table}[t]
\centering
\caption{Fusion features. The first five are scalars and the matching format is a three-dimensional one-hot indicator, giving eight dimensions.}
\label{tab:fusion_features}
\small
\setlength{\tabcolsep}{3pt}
\begin{tabular*}{\columnwidth}{@{\extracolsep{\fill}}lll@{}}
\toprule
Feature & Definition & Transform \\
\midrule
Query length & query tokens $n$ & $\log(1+n)$ \\
Sentence count & sentence-ending marks ($\geq 1$) & log \\
Order word & temporal connective (\eg \emph{then}) & binary \\
Segment count & video segments $K$ & log \\
Candidate count & candidates & log \\
Matching format & retrieval / classification / pair & one-hot \\
\bottomrule
\end{tabular*}
\end{table}

The similarity standardization in \cref{eq:score_standardization} uses $\epsilon=10^{-8}$ and population standard deviations.
All tasks use the same fixed per-similarity statistics computed from the fusion-training splits, with equal weight per split.
The two-layer MLP $h_\psi$ has dimensions $8\!\rightarrow\!32\!\rightarrow\!3$, with a ReLU hidden activation and softmax output. Its final linear layer is initialized to zero, yielding equal initial similarity weights.
We fit adaptive similarity fusion with $\tau=0.1$ using Adam at learning rate $3\times10^{-3}$ and weight decay $10^{-4}$ for up to 400 updates, selecting the checkpoint by loss on a 10\% validation subset of the fusion-training data.

\paragraph{Evaluation and statistical reporting.}
Unless otherwise specified, all methods share evaluation queries, candidates, and relevance labels.
Each embedder is trained once with seed 0.
The fusion MLP is then trained three times on that embedder with seeds 0, 1, and 2, and we report the mean of the three resulting metrics.
Fusion-seed variation does not measure embedder-training variation, and small differences between point estimates alone do not establish statistical significance.
Across the twelve benchmarks in \cref{tab:exp_stat_main} and the four backbones, the standard deviation over fusion seeds is below 0.7 on 43 of the 48 benchmark--backbone pairs and never exceeds 2.3.
For differences between two systems evaluated on the same items, we report 95\% paired bootstrap intervals from 2,000 resamples.
Resampling units are movies for CoM$^2$, MovieStory101, and LVBench, source videos for TemporalBench-short, and individual queries or description pairs otherwise.
Metrics computed from the same evaluation items, such as the overall and order accuracies of a VideoComp subset, share the same resamples, so that the interval of an average accounts for their correlation. Different benchmarks are resampled independently.
The intervals for the differences between \method{} and the original embedder with global similarity are reported in \cref{sec:supp_backbone_adaptation}, and those for the ablations in \cref{sec:supp_ablation_results}.
These intervals reflect evaluation-set variability only.

\section{Benchmarks and Baselines}
\label{sec:supp_benchmarks}
\subsection{Evaluation Benchmarks}
\label{sec:supp_benchmark_details}
\cref{tab:benchmarks} summarizes the evaluation benchmarks.
\begin{table*}[t]
\centering
\caption{Evaluation benchmarks. Length is mean candidate duration. Train marks data used for embedder training or for fitting adaptive similarity fusion.}
\label{tab:benchmarks}
\setlength{\tabcolsep}{4pt}
\resizebox{\textwidth}{!}{%
\begin{tabular}{llllrrrll c}
\toprule
Group & Benchmark & Query & Target & \#Queries & \#Candidates & Length & Input & Metric & Train \\
\midrule
\multirow{4}{*}{Order / multiple events}
 & VideoComp-ANet & paragraph pair & clip & 765 & 2 & 99.3\,s & 16 fr. & product of per-type acc. & \checkmark \\
 & VideoComp-YC2 & paragraph pair & clip & 1,122 & 2 & 235.6\,s & 16 fr. & product of per-type acc. & \\
 & TemporalBench short & caption pair & video & 9,867 & 2 & 8.3\,s & 16 fr. & binary acc. & \\
 & TemporalBench long & caption pair & video & 5,485 & 2 & 97.8\,s & 1\,fps & binary acc. & \\
\midrule
\multirow{2}{*}{Direction of one action}
 & CiA (Charades) & action sentence & clip & 56 & 196 & 8.3\,s & 16 fr. & chiral mAP & \checkmark \\
 & CiA-EPIC & action sentence & clip & 132 & 47 & 1.8\,s & 16 fr. & chiral mAP & \\
\midrule
\multirow{3}{*}{Long-video chunk retrieval}
 & CoM$^2$ & sentence & clip & 3,014 & 39.7 & 177.9\,s & 1\,fps & R@1 & \checkmark \\
 & MovieStory101 & question & clip & 6,935 & 36.0 & 177.5\,s & 1\,fps & R@1 & \\
 & LVBench & question & clip & 1,547 & 22.9 & 176.5\,s & 1\,fps & R@1 & \\
\midrule
\multirow{5}{*}{Clip and paragraph retrieval}
 & MSR-VTT & caption & video & 1,000 & 1,000 & 15.7\,s & 16 fr. & R@1 & \checkmark \\
 & DiDeMo & paragraph & video & 1,004 & 1,004 & 50.1\,s & 1\,fps & R@1 & \\
 & YouCook2 clip & step sentence & clip & 3,178 & 3,178 & 22.0\,s & 16 fr. & R@1 & \\
 & ActivityNet & paragraph & video & 4,917 & 4,917 & 118.6\,s & 1\,fps & R@1 & \checkmark \\
 & YouCook2 & paragraph & video & 398 & 398 & 312.1\,s & 1\,fps & R@1 & \\
\bottomrule
\end{tabular}}
\end{table*}

\par\medskip

\paragraph{Candidate sets and duration.}
The candidate count is the full gallery size for video retrieval, the average number of chunks from the same movie or video for long-video chunk retrieval, all clips of an action and its opposite for CiA, and two descriptions for VideoComp and TemporalBench.
Long videos are split into three-minute chunks with shorter final chunks. The source movies or videos average 117.8, 104.7, and 67.3\,min for CoM$^2$, MovieStory101, and LVBench, respectively.

\paragraph{Inputs and relevance.}
Frame sampling and segments follow \cref{sec:supp_input}.
A MovieStory101 chunk is relevant if it overlaps the annotated evidence by at least 90\,s.
LVBench accepts all chunks tied for the largest evidence overlap.

\paragraph{Annotation sources.}
MovieStory101 is introduced by StoryTeller~\cite{he2024storyteller}, and our fixed-chunk evaluation follows the movie-RAG setup of \cite{kim2026movierag}.
CiA uses the action-direction evaluation of \cite{bagad2025lift,bagad2026tara} over Charades~\cite{sigurdsson2016charades} and EPIC-KITCHENS~\cite{damen2018epickitchens}.
CiA denotes Charades in both the main event-order discrimination comparison and the main ablation table (\cref{tab:exp_temporal,tab:exp_losses}). Additional EPIC-KITCHENS comparisons are reported in \cref{tab:exp_cia_epic,tab:exp_ablation_full}.

\paragraph{Metrics.}
VideoComp reports the product of three per-type accuracies (chance 12.5\%), and TemporalBench reports binary accuracy (chance 50\%).
CiA uses chiral mAP following TARA, and other retrieval tasks use R@1.

\subsection{Baseline Protocols}
\label{sec:supp_baselines}

\paragraph{Model size.}
The main tables report nominal backbone scales for MLLM embedders and approximate parameter counts for the other methods.
For feature-based methods, parameter counts include the frozen feature extractors.
For example, MS-SL and DreamPRVR are listed as 0.4B because they include the I3D and RoBERTa-large feature extractors.

\paragraph{Original embedders.}
Qwen3-VL-Embedding~\cite{li2026qwen3vl} (2B and 8B) and WeMM~\cite{zhou2026wemm} (2B and 9B) use the released embedders with global similarity.

\paragraph{SigLIP 2 and PE-Core G.}
SigLIP 2~\cite{tschannen2025siglip2} and PE-Core G~\cite{bolya2025perception} use the released \texttt{timm/ViT-L-16-SigLIP2-384} and \texttt{timm/PE-Core-bigG-14-448} checkpoints zero-shot with their native 384- and 448-pixel preprocessing.
We uniformly sample up to eight frames, normalize and average their image embeddings, and rank candidates by cosine similarity to the text embedding.

\paragraph{SMART.}
SMART~\cite{zhang2026smart} denotes its training-free variant, evaluated with the released implementation on the original Qwen3-VL-Embedding-2B, using the unweighted sum of global similarity and token-level late interaction.
It uses the final-layer hidden states directly, without segment pooling.

\paragraph{Event-order discrimination baselines.}
TARA~\cite{bagad2026tara} uses the released bpiyush/TARA checkpoint with its EOL video and text prompts through a local Tarsier2-compatible wrapper, and ranks candidates by normalized global embedding similarity.
It uses 16 sampled frames on VideoComp and CiA and the benchmark input settings otherwise.
TACT~\cite{bagad2023tact} uses the released VideoCLIP checkpoint post-pretrained on TEMPO-TL with its native S3D input, which keeps at most 32 one-second video features, uniformly subsampled for longer videos.
Its text encoder reads at most 61 tokens.

\paragraph{TF-PRVR.}
TF-PRVR~\cite{kim2026tfprvr} is evaluated in its published setting, on frozen OpenAI CLIP ViT-L/14 features at 224 resolution, using a local port of the released implementation with the ActivityNet and Charades configurations without target-evaluation tuning.
Query correction uses the mean feature of each dataset's training captions, excluding evaluation queries.
Since the published frame rate is not stated, frames are sampled so that the mean number per video matches the published average candidate count, giving 1.4 fps on ActivityNet and 4.6 fps on Charades-STA.
This setup gives R@1/SumR of 16.6/184.6 on ActivityNet and 2.5/80.2 on Charades-STA, versus the published 17.5/193.9 and 2.6/80.8.
CoM$^2$, MovieStory101, and LVBench use the ActivityNet configuration and caption mean on the same 180-second chunks sampled at 1 fps.

\paragraph{PRVR baselines.}
MS-SL~\cite{dong2022prvr} and DreamPRVR~\cite{li2026dreamprvr} use their released ActivityNet Captions checkpoints and the inference procedure of the released implementations, ranking the same candidate videos or movie chunks as the other methods.
Inputs use 1,024-dimensional I3D features of 16-frame snippets and RoBERTa-large query token features.
To validate this setup, we reproduce the published R@1 of both methods with the released features and query texts on ActivityNet~\cite{krishna2017dense} (7.1 and 8.7) and, with the released Charades-STA checkpoints, on Charades-STA~\cite{gao2017tall} (1.8 and 2.6).
CoM$^2$, MovieStory101, and LVBench use the ActivityNet checkpoints without retraining or tuning on target data, with I3D features re-extracted from the original files using the released extraction procedure.

\section{Diagnosis Details}
\label{sec:supp_diagnosis}
\label{sec:supp_qwen_diagnosis}
We extend the two diagnoses of \cref{sec:diagnosis} to additional backbones and add control comparisons.

\subsection{Event-Order Discrimination across Embedders}
\label{sec:supp_order_controls}
\label{sec:supp_embedders}
\cref{tab:exp_order_controls} reports the controlled comparisons of \cref{sec:diag_order} for four original embedders (a), Qwen 2B (b), and WeMM 2B (c), using the same segment rule.
With global similarity, all four original embedders are only weakly sensitive to event order, reaching at most 57.8\% on swapped queries and 62.0\% on reversed and half-swapped videos.
The weak sensitivity to event order therefore holds for both backbones and both model sizes.
Training raises order similarity on the three order-changing comparisons for both backbones.

\paragraph{Controls without order cues.}
The controls test whether preferences also arise when event order provides no reason to favor one candidate.
Preserved swap compares the original and half-swapped videos for event pairs that lie in the same half, so the swap leaves their order unchanged.
A preference for the original video may therefore reflect other factors, such as the abrupt cut introduced by the swap.
Other video scores the two queries of a swapped-query pair against an unrelated video, which neither describes, testing a preference for one description independent of the relevant video.
For both controls, 50\% is a no-preference reference.
With original global similarity, half-swapped-video accuracy is close to Preserved swap on all four embedders (62.0\% and 59.2\% for WeMM 2B), suggesting that original-video preference is not specific to event order.
For trained order similarity, half-swapped-video accuracy is 68.4\% and 70.4\% on Qwen and WeMM, compared with 52.3\% and 54.8\% on Preserved swap.
On Other video, WeMM 2B order similarity changes little with training (55.9\% to 57.1\%), while swapped-query accuracy rises from 70.7\% to 81.6\%.
Together, these controls support the sensitivity of trained order similarity on WeMM 2B to video event order.

\begin{table}[t]
\centering
\caption{Performance on controlled event-order discrimination with ActivityNet Captions (\%). Swapped query, Reversed video, and Half-swapped video change the event order. Preserved swap and Other video are controls with a 50\% no-preference reference. (a) Global similarity of four original embedders. (b) Qwen 2B and (c) WeMM 2B, where the original global rows are those in (a). WeMM entries use individual similarities without adaptive similarity fusion.}
\label{tab:exp_order_controls}
\label{tab:exp_order_controls_wemm}
\label{tab:diagnosis_embedders}
\small
\setlength{\tabcolsep}{3pt}
\resizebox{\columnwidth}{!}{%
\begin{tabular}{@{}lccccc@{}}
\toprule
 & \shortstack{Swapped\\query} & \shortstack{Reversed\\video} & \shortstack{Half-swapped\\video} & \shortstack{Preserved\\swap} & \shortstack{Other\\video} \\
\midrule
\multicolumn{6}{l}{\textit{(a) Original embedders, global similarity}} \\
Qwen3-VL-Emb. (2B) & 51.2 & 57.0 & 60.1 & 60.1 & 44.1 \\
Qwen3-VL-Emb. (8B) & 57.8 & 56.8 & 60.5 & 60.3 & 46.8 \\
WeMM-2B & 52.5 & 59.0 & 62.0 & 59.2 & 34.3 \\
WeMM-9B & 53.8 & 60.8 & 60.2 & 57.3 & 34.5 \\
\midrule
\multicolumn{6}{l}{\textit{(b) Qwen 2B, original embedder}} \\
Order similarity & 68.2 & 69.0 & 68.0 & 55.1 & 45.4 \\
Adaptive similarity fusion & 59.9 & 61.8 & 63.6 & 59.9 & 43.2 \\
\multicolumn{6}{l}{\textit{\phantom{(b) }Qwen 2B, trained embedder}} \\
Global similarity & 66.6 & 53.4 & 50.6 & 51.1 & 55.2 \\
Order similarity & 81.5 & 71.6 & 68.4 & 52.3 & 58.9 \\
Adaptive similarity fusion & 77.8 & 64.0 & 60.7 & 52.0 & 57.9 \\
\midrule
\multicolumn{6}{l}{\textit{(c) WeMM 2B, original embedder}} \\
Order similarity & 70.7 & 67.9 & 68.3 & 56.5 & 55.9 \\
\multicolumn{6}{l}{\textit{\phantom{(c) }WeMM 2B, trained embedder}} \\
Global similarity & 56.7 & 56.6 & 57.4 & 53.3 & 35.2 \\
Order similarity & \textbf{81.6} & \textbf{73.0} & \textbf{70.4} & 54.8 & 57.1 \\
\bottomrule
\end{tabular}}
\end{table}

\subsection{Query Coverage and Surrounding Context}
\label{sec:supp_coverage}
\cref{tab:exp_query_analysis}(a) reports the coverage diagnosis of \cref{sec:diag_partial} for Qwen 2B, Qwen 8B, and WeMM 9B, with the same queries and coverage groups.
Global, Local, and Order use the original embedder of each backbone, and \method{} uses the corresponding trained embedder with adaptive similarity fusion.
The WeMM 2B diagnosis in \cref{fig:diagnosis}b differs in using the trained local similarity without fusion.
For all three backbones, R@1 with original global similarity is lowest below 10\% coverage (22.9\%, 29.6\%, and 30.8\%), where \method{} raises it to 44.4\%, 47.8\%, and 50.6\%.
The difficulty of low-coverage queries for global similarity, and the gain from \method{}, therefore hold across backbones and model sizes.

\paragraph{Fixed event, varying context.}
Panel (a) cannot tell whether low-coverage queries are harder because of the content surrounding the event or because short events are harder to retrieve, since each group contains different queries.
Panel (b) holds the query and target event fixed while varying the duration of both target and distractor videos.
For each of the 1,058 CoM$^2$ queries whose event lasts at most 30\,s, we cut three versions of the target video, 60, 120, and 180\,s long, all centered on the same event.
The other chunks of the movie are cut to the same length around their centers and serve as distractors. Chunks overlapping the 180\,s target are excluded.
As candidate duration increases, R@1 with original global similarity falls by 24.4 (50.6\% to 26.2\%), whereas \method{} falls by only 14.5 (67.7\% to 53.2\%) and remains highest in every setting.

\begin{table}[t]
\centering
\caption{Performance on partial-relevance retrieval by query coverage (a) and surrounding context (b) (R@1, \%). Global, Local, and Order use the original embedder of each backbone. Panel (b) uses Qwen 2B.}
\label{tab:exp_query_analysis}
\small
\setlength{\tabcolsep}{2pt}
\begin{tabular}{@{}lccccc@{}}
\toprule
Subset & Queries & Global & Local & Order & \method{} \\
\midrule
\multicolumn{6}{l}{\textit{(a) CoM$^2$ query coverage, Qwen 2B}} \\
$<10\%$ & 533 & 22.9 & 34.1 & 26.8 & \textbf{44.4} \\
$10$--$25\%$ & 1,037 & 31.4 & 42.0 & 31.7 & \textbf{51.2} \\
$25$--$50\%$ & 848 & 38.9 & 41.7 & 31.8 & \textbf{54.0} \\
$\geq50\%$ & 486 & 45.9 & 38.1 & 23.9 & \textbf{51.1} \\
\multicolumn{6}{l}{\textit{\phantom{(a) }CoM$^2$ query coverage, Qwen 8B}} \\
$<10\%$ & 533 & 29.6 & 37.9 & 27.2 & \textbf{47.8} \\
$10$--$25\%$ & 1,037 & 36.9 & 41.9 & 30.6 & \textbf{57.5} \\
$25$--$50\%$ & 848 & 44.9 & 38.6 & 32.0 & \textbf{59.6} \\
$\geq50\%$ & 486 & 50.4 & 31.1 & 27.0 & \textbf{59.0} \\
\multicolumn{6}{l}{\textit{\phantom{(a) }CoM$^2$ query coverage, WeMM 9B}} \\
$<10\%$ & 533 & 30.8 & 40.3 & 35.5 & \textbf{50.6} \\
$10$--$25\%$ & 1,037 & 36.9 & 50.0 & 42.9 & \textbf{59.2} \\
$25$--$50\%$ & 848 & 47.3 & 47.8 & 46.0 & \textbf{61.4} \\
$\geq50\%$ & 486 & 54.9 & 45.1 & 41.6 & \textbf{61.0} \\
\midrule
\multicolumn{6}{l}{\textit{(b) Increasing context with a fixed query and event, Qwen 2B}} \\
Short context (60\,s) & 1,058 & 50.6 & 56.4 & 48.7 & \textbf{67.7} \\
Medium context (120\,s) & 1,058 & 33.0 & 48.9 & 38.4 & \textbf{59.7} \\
Long context (180\,s) & 1,058 & 26.2 & 42.3 & 32.8 & \textbf{53.2} \\
\bottomrule
\end{tabular}
\end{table}

\section{Full Results}
\label{sec:supp_experiments}
We break down the main results by task category and retrieval setting for the four backbones, and separate the effects of fusion from those of embedder training.

\subsection{Event-Order Discrimination}
\label{sec:supp_temporal_details}
We analyze where the temporal gains of main \cref{tab:exp_temporal} arise across the four backbones.
On both VideoComp datasets (\cref{tab:exp_temporal_full_vc}), event-order accuracy, the distinction that the order objective targets, improves on all four backbones and more than action replacement and segment mismatch. On WeMM 2B, it improves by 22.5 on VC-ANet and 19.8 on VC-YC2.
CiA improves on both domains (\cref{tab:exp_temporal_full_cia}), although Retrieval FT is higher than \method{} for both 2B backbones.
On TemporalBench broken down by source dataset (\cref{tab:exp_temporal_full_tb_domains}), \method{} improves accuracy in 45 of the 48 dataset--backbone pairs across the short and long splits.

\begin{table*}[t]
\centering
\caption{Performance on VideoComp by task (accuracy, \%). All is the product of the three task accuracies, expressed as a percentage. Parentheses show changes from the corresponding original backbone, computed from the displayed values.}
\label{tab:exp_temporal_full_vc}
\footnotesize
\setlength{\tabcolsep}{3pt}
\begin{tabular}{lccccccccc}
\toprule
& & \multicolumn{4}{c}{VideoComp-ANet} & \multicolumn{4}{c}{VideoComp-YC2} \\
\cmidrule(lr){3-6}\cmidrule(lr){7-10}
Method & Size & \shortstack{Event\\order} & \shortstack{Action\\replacement} & \shortstack{Segment\\mismatch} & All & \shortstack{Event\\order} & \shortstack{Action\\replacement} & \shortstack{Segment\\mismatch} & All \\
\midrule
\multicolumn{10}{l}{\textbf{Models}} \\
SigLIP 2~\cite{tschannen2025siglip2} & 0.9B & 44.5 & 57.5 & 62.5 & 16.0 & 49.1 & 56.5 & 69.6 & 19.3 \\
PE-Core G~\cite{bolya2025perception} & 2.4B & 53.1 & 70.5 & 59.2 & 22.2 & 45.3 & 51.0 & 72.0 & 16.6 \\
SMART~\cite{zhang2026smart} & 2B & 54.3 & 80.0 & 67.0 & 29.1 & 51.4 & 74.4 & 81.7 & 31.2 \\
TARA~\cite{bagad2026tara} & 7B & 60.9 & 80.0 & 68.3 & 33.3 & 54.2 & 77.8 & 76.4 & 32.2 \\
TACT~\cite{bagad2023tact} & 0.2B & 51.2 & 60.5 & 66.7 & 20.6 & 49.6 & 56.5 & 85.1 & 23.8 \\
\midrule
\multicolumn{10}{l}{\textbf{Backbone comparisons}} \\
Qwen3-VL-Emb. & 2B & 47.3 & 78.0 & 65.0 & 24.0 & 48.1 & 68.0 & 80.9 & 26.5 \\
\hspace{0.5em}+ Retrieval FT &  & 51.6 & 71.5 & 67.0 & 24.7 & 50.1 & 70.0 & 80.1 & 28.1 \\
\rowcolor{gray!12}
\hspace{0.5em}\textbf{+ \method{} (Ours)} &  & \scorechange{75.9}{+28.6} & \scorechange{84.8}{+6.8} & \scorechange{69.8}{+4.8} & \scorechange{44.9}{+20.9} & \scorechange{75.8}{+27.7} & \scorechange{78.0}{+10.0} & \scorechange{82.2}{+1.3} & \scorechange{48.6}{+22.1} \\
Qwen3-VL-Emb. & 8B & 49.2 & 77.5 & 69.6 & 26.5 & 52.9 & 72.3 & 84.0 & 32.1 \\
\rowcolor{gray!12}
\hspace{0.5em}\textbf{+ \method{} (Ours)} &  & \scorechange{\textbf{80.2}}{+31.0} & \scorechange{88.0}{+10.5} & \scorechange{71.8}{+2.2} & \scorechange{50.7}{+24.2} & \scorechange{79.4}{+26.5} & \scorechange{82.7}{+10.4} & \scorechange{87.8}{+3.8} & \scorechange{57.7}{+25.6} \\
WeMM & 2B & 57.4 & 76.5 & 74.4 & 32.7 & 49.4 & 70.3 & 84.3 & 29.3 \\
\hspace{0.5em}+ Retrieval FT &  & 60.9 & 75.0 & 73.8 & 33.7 & 48.6 & 66.9 & 84.0 & 27.3 \\
\rowcolor{gray!12}
\hspace{0.5em}\textbf{+ \method{} (Ours)} &  & \scorechange{79.9}{+22.5} & \scorechange{83.5}{+7.0} & \scorechange{74.6}{+0.2} & \scorechange{49.8}{+17.1} & \scorechange{69.2}{+19.8} & \scorechange{79.6}{+9.3} & \scorechange{\textbf{88.0}}{+3.7} & \scorechange{48.5}{+19.2} \\
WeMM & 9B & 60.2 & 82.0 & \textbf{77.7} & 38.3 & 56.7 & 78.1 & 84.6 & 37.5 \\
\rowcolor{gray!12}
\hspace{0.5em}\textbf{+ \method{} (Ours)} &  & \scorechange{79.7}{+19.5} & \scorechange{\textbf{89.8}}{+7.8} & \scorechange{76.7}{-1.0} & \scorechange{\textbf{54.9}}{+16.6} & \scorechange{\textbf{81.0}}{+24.3} & \scorechange{\textbf{87.8}}{+9.7} & \scorechange{87.6}{+3.0} & \scorechange{\textbf{62.3}}{+24.8} \\
\bottomrule
\end{tabular}
\end{table*}

\begin{table}[t]
\centering
\caption{Performance on CiA by domain (chiral mAP, \%). Parentheses show changes from the corresponding original backbone, computed from the displayed values.}
\label{tab:exp_cia_epic}
\label{tab:exp_temporal_full_cia}
\footnotesize
\setlength{\tabcolsep}{3pt}
\begin{tabular}{lccc}
\toprule
Method & Size & Charades & EPIC-KITCHENS \\
\midrule
\multicolumn{4}{l}{\textbf{Models}} \\
SigLIP 2~\cite{tschannen2025siglip2} & 0.9B & 52.2 & 56.4 \\
PE-Core G~\cite{bolya2025perception} & 2.4B & 52.7 & 56.2 \\
SMART~\cite{zhang2026smart} & 2B & 54.6 & 58.4 \\
TARA~\cite{bagad2026tara} & 7B & 70.5 & \textbf{80.3} \\
TACT~\cite{bagad2023tact} & 0.2B & 52.4 & 57.9 \\
\midrule
\multicolumn{4}{l}{\textbf{Backbone comparisons}} \\
Qwen3-VL-Emb. & 2B & 55.0 & 59.4 \\
\hspace{0.5em}+ Retrieval FT &  & 77.7 & 70.4 \\
\rowcolor{gray!12}
\hspace{0.5em}\textbf{+ \method{} (Ours)} &  & \scorechange{74.8}{+19.8} & \scorechange{69.3}{+9.9} \\
Qwen3-VL-Emb. & 8B & 62.1 & 63.2 \\
\rowcolor{gray!12}
\hspace{0.5em}\textbf{+ \method{} (Ours)} &  & \scorechange{78.8}{+16.7} & \scorechange{73.6}{+10.4} \\
WeMM & 2B & 61.9 & 63.5 \\
\hspace{0.5em}+ Retrieval FT &  & 80.1 & 75.0 \\
\rowcolor{gray!12}
\hspace{0.5em}\textbf{+ \method{} (Ours)} &  & \scorechange{78.9}{+17.0} & \scorechange{72.8}{+9.3} \\
WeMM & 9B & 65.6 & 68.3 \\
\rowcolor{gray!12}
\hspace{0.5em}\textbf{+ \method{} (Ours)} &  & \scorechange{\textbf{81.9}}{+16.3} & \scorechange{79.5}{+11.2} \\
\bottomrule
\end{tabular}
\end{table}

\begin{table*}[t]
\centering
\caption{Performance on TemporalBench by source dataset (binary accuracy, \%), for the short split (top) and the long split (bottom). Parentheses show changes from the corresponding original backbone, computed from the displayed values.}
\label{tab:exp_temporal_full_tb_domains}
\footnotesize
\setlength{\tabcolsep}{3pt}
\textbf{TemporalBench-short}\par\smallskip
\begin{tabular}{lccccccccc}
\toprule
Method & Size & All & ActivityNet & COIN & Charades & EgoExo4D & FineGym & \shortstack{Movie\\description} & Oops \\
\midrule
\multicolumn{10}{l}{\textbf{Models}} \\
SigLIP 2~\cite{tschannen2025siglip2} & 0.9B & 52.9 & 56.5 & 50.5 & 49.5 & 53.4 & 47.8 & 58.1 & 54.3 \\
PE-Core G~\cite{bolya2025perception} & 2.4B & 54.9 & 57.6 & 54.5 & 51.4 & 55.7 & 46.4 & 61.3 & 57.4 \\
SMART~\cite{zhang2026smart} & 2B & 61.4 & 66.3 & 59.7 & 61.2 & 63.2 & 52.9 & 65.8 & 62.0 \\
TARA~\cite{bagad2026tara} & 7B & 62.6 & 65.1 & 62.0 & 60.4 & 64.3 & 55.5 & 67.6 & 63.5 \\
TACT~\cite{bagad2023tact} & 0.2B & 51.4 & 53.6 & 54.7 & 52.0 & 51.1 & 44.0 & 52.4 & 52.8 \\
\midrule
\multicolumn{10}{l}{\textbf{Backbone comparisons}} \\
Qwen3-VL-Emb. & 2B & 59.9 & 65.0 & 57.4 & 60.3 & 60.8 & 53.3 & 64.5 & 59.6 \\
\hspace{0.5em}+ Retrieval FT &  & 58.6 & 63.2 & 57.5 & 58.3 & 58.6 & 52.3 & 63.6 & 58.0 \\
\rowcolor{gray!12}
\hspace{0.5em}\textbf{+ \method{} (Ours)} &  & \scorechange{63.0}{+3.1} & \scorechange{68.4}{+3.4} & \scorechange{62.4}{+5.0} & \scorechange{65.3}{+5.0} & \scorechange{62.3}{+1.5} & \scorechange{52.4}{-0.9} & \scorechange{68.0}{+3.5} & \scorechange{64.9}{+5.3} \\
Qwen3-VL-Emb. & 8B & 60.8 & 66.6 & 56.5 & 57.2 & 60.9 & 58.2 & 65.9 & 60.7 \\
\rowcolor{gray!12}
\hspace{0.5em}\textbf{+ \method{} (Ours)} &  & \scorechange{67.4}{+6.6} & \scorechange{70.0}{+3.4} & \scorechange{68.1}{+11.6} & \scorechange{66.8}{+9.6} & \scorechange{67.3}{+6.4} & \scorechange{60.0}{+1.8} & \scorechange{70.7}{+4.8} & \scorechange{69.7}{+9.0} \\
WeMM & 2B & 63.1 & 66.9 & 61.4 & 63.4 & 61.4 & 56.3 & 69.6 & 64.4 \\
\hspace{0.5em}+ Retrieval FT &  & 58.6 & 60.4 & 58.6 & 56.9 & 57.3 & 55.9 & 62.7 & 58.2 \\
\rowcolor{gray!12}
\hspace{0.5em}\textbf{+ \method{} (Ours)} &  & \scorechange{66.5}{+3.4} & \scorechange{69.1}{+2.2} & \scorechange{67.3}{+5.9} & \scorechange{63.6}{+0.2} & \scorechange{66.3}{+4.9} & \scorechange{57.8}{+1.5} & \scorechange{71.6}{+2.0} & \scorechange{69.9}{+5.5} \\
WeMM & 9B & 69.0 & 74.1 & 70.6 & 67.7 & 66.0 & 62.9 & 73.3 & 69.8 \\
\rowcolor{gray!12}
\hspace{0.5em}\textbf{+ \method{} (Ours)} &  & \scorechange{\textbf{71.4}}{+2.4} & \scorechange{\textbf{75.5}}{+1.4} & \scorechange{\textbf{72.6}}{+2.0} & \scorechange{\textbf{70.3}}{+2.6} & \scorechange{\textbf{71.5}}{+5.5} & \scorechange{\textbf{63.5}}{+0.6} & \scorechange{\textbf{74.5}}{+1.2} & \scorechange{\textbf{72.5}}{+2.7} \\
\bottomrule
\end{tabular}
\par\medskip
\textbf{TemporalBench-long}\par\smallskip
\begin{tabular}{lccccccc}
\toprule
Method & Size & All & ActivityNet & COIN & Charades & EgoExo4D & FineGym \\
\midrule
\multicolumn{8}{l}{\textbf{Models}} \\
SigLIP 2~\cite{tschannen2025siglip2} & 0.9B & 50.3 & 53.0 & 49.9 & 45.9 & 49.7 & 53.6 \\
PE-Core G~\cite{bolya2025perception} & 2.4B & 51.7 & 54.9 & 51.7 & 48.9 & 51.4 & 47.7 \\
SMART~\cite{zhang2026smart} & 2B & 54.3 & 58.3 & 54.7 & 52.3 & 56.2 & 34.7 \\
TARA~\cite{bagad2026tara} & 7B & 58.5 & 64.4 & 57.9 & 57.0 & 55.0 & 62.8 \\
TACT~\cite{bagad2023tact} & 0.2B & 49.1 & 51.8 & 48.8 & 45.7 & 49.8 & 44.9 \\
\midrule
\multicolumn{8}{l}{\textbf{Backbone comparisons}} \\
Qwen3-VL-Emb. & 2B & 53.0 & 54.9 & 55.1 & 48.5 & 55.1 & 35.5 \\
\hspace{0.5em}+ Retrieval FT &  & 52.0 & 55.9 & 51.9 & 52.9 & 48.6 & 53.7 \\
\rowcolor{gray!12}
\hspace{0.5em}\textbf{+ \method{} (Ours)} &  & \scorechange{56.8}{+3.8} & \scorechange{59.7}{+4.8} & \scorechange{56.3}{+1.2} & \scorechange{55.6}{+7.1} & \scorechange{57.9}{+2.8} & \scorechange{47.7}{+12.2} \\
Qwen3-VL-Emb. & 8B & 55.0 & 57.8 & 58.3 & 55.0 & 53.0 & 40.2 \\
\rowcolor{gray!12}
\hspace{0.5em}\textbf{+ \method{} (Ours)} &  & \scorechange{58.9}{+3.9} & \scorechange{62.2}{+4.4} & \scorechange{57.3}{-1.0} & \scorechange{63.6}{+8.6} & \scorechange{59.3}{+6.3} & \scorechange{47.4}{+7.2} \\
WeMM & 2B & 48.4 & 58.1 & 43.0 & 53.6 & 43.3 & 57.9 \\
\hspace{0.5em}+ Retrieval FT &  & 47.5 & 49.1 & 44.2 & 54.5 & 43.4 & \textbf{65.0} \\
\rowcolor{gray!12}
\hspace{0.5em}\textbf{+ \method{} (Ours)} &  & \scorechange{\textbf{63.3}}{+14.9} & \scorechange{64.6}{+6.5} & \scorechange{\textbf{61.5}}{+18.5} & \scorechange{63.1}{+9.5} & \scorechange{\textbf{64.0}}{+20.7} & \scorechange{64.6}{+6.7} \\
WeMM & 9B & 47.8 & 62.2 & 44.1 & 51.8 & 40.9 & 46.3 \\
\rowcolor{gray!12}
\hspace{0.5em}\textbf{+ \method{} (Ours)} &  & \scorechange{58.5}{+10.7} & \scorechange{\textbf{65.3}}{+3.1} & \scorechange{55.7}{+11.6} & \scorechange{\textbf{65.1}}{+13.3} & \scorechange{59.3}{+18.4} & \scorechange{35.8}{-10.5} \\
\bottomrule
\end{tabular}
\end{table*}

\subsection{Partial-Relevance Retrieval and Downstream Tasks}
\label{sec:supp_downstream}
We test whether \method{} retrieves the relevant part of a long video and whether the selected evidence improves downstream grounding and QA.
\cref{tab:exp_partial_retrieval} measures relevant-chunk selection on CoM$^2$, MovieStory101, and LVBench using R@1.
\cref{tab:exp_downstream} measures temporal grounding and question answering from the selected chunk, extending main \cref{tab:exp_downstream_main} with grounding recall at IoU thresholds of 0.3, 0.5, and 0.7.
The downstream setup follows \cref{sec:exp_setup}, with each retriever passing only its top-1 chunk to a fixed downstream model.
For CoM$^2$, we evaluate the first predicted interval on the original movie timeline over 3,014 queries.
QA accuracy uses 6,935 MovieStory101 and 1,547 LVBench questions.
\method{} improves chunk retrieval R@1 on all four backbones, and downstream grounding and QA improve on all four backbones as well.
On WeMM 2B, CoM$^2$ R@1 improves by 16.0 and the downstream mIoU by 10.7.
\begin{table}[t]
\centering
\caption{Performance on partial-relevance chunk retrieval (R@1, \%). CoM$^2$ uses descriptions, and MovieStory101 and LVBench use questions. Avg. is the arithmetic mean of the three displayed metrics. Size includes frozen feature extractors for feature-based methods. Retrieval FT denotes standard retrieval fine-tuning of the corresponding backbone.}
\label{tab:exp_partial_retrieval}
\small
\setlength{\tabcolsep}{1.5pt}
\begin{tabular}{@{}lccccc@{}}
\toprule
Method & Size & \shortstack{CoM$^2$} & \shortstack{MovieStory101} & \shortstack{LVBench} & Avg. \\
\midrule
\multicolumn{6}{l}{\textbf{Models}} \\
SigLIP 2 & 0.9B & 24.7 & 9.7 & 24.2 & 19.53 \\
PE-Core G & 2.4B & 28.9 & 10.4 & 24.8 & 21.37 \\
SMART & 2B & 36.3 & 17.2 & 30.7 & 28.07 \\
MS-SL & 0.4B & 11.0 & 5.8 & 16.5 & 11.10 \\
DreamPRVR & 0.4B & 11.2 & 6.8 & 16.8 & 11.60 \\
TF-PRVR & 0.4B & 38.6 & 15.7 & 31.6 & 28.63 \\
\midrule
\multicolumn{6}{l}{\textbf{Backbone comparisons}} \\
Qwen3-VL-Emb. & 2B & 34.5 & 18.6 & 31.3 & 28.13 \\
\hspace{1.5em}+ Retrieval FT &  & 36.2 & 13.2 & 26.2 & 25.20 \\
\rowcolor{gray!12}
\hspace{1.5em}\textbf{+ \method{}} &  & 50.6 & 20.5 & 34.1 & 35.07 \\
Qwen3-VL-Emb. & 8B & 40.4 & 22.0 & 35.0 & 32.47 \\
\rowcolor{gray!12}
\hspace{1.5em}\textbf{+ \method{}} &  & 56.3 & 24.8 & 37.3 & 39.47 \\
WeMM & 2B & 36.3 & 19.3 & 32.7 & 29.43 \\
\hspace{1.5em}+ Retrieval FT &  & 37.0 & 20.1 & 30.4 & 29.17 \\
\rowcolor{gray!12}
\hspace{1.5em}\textbf{+ \method{}} &  & 52.3 & 25.3 & 37.0 & 38.20 \\
WeMM & 9B & 42.2 & 23.8 & 35.2 & 33.73 \\
\rowcolor{gray!12}
\hspace{1.5em}\textbf{+ \method{}} &  & \textbf{58.4} & \textbf{30.3} & \textbf{39.2} & \textbf{42.63} \\
\bottomrule
\end{tabular}
\end{table}

\begin{table*}[t]
\centering
\caption{Performance on downstream temporal grounding and question answering using the top-1 retrieved chunk (\%). The downstream models are fixed across retrievers. Retrieval FT denotes standard retrieval fine-tuning of the corresponding backbone.}
\label{tab:exp_downstream}
\small
\setlength{\tabcolsep}{5pt}
\begin{tabular}{@{}lccccccc@{}}
\toprule
Retriever & Size & \multicolumn{4}{c}{CoM$^2$} & MovieStory101 & LVBench \\
\cmidrule(lr){3-6}
 & & mIoU & R@1, IoU$\geq$0.3 & R@1, IoU$\geq$0.5 & R@1, IoU$\geq$0.7 & QA Acc. & QA Acc. \\
\midrule
\multicolumn{8}{l}{\textbf{Models}} \\
SigLIP 2 & 0.9B & 13.8 & 19.4 & 14.3 & 8.7 & 32.3 & 40.9 \\
PE-Core G & 2.4B & 16.6 & 23.4 & 17.5 & 10.6 & 31.6 & 41.9 \\
SMART & 2B & 21.3 & 29.9 & 21.9 & 13.8 & 40.6 & 45.1 \\
MS-SL & 0.4B & 6.4 & 9.0 & 6.5 & 4.0 & 28.5 & 36.8 \\
DreamPRVR & 0.4B & 6.7 & 9.5 & 6.7 & 4.1 & 28.6 & 38.2 \\
TF-PRVR & 0.4B & 22.9 & 32.1 & 23.9 & 14.9 & 36.7 & 44.5 \\
\midrule
\multicolumn{8}{l}{\textbf{Backbone comparisons}} \\
Qwen3-VL-Emb. & 2B & 19.9 & 28.2 & 20.5 & 12.6 & 42.6 & 44.3 \\
\hspace{1.5em}+ Retrieval FT &  & 21.2 & 30.1 & 22.4 & 14.1 & 37.6 & 41.8 \\
\rowcolor{gray!12}
\hspace{1.5em}\textbf{+ \method{}} &  & 30.1 & 42.3 & 31.3 & 20.6 & 43.2 & 45.1 \\
Qwen3-VL-Emb. & 8B & 23.3 & 32.8 & 24.2 & 14.9 & 43.4 & 46.8 \\
\rowcolor{gray!12}
\hspace{1.5em}\textbf{+ \method{}} &  & 33.4 & 47.2 & 35.5 & 22.2 & 44.7 & 47.4 \\
WeMM & 2B & 20.4 & 29.1 & 21.3 & 12.6 & 40.6 & 44.6 \\
\hspace{1.5em}+ Retrieval FT &  & 22.0 & 31.0 & 23.1 & 14.6 & 43.1 & 43.6 \\
\rowcolor{gray!12}
\hspace{1.5em}\textbf{+ \method{}} &  & 31.1 & 44.0 & 32.8 & 20.7 & 46.1 & 46.8 \\
WeMM & 9B & 24.0 & 34.2 & 24.6 & 15.0 & 44.1 & 46.9 \\
\rowcolor{gray!12}
\hspace{1.5em}\textbf{+ \method{}} &  & \textbf{34.7} & \textbf{49.1} & \textbf{36.8} & \textbf{23.2} & \textbf{48.9} & \textbf{48.4} \\
\bottomrule
\end{tabular}
\end{table*}

\subsection{Clip and Paragraph Retrieval}
\label{sec:supp_clip_paragraph}
We test whether the gains in long-video chunk retrieval extend to clip and paragraph retrieval.
\cref{tab:exp_general} reports DiDeMo~\cite{hendricks2017didemo} and ActivityNet paragraph retrieval and YouCook2 clip and paragraph retrieval.
\method{} improves YouCook2 paragraph R@1 and the four-metric average on all four backbones, while the other three benchmarks change little. On WeMM 2B, YouCook2 paragraph R@1 improves by 13.2 and the average by 1.9.
The gains therefore extend to YouCook2 paragraph retrieval but not uniformly to clip and paragraph retrieval.
\begin{table}[t]
\centering
\caption{Performance on clip and paragraph retrieval (R@1, \%). Avg. is the mean of the four metrics. Parentheses show changes from the corresponding original backbone.}
\label{tab:exp_general}
\small
\setlength{\tabcolsep}{0.75pt}
\begin{tabular}{lcccccc}
\toprule
Method & Size & \shortstack{DiDeMo} & \shortstack{YC2\\clip} & \shortstack{ANet\\paragraph} & \shortstack{YC2\\paragraph} & Avg. \\
\midrule
\multicolumn{7}{l}{\textbf{Models}} \\
SigLIP 2~\cite{tschannen2025siglip2} & 0.9B & 35.4 & 18.2 & 27.9 & 25.9 & 26.9 \\
PE-Core G~\cite{bolya2025perception} & 2.4B & 44.6 & 22.8 & 41.5 & 38.9 & 37.0 \\
SMART~\cite{zhang2026smart} & 2B & 61.4 & 28.9 & 66.7 & 64.3 & 55.3 \\
\midrule
\multicolumn{7}{l}{\textbf{Backbone comparisons}} \\
Qwen3-VL-Emb. & 2B & 58.3 & 29.3 & 64.4 & 53.5 & 51.4 \\
\hspace{0.5em}+ Retrieval FT &  & 56.8 & 27.2 & 61.4 & 50.0 & 48.9 \\
\rowcolor{gray!12}
\hspace{0.5em}\textbf{+ \method{} (Ours)} &  & \scorechange{57.9}{-0.4} & \scorechange{29.3}{+0.0} & \scorechange{67.3}{+2.9} & \scorechange{77.6}{+24.1} & 58.0 \\
Qwen3-VL-Emb. & 8B & 63.2 & 34.5 & 70.5 & 72.1 & 60.1 \\
\rowcolor{gray!12}
\hspace{0.5em}\textbf{+ \method{} (Ours)} &  & \scorechange{62.3}{-0.9} & \scorechange{33.5}{-1.0} & \scorechange{73.0}{+2.5} & \scorechange{\textbf{78.2}}{+6.1} & 61.8 \\
WeMM & 2B & 71.5 & 36.6 & 78.0 & 57.5 & 60.9 \\
\hspace{0.5em}+ Retrieval FT &  & 66.4 & 35.2 & 70.8 & 56.3 & 57.2 \\
\rowcolor{gray!12}
\hspace{0.5em}\textbf{+ \method{} (Ours)} &  & \scorechange{68.6}{-2.9} & \scorechange{35.7}{-0.9} & \scorechange{76.1}{-1.9} & \scorechange{70.7}{+13.2} & 62.8 \\
WeMM & 9B & \textbf{79.8} & \textbf{42.0} & \textbf{81.5} & 70.9 & 68.6 \\
\rowcolor{gray!12}
\hspace{0.5em}\textbf{+ \method{} (Ours)} &  & \scorechange{78.4}{-1.4} & \scorechange{41.0}{-1.0} & \scorechange{80.1}{-1.4} & \scorechange{76.9}{+6.0} & \textbf{69.1} \\
\bottomrule
\end{tabular}
\end{table}

\subsection{Effects of Fusion and Training across Backbones}
\label{sec:supp_backbone_adaptation}
We separate the benefit of using local and order similarities from the additional benefit of learning their representations.
\cref{tab:exp_transfer} compares original global similarity, fusion with the original embedder, and fusion with the trained embedder.
Fusion alone improves both VideoComp Order metrics and CoM$^2$ R@1 on all four backbones, and embedder training provides further gains on all three metrics.
On WeMM 2B, fusion alone raises CoM$^2$ R@1 by 8.3, and training adds a further 7.7.
\begin{table}[t]
\centering
\caption{Performance of fusion and embedder training across backbones (\%). VC columns report order accuracy, and CoM$^2$ reports chunk retrieval R@1.}
\label{tab:exp_transfer}
\small
\setlength{\tabcolsep}{2pt}
\newlength{\transferfirsta}\settowidth{\transferfirsta}{Original + fusion}
\begin{tabular}{@{}l*{3}{>{\centering\arraybackslash}p{\dimexpr(\columnwidth-\transferfirsta-6\tabcolsep)/3\relax}}@{}}
\toprule
Configuration & \shortstack{VC-ANet\\Order} & \shortstack{VC-YC2\\Order} & \shortstack{CoM$^2$\\R@1} \\
\midrule
\multicolumn{4}{l}{\textit{Qwen3-VL-Emb. (2B)}} \\
Original global & 47.3 & 48.1 & 34.5 \\
Original + fusion & 58.1 & 60.1 & 43.1 \\
\rowcolor{gray!12}
\method{} & \textbf{75.9} & \textbf{75.8} & \textbf{50.6} \\
\midrule
\multicolumn{4}{l}{\textit{Qwen3-VL-Emb. (8B)}} \\
Original global & 49.2 & 52.9 & 40.4 \\
Original + fusion & 61.2 & 54.7 & 46.5 \\
\rowcolor{gray!12}
\method{} & \textbf{80.2} & \textbf{79.4} & \textbf{56.3} \\
\midrule
\multicolumn{4}{l}{\textit{WeMM-2B}} \\
Original global & 57.4 & 49.4 & 36.3 \\
Original + fusion & 69.7 & 53.8 & 44.6 \\
\rowcolor{gray!12}
\method{} & \textbf{79.9} & \textbf{69.2} & \textbf{52.3} \\
\midrule
\multicolumn{4}{l}{\textit{WeMM-9B}} \\
Original global & 60.2 & 56.7 & 42.2 \\
Original + fusion & 62.8 & 58.9 & 49.9 \\
\rowcolor{gray!12}
\method{} & \textbf{79.7} & \textbf{81.0} & \textbf{58.4} \\
\bottomrule
\end{tabular}
\end{table}

\cref{tab:exp_stat_main} reports paired bootstrap intervals for \method{} minus original global similarity, using the protocol in \cref{sec:supp_fusion}.
CoM$^2$, MovieStory101, and LVBench in this table use chunk retrieval R@1, not downstream grounding or QA.
On all four backbones, the improvement of \method{} is statistically significant on every event-order and chunk-retrieval benchmark and on the twelve-benchmark average, with the entire 95\% interval above zero.
\begin{table*}[t]
\centering
\caption{Differences between \method{} and the original embedder with global similarity, with 95\% paired bootstrap intervals in brackets. Bold marks intervals that exclude zero. Event-order and clip and paragraph retrieval metrics follow main \cref{tab:exp_temporal} and \cref{tab:exp_general}. CoM$^2$, MovieStory101, and LVBench report chunk retrieval R@1 (\cref{tab:exp_partial_retrieval}), not downstream temporal grounding or question answering. The last row is the difference of the twelve-benchmark means. Differences are computed from the displayed scores, and intervals from unrounded scores.}
\label{tab:exp_stat_main}
\small
\setlength{\tabcolsep}{6pt}
\begin{tabular}{@{}lcccc@{}}
\toprule
Benchmark & Qwen 2B & Qwen 8B & WeMM 2B & WeMM 9B \\
\midrule
VC-ANet & \textbf{$+$20.9} {\scriptsize [$+$15.8, $+$26.2]} & \textbf{$+$24.2} {\scriptsize [$+$18.8, $+$30.1]} & \textbf{$+$17.1} {\scriptsize [$+$11.6, $+$22.7]} & \textbf{$+$16.6} {\scriptsize [$+$11.8, $+$21.4]} \\
VC-YC2 & \textbf{$+$22.1} {\scriptsize [$+$17.0, $+$27.3]} & \textbf{$+$25.6} {\scriptsize [$+$20.4, $+$30.8]} & \textbf{$+$19.2} {\scriptsize [$+$14.5, $+$24.2]} & \textbf{$+$24.8} {\scriptsize [$+$19.6, $+$30.1]} \\
TB-short & \textbf{$+$3.1} {\scriptsize [$+$1.9, $+$4.3]} & \textbf{$+$6.6} {\scriptsize [$+$5.4, $+$7.9]} & \textbf{$+$3.4} {\scriptsize [$+$2.2, $+$4.5]} & \textbf{$+$2.4} {\scriptsize [$+$1.2, $+$3.4]} \\
TB-long & \textbf{$+$3.8} {\scriptsize [$+$2.2, $+$5.4]} & \textbf{$+$3.9} {\scriptsize [$+$2.3, $+$5.5]} & \textbf{$+$14.9} {\scriptsize [$+$13.4, $+$16.4]} & \textbf{$+$10.7} {\scriptsize [$+$9.2, $+$12.2]} \\
CiA Charades & \textbf{$+$19.8} {\scriptsize [$+$17.8, $+$21.8]} & \textbf{$+$16.7} {\scriptsize [$+$14.8, $+$18.7]} & \textbf{$+$17.0} {\scriptsize [$+$15.1, $+$18.9]} & \textbf{$+$16.3} {\scriptsize [$+$14.7, $+$17.8]} \\
CoM$^2$ & \textbf{$+$16.1} {\scriptsize [$+$13.9, $+$18.5]} & \textbf{$+$15.9} {\scriptsize [$+$13.1, $+$18.6]} & \textbf{$+$16.0} {\scriptsize [$+$13.6, $+$18.5]} & \textbf{$+$16.2} {\scriptsize [$+$13.9, $+$18.5]} \\
MovieStory101 & \textbf{$+$1.9} {\scriptsize [$+$0.5, $+$3.4]} & \textbf{$+$2.8} {\scriptsize [$+$1.1, $+$4.5]} & \textbf{$+$6.0} {\scriptsize [$+$4.2, $+$7.8]} & \textbf{$+$6.5} {\scriptsize [$+$4.7, $+$8.2]} \\
LVBench & \textbf{$+$2.8} {\scriptsize [$+$0.4, $+$5.0]} & \textbf{$+$2.3} {\scriptsize [$+$0.2, $+$4.6]} & \textbf{$+$4.3} {\scriptsize [$+$2.4, $+$6.2]} & \textbf{$+$4.0} {\scriptsize [$+$1.7, $+$6.4]} \\
DiDeMo & $-$0.4 {\scriptsize [$-$2.6, $+$1.8]} & $-$0.9 {\scriptsize [$-$3.0, $+$1.3]} & \textbf{$-$2.9} {\scriptsize [$-$4.8, $-$0.9]} & $-$1.4 {\scriptsize [$-$3.2, $+$0.4]} \\
YouCook2 clip & $+$0.0 {\scriptsize [$-$1.1, $+$1.2]} & \textbf{$-$1.0} {\scriptsize [$-$2.1, $-$0.0]} & $-$0.9 {\scriptsize [$-$2.0, $+$0.3]} & \textbf{$-$1.0} {\scriptsize [$-$2.1, $-$0.1]} \\
ActivityNet paragraph & \textbf{$+$2.9} {\scriptsize [$+$1.8, $+$3.9]} & \textbf{$+$2.5} {\scriptsize [$+$1.5, $+$3.5]} & \textbf{$-$1.9} {\scriptsize [$-$2.7, $-$1.1]} & \textbf{$-$1.4} {\scriptsize [$-$2.2, $-$0.7]} \\
YouCook2 paragraph & \textbf{$+$24.1} {\scriptsize [$+$19.7, $+$29.0]} & \textbf{$+$6.1} {\scriptsize [$+$1.9, $+$10.3]} & \textbf{$+$13.2} {\scriptsize [$+$9.6, $+$17.1]} & \textbf{$+$6.0} {\scriptsize [$+$2.8, $+$9.4]} \\
\midrule
Average & \textbf{$+$9.76} {\scriptsize [$+$8.94, $+$10.64]} & \textbf{$+$8.73} {\scriptsize [$+$7.84, $+$9.58]} & \textbf{$+$8.78} {\scriptsize [$+$7.98, $+$9.61]} & \textbf{$+$8.31} {\scriptsize [$+$7.49, $+$9.07]} \\
\bottomrule
\end{tabular}
\end{table*}

\section{Ablations}
\label{sec:supp_extended_results}
We examine which training objectives and similarities support event-order discrimination and partial-relevance retrieval, and whether their combination benefits from adaptive fusion.

\subsection{Ablation Protocols}
\label{sec:supp_ablation}

\paragraph{Global-similarity baselines.}
Retrieval FT fine-tunes the corresponding original backbone using only $\mathcal{L}_\mathrm{ret}$ with $\tau=0.05$.
It uses the same retrieval queries, positive and negative videos, data mixture, and fusion-holdout exclusion as \method{} (\cref{sec:supp_training_data}).
Initialization, LoRA configuration, frozen vision encoder, optimizer, learning-rate schedule, and input sampling are matched to \method{} (\cref{sec:supp_input,sec:supp_training}), with 750 updates and an effective batch size of 32.
At evaluation, it ranks candidates using global similarity alone, without local or order similarity or adaptive fusion.
Global retrieval + global order loss additionally contrasts the same positive and order-perturbed queries used by our order objective, but with global similarity in place of order similarity ($\tau=0.05$).
It otherwise follows the same training and evaluation settings as Retrieval FT.

\paragraph{Embedder and loss ablations.}
The original-embedder baseline combines the same three similarities as \method{} with adaptive similarity fusion, without embedder fine-tuning.
Each loss-removal variant starts from the same original embedder and retains the training samples, negative queries, and update budget while omitting the specified loss, and its adaptive similarity fusion is refit.

\paragraph{Similarity and fusion ablations.}
All configurations in the similarity and fusion rows of \cref{tab:exp_fusion,tab:exp_ablation_full} share the trained embedder, representations, centering, and similarity standardization.
The single-similarity rows rank candidates directly by the selected similarity.
Combination rows compare equal weights, training-selected fixed weights, and adaptive similarity fusion.
Similarity-removal variants refit adaptive similarity fusion using only the retained similarities without retraining the embedder.

\subsection{Full Ablation Results}
\label{sec:supp_ablation_results}
We first compare \method{} with global retrieval training that uses the same order supervision, then test the contribution of each objective across Qwen and WeMM.
The main ablations report VC-YC2, CoM$^2$ downstream temporal grounding mIoU, DiDeMo paragraph R@1, and CiA-Charades chiral mAP on WeMM 2B.
The full ablation tables instead report CoM$^2$ chunk retrieval R@1 and retain order-specific metrics for both VideoComp datasets and TemporalBench. Their averages include all twelve reported metrics.
TB-short Event Order is the accuracy on the Event Order category of TemporalBench-short.
\cref{tab:exp_ablation_full} reports the full Qwen 2B comparison of embedder training, losses, similarities, and fusion.
Applying the order objective to global similarity (Global retrieval + global order loss) also improves event-order discrimination, exceeding \method{} on VC-ANet (50.5 vs.\ 44.9).
However, its CoM$^2$ R@1 is lower (33.4 vs.\ 50.6), as are its MovieStory101, LVBench, MSR-VTT, and DiDeMo results.
Across the twelve metrics, \method{} is higher by 2.8 (95\% paired interval 1.7 to 4.0), showing a better overall balance across the evaluated capabilities.
\begin{table*}[t]
\centering
\caption{Full ablations of \method{} with Qwen 2B (\%). VC-ANet and VC-YC2 use the default metric, and Order columns report the specified subsets. CiA reports chiral mAP, and retrieval reports R@1. MovieStory101 uses questions and DiDeMo uses paragraph queries. Avg. is the arithmetic mean of all twelve reported metrics, including Order columns. \method{} combines the trained embedder with adaptive similarity fusion. Retrieval FT denotes standard retrieval fine-tuning.}
\label{tab:exp_ablation_full}
\scriptsize
\setlength{\tabcolsep}{0.8pt}
\newlength{\ablfullfirst}\settowidth{\ablfullfirst}{Adaptive fusion w/o global similarity}
\newlength{\ablfullunit}\setlength{\ablfullunit}{\dimexpr(\textwidth-\ablfullfirst-26\tabcolsep)*100/1335\relax}
\begin{tabular}{@{}l>{\centering\arraybackslash}p{1\ablfullunit}>{\centering\arraybackslash}p{1\ablfullunit}>{\centering\arraybackslash}p{1\ablfullunit}>{\centering\arraybackslash}p{1\ablfullunit}>{\centering\arraybackslash}p{1.3\ablfullunit}>{\centering\arraybackslash}p{1.05\ablfullunit}>{\centering\arraybackslash}p{0.82\ablfullunit}>{\centering\arraybackslash}p{0.8\ablfullunit}>{\centering\arraybackslash}p{1.6\ablfullunit}>{\centering\arraybackslash}p{1\ablfullunit}>{\centering\arraybackslash}p{1.08\ablfullunit}>{\centering\arraybackslash}p{0.95\ablfullunit}>{\centering\arraybackslash}p{0.75\ablfullunit}@{}}
\toprule
Configuration & \shortstack{VC-ANet} & \shortstack{VC-ANet\\Order} & \shortstack{VC-YC2} & \shortstack{VC-YC2\\Order} & \shortstack{TB-short\\Event Order} & \shortstack{CiA\\Charades} & \shortstack{CiA\\EPIC} & \shortstack{CoM$^2$} & \shortstack{MovieStory101} & \shortstack{LVBench} & \shortstack{MSR-VTT} & \shortstack{DiDeMo} & Avg. \\
\midrule
\multicolumn{14}{l}{\textbf{Embedder adaptation}} \\
Original global & 24.0 & 47.3 & 26.5 & 48.1 & 53.1 & 55.0 & 59.4 & 34.5 & 18.6 & 31.3 & \textbf{54.9} & 58.3 & 42.6 \\
Retrieval FT & 24.7 & 51.6 & 28.1 & 50.1 & 53.5 & \textbf{77.7} & 70.4 & 36.2 & 13.2 & 26.2 & 49.0 & 56.8 & 44.8 \\
Global retrieval + global order loss & \textbf{50.5} & 78.1 & 50.4 & 74.3 & 70.4 & 77.6 & \textbf{73.1} & 33.4 & 14.1 & 25.3 & 45.1 & 46.9 & 53.3 \\
Original + fusion & 32.9 & 58.1 & 35.8 & 60.1 & 58.4 & 54.9 & 59.1 & 43.1 & 20.3 & 33.1 & 54.7 & 58.6 & 47.4 \\
\rowcolor{gray!12}
\method{} & 44.9 & 75.9 & 48.6 & 75.8 & 69.1 & 74.8 & 69.3 & 50.6 & 20.5 & 34.1 & 52.1 & 57.9 & \textbf{56.1} \\
\midrule
\multicolumn{14}{l}{\textbf{Training objectives}} \\
w/o $\mathcal{L}_\mathrm{ret}$ & 47.4 & 77.9 & 48.1 & 74.6 & 69.5 & 63.9 & 63.2 & 50.8 & \textbf{22.8} & 34.0 & 53.5 & \textbf{60.3} & 55.5 \\
w/o $\mathcal{L}_\mathrm{local}$ & 48.2 & 75.5 & \textbf{53.4} & \textbf{78.2} & 70.1 & 75.3 & 68.6 & 44.1 & 17.4 & 32.4 & 52.4 & 58.0 & \textbf{56.1} \\
w/o $\mathcal{L}_\mathrm{order}$ & 31.3 & 55.6 & 35.3 & 59.5 & 57.9 & 75.3 & 68.5 & \textbf{51.5} & 18.9 & 32.7 & 54.5 & 58.8 & 50.0 \\
w/o $\mathcal{L}_\mathrm{reg}$ & 47.3 & \textbf{78.8} & 48.9 & 75.1 & 66.4 & 77.0 & 69.9 & 51.3 & 20.2 & 33.1 & 48.4 & 53.8 & 55.9 \\
\midrule
\multicolumn{14}{l}{\textbf{Similarities with the trained embedder}} \\
Global similarity only & 35.9 & 64.5 & 36.9 & 61.8 & 60.8 & 75.5 & 70.1 & 38.9 & 16.2 & 30.3 & 53.4 & 58.9 & 50.3 \\
Local similarity only & 33.9 & 59.4 & 28.9 & 61.3 & 58.3 & 77.2 & 70.8 & 48.5 & 18.0 & 31.1 & 47.0 & 55.2 & 49.1 \\
Order similarity only & 48.4 & 77.0 & 46.3 & 75.3 & \textbf{70.7} & 60.1 & 60.2 & 39.5 & 16.7 & 29.6 & 28.5 & 45.2 & 49.8 \\
Global + local (equal weights) & 36.4 & 63.7 & 33.6 & 62.6 & 60.4 & 77.0 & 70.5 & 50.2 & 19.0 & 32.4 & 51.6 & 58.5 & 51.3 \\
Global + order (equal weights) & 45.5 & 74.6 & 48.9 & 75.8 & \textbf{70.7} & 70.6 & 66.4 & 45.1 & 18.8 & 33.0 & 44.6 & 57.3 & 54.3 \\
\midrule
\multicolumn{14}{l}{\textbf{Fusion with the trained embedder}} \\
Equal fusion & 45.8 & 75.4 & 47.5 & 75.3 & 69.7 & 74.3 & 69.6 & 49.4 & 20.5 & 33.2 & 49.0 & 57.6 & 55.6 \\
Fixed fusion & 44.1 & 73.0 & 44.5 & 72.3 & 67.4 & 75.9 & 70.4 & 51.4 & 20.4 & \textbf{34.3} & 50.2 & 58.9 & 55.2 \\
Adaptive fusion w/o global similarity & 47.4 & 76.6 & 46.2 & 75.7 & 68.6 & 75.2 & 69.6 & 51.0 & 19.2 & 31.4 & 45.8 & 52.8 & 55.0 \\
Adaptive fusion w/o local similarity & 45.0 & 75.1 & 49.4 & 75.8 & 70.0 & 75.3 & 69.9 & 45.9 & 19.1 & 33.0 & 53.7 & 57.7 & 55.8 \\
Adaptive fusion w/o order similarity & 35.7 & 63.0 & 37.4 & 62.2 & 60.2 & 75.5 & 70.1 & 49.8 & 18.8 & 32.9 & 53.4 & 59.0 & 51.5 \\
\bottomrule
\end{tabular}
\end{table*}

\cref{tab:exp_ablation_wemm} reports the WeMM 2B loss and fusion ablations, and \cref{tab:exp_stat_ablation} provides paired bootstrap intervals for both backbones, including comparisons with equal and fixed fusion.
Each objective supports the capability it targets on both backbones, and the paired intervals for the following decreases all exclude zero.
Removing $\mathcal{L}_\mathrm{ret}$ lowers CiA-Charades chiral mAP by 10.9 on Qwen and 8.4 on WeMM.
Removing $\mathcal{L}_\mathrm{local}$ lowers CoM$^2$ R@1 by 6.5 and 8.4.
Removing $\mathcal{L}_\mathrm{order}$ lowers the four VideoComp metrics and TemporalBench-short Event Order, with VC-YC2 falling by 13.3 and 17.6.
Removing $\mathcal{L}_\mathrm{reg}$ lowers MSR-VTT R@1 by 3.7 and 4.1.
Adaptive fusion has a higher twelve-metric average than fixed fusion on both backbones, with paired intervals excluding zero.
Its advantage over equal fusion is supported on WeMM, while the interval includes zero on Qwen.
Adaptive fusion therefore gives the highest twelve-metric average among the three combination strategies on both backbones, combining the strengths of the three similarities across tasks.
\begin{table*}[t]
\centering
\caption{Full ablations of \method{} with WeMM 2B (\%). Columns, metrics, and the twelve-metric average follow \cref{tab:exp_ablation_full}. The loss ablations use adaptive similarity fusion, refit for each embedder.}
\label{tab:exp_ablation_wemm}
\scriptsize
\setlength{\tabcolsep}{0.8pt}
\newlength{\ablwemmfirst}\settowidth{\ablwemmfirst}{WeMM + \method{}}
\newlength{\ablwemmunit}\setlength{\ablwemmunit}{\dimexpr(\textwidth-\ablwemmfirst-26\tabcolsep)*100/1335\relax}
\begin{tabular}{@{}l>{\centering\arraybackslash}p{1\ablwemmunit}>{\centering\arraybackslash}p{1\ablwemmunit}>{\centering\arraybackslash}p{1\ablwemmunit}>{\centering\arraybackslash}p{1\ablwemmunit}>{\centering\arraybackslash}p{1.3\ablwemmunit}>{\centering\arraybackslash}p{1.05\ablwemmunit}>{\centering\arraybackslash}p{0.82\ablwemmunit}>{\centering\arraybackslash}p{0.8\ablwemmunit}>{\centering\arraybackslash}p{1.6\ablwemmunit}>{\centering\arraybackslash}p{1\ablwemmunit}>{\centering\arraybackslash}p{1.08\ablwemmunit}>{\centering\arraybackslash}p{0.95\ablwemmunit}>{\centering\arraybackslash}p{0.75\ablwemmunit}@{}}
\toprule
Configuration & \shortstack{VC-ANet} & \shortstack{VC-ANet\\Order} & \shortstack{VC-YC2} & \shortstack{VC-YC2\\Order} & \shortstack{TB-short\\Event Order} & \shortstack{CiA\\Charades} & \shortstack{CiA\\EPIC} & \shortstack{CoM$^2$} & \shortstack{MovieStory101} & \shortstack{LVBench} & \shortstack{MSR-VTT} & \shortstack{DiDeMo} & Avg. \\
\midrule
\rowcolor{gray!12}
WeMM + \method{} & 49.8 & \textbf{79.9} & 48.5 & 69.2 & 72.4 & \textbf{78.9} & 72.8 & 52.3 & 25.3 & \textbf{37.0} & \textbf{56.1} & 68.6 & \textbf{59.2} \\
\midrule
w/o $\mathcal{L}_\mathrm{ret}$ & 49.8 & 77.1 & 47.8 & 68.8 & \textbf{74.9} & 70.5 & 67.1 & \textbf{53.6} & 25.6 & 35.5 & 55.1 & \textbf{71.9} & 58.1 \\
w/o $\mathcal{L}_\mathrm{local}$ & \textbf{51.2} & 79.6 & \textbf{52.5} & \textbf{73.7} & 72.1 & 78.1 & 73.2 & 43.9 & 24.0 & 34.5 & 55.4 & 69.6 & 59.0 \\
w/o $\mathcal{L}_\mathrm{order}$ & 38.6 & 61.8 & 30.9 & 48.5 & 62.6 & 78.3 & \textbf{75.7} & 53.3 & 24.1 & 34.2 & 55.9 & 70.9 & 52.9 \\
w/o $\mathcal{L}_\mathrm{reg}$ & 50.1 & 79.7 & 47.7 & 69.6 & 72.7 & 78.6 & 75.3 & 51.9 & \textbf{25.9} & 36.0 & 52.0 & 67.9 & 59.0 \\
\midrule
Equal fusion & 49.1 & 78.5 & 44.1 & 66.9 & 72.6 & 77.2 & 71.2 & 53.2 & 25.4 & 36.4 & 51.5 & 68.9 & 57.9 \\
Fixed fusion & 48.3 & 78.5 & 44.2 & 66.7 & 72.6 & 77.4 & 71.4 & 53.4 & 25.4 & 36.7 & 52.0 & 69.3 & 58.0 \\
\bottomrule
\end{tabular}
\end{table*}

\begin{table*}[t]
\centering
\caption{\method{} minus each ablated configuration, with 95\% paired bootstrap intervals in brackets. Positive values favor \method{}. Bold marks intervals that exclude zero. Columns follow \cref{tab:exp_ablation_full}. Differences are computed from the displayed scores, and intervals from unrounded scores.}
\label{tab:exp_stat_ablation}
\scriptsize
\setlength{\tabcolsep}{0.8pt}
\begin{tabular*}{\textwidth}{@{\extracolsep{\fill}}lccccccccccccc@{}}
\toprule
Configuration & \shortstack{VC-ANet} & \shortstack{VC-ANet\\Order} & \shortstack{VC-YC2} & \shortstack{VC-YC2\\Order} & \shortstack{TB-short\\Event Order} & \shortstack{CiA\\Charades} & \shortstack{CiA\\EPIC} & \shortstack{CoM$^2$} & \shortstack{MovieStory101} & \shortstack{LVBench} & \shortstack{MSR-VTT} & \shortstack{DiDeMo} & Avg. \\
\midrule
\multicolumn{14}{l}{\textit{Qwen 2B}} \\
w/o $\mathcal{L}_\mathrm{ret}$ & \shortstack{$-$2.5\\{\tiny [$-$6.0, $+$0.9]}} & \shortstack{$-$2.0\\{\tiny [$-$5.6, $+$1.5]}} & \shortstack{$+$0.5\\{\tiny [$-$3.0, $+$4.1]}} & \shortstack{$+$1.2\\{\tiny [$-$2.4, $+$5.1]}} & \shortstack{$-$0.4\\{\tiny [$-$2.4, $+$1.5]}} & \shortstack{\textbf{$+$10.9}\\{\tiny [$+$9.5, $+$12.4]}} & \shortstack{\textbf{$+$6.1}\\{\tiny [$+$4.8, $+$7.5]}} & \shortstack{$-$0.2\\{\tiny [$-$1.6, $+$1.2]}} & \shortstack{\textbf{$-$2.3}\\{\tiny [$-$2.9, $-$1.5]}} & \shortstack{$+$0.1\\{\tiny [$-$1.6, $+$1.8]}} & \shortstack{$-$1.4\\{\tiny [$-$3.1, $+$0.1]}} & \shortstack{\textbf{$-$2.4}\\{\tiny [$-$4.2, $-$0.7]}} & \shortstack{$+$0.63\\{\tiny [$-$0.19, $+$1.46]}} \\
w/o $\mathcal{L}_\mathrm{local}$ & \shortstack{$-$3.3\\{\tiny [$-$7.0, $+$0.2]}} & \shortstack{$+$0.4\\{\tiny [$-$4.4, $+$4.8]}} & \shortstack{\textbf{$-$4.8}\\{\tiny [$-$8.3, $-$1.4]}} & \shortstack{$-$2.4\\{\tiny [$-$6.0, $+$1.2]}} & \shortstack{$-$1.0\\{\tiny [$-$2.7, $+$0.8]}} & \shortstack{$-$0.5\\{\tiny [$-$1.3, $+$0.2]}} & \shortstack{$+$0.7\\{\tiny [$-$0.5, $+$2.0]}} & \shortstack{\textbf{$+$6.5}\\{\tiny [$+$4.7, $+$8.3]}} & \shortstack{\textbf{$+$3.1}\\{\tiny [$+$2.4, $+$3.9]}} & \shortstack{$+$1.7\\{\tiny [$-$0.0, $+$3.5]}} & \shortstack{$-$0.3\\{\tiny [$-$2.0, $+$1.4]}} & \shortstack{$-$0.1\\{\tiny [$-$1.8, $+$1.6]}} & \shortstack{0.00\\{\tiny [$-$0.90, $+$0.88]}} \\
w/o $\mathcal{L}_\mathrm{order}$ & \shortstack{\textbf{$+$13.6}\\{\tiny [$+$8.7, $+$18.5]}} & \shortstack{\textbf{$+$20.3}\\{\tiny [$+$13.7, $+$26.7]}} & \shortstack{\textbf{$+$13.3}\\{\tiny [$+$9.3, $+$17.4]}} & \shortstack{\textbf{$+$16.3}\\{\tiny [$+$11.5, $+$21.2]}} & \shortstack{\textbf{$+$11.2}\\{\tiny [$+$8.8, $+$13.5]}} & \shortstack{$-$0.5\\{\tiny [$-$1.1, $+$0.2]}} & \shortstack{$+$0.8\\{\tiny [$-$0.2, $+$1.9]}} & \shortstack{$-$0.9\\{\tiny [$-$2.3, $+$0.3]}} & \shortstack{\textbf{$+$1.6}\\{\tiny [$+$0.9, $+$2.4]}} & \shortstack{$+$1.4\\{\tiny [$-$0.2, $+$3.2]}} & \shortstack{\textbf{$-$2.4}\\{\tiny [$-$4.1, $-$0.6]}} & \shortstack{$-$0.9\\{\tiny [$-$2.3, $+$0.7]}} & \shortstack{\textbf{$+$6.15}\\{\tiny [$+$4.95, $+$7.31]}} \\
w/o $\mathcal{L}_\mathrm{reg}$ & \shortstack{$-$2.4\\{\tiny [$-$5.2, $+$0.7]}} & \shortstack{$-$2.9\\{\tiny [$-$6.2, $+$0.6]}} & \shortstack{$-$0.3\\{\tiny [$-$3.4, $+$2.7]}} & \shortstack{$+$0.7\\{\tiny [$-$2.3, $+$3.9]}} & \shortstack{\textbf{$+$2.7}\\{\tiny [$+$0.8, $+$4.6]}} & \shortstack{\textbf{$-$2.2}\\{\tiny [$-$3.3, $-$1.3]}} & \shortstack{$-$0.6\\{\tiny [$-$1.8, $+$0.6]}} & \shortstack{$-$0.7\\{\tiny [$-$1.6, $+$0.0]}} & \shortstack{$+$0.3\\{\tiny [$-$0.3, $+$0.9]}} & \shortstack{$+$1.0\\{\tiny [$-$0.1, $+$2.2]}} & \shortstack{\textbf{$+$3.7}\\{\tiny [$+$2.0, $+$5.6]}} & \shortstack{\textbf{$+$4.1}\\{\tiny [$+$2.4, $+$5.8]}} & \shortstack{$+$0.28\\{\tiny [$-$0.44, $+$1.05]}} \\
Equal fusion & \shortstack{$-$0.9\\{\tiny [$-$4.1, $+$2.4]}} & \shortstack{$+$0.5\\{\tiny [$-$2.7, $+$3.7]}} & \shortstack{$+$1.1\\{\tiny [$-$1.8, $+$4.0]}} & \shortstack{$+$0.5\\{\tiny [$-$2.2, $+$3.2]}} & \shortstack{$-$0.6\\{\tiny [$-$2.0, $+$0.8]}} & \shortstack{$+$0.5\\{\tiny [$-$0.0, $+$1.0]}} & \shortstack{$-$0.3\\{\tiny [$-$1.2, $+$0.8]}} & \shortstack{\textbf{$+$1.2}\\{\tiny [$+$0.7, $+$1.6]}} & \shortstack{$+$0.0\\{\tiny [$-$0.3, $+$0.4]}} & \shortstack{\textbf{$+$0.9}\\{\tiny [$+$0.1, $+$1.8]}} & \shortstack{\textbf{$+$3.1}\\{\tiny [$+$1.4, $+$4.9]}} & \shortstack{$+$0.3\\{\tiny [$-$1.1, $+$1.8]}} & \shortstack{$+$0.53\\{\tiny [$-$0.11, $+$1.18]}} \\
Fixed fusion & \shortstack{$+$0.8\\{\tiny [$-$2.8, $+$4.4]}} & \shortstack{$+$2.9\\{\tiny [$-$0.9, $+$6.9]}} & \shortstack{\textbf{$+$4.1}\\{\tiny [$+$0.3, $+$7.9]}} & \shortstack{$+$3.5\\{\tiny [$-$0.3, $+$7.3]}} & \shortstack{\textbf{$+$1.7}\\{\tiny [$+$0.2, $+$3.2]}} & \shortstack{\textbf{$-$1.1}\\{\tiny [$-$1.5, $-$0.7]}} & \shortstack{\textbf{$-$1.1}\\{\tiny [$-$1.9, $-$0.1]}} & \shortstack{\textbf{$-$0.8}\\{\tiny [$-$1.5, $-$0.2]}} & \shortstack{$+$0.1\\{\tiny [$-$0.2, $+$0.5]}} & \shortstack{$-$0.2\\{\tiny [$-$0.8, $+$0.6]}} & \shortstack{\textbf{$+$1.9}\\{\tiny [$+$0.3, $+$3.6]}} & \shortstack{$-$1.0\\{\tiny [$-$2.4, $+$0.6]}} & \shortstack{\textbf{$+$0.90}\\{\tiny [$+$0.07, $+$1.74]}} \\
\midrule
\multicolumn{14}{l}{\textit{WeMM 2B}} \\
w/o $\mathcal{L}_\mathrm{ret}$ & \shortstack{$+$0.0\\{\tiny [$-$3.3, $+$3.3]}} & \shortstack{$+$2.8\\{\tiny [$-$0.3, $+$6.1]}} & \shortstack{$+$0.7\\{\tiny [$-$2.3, $+$3.7]}} & \shortstack{$+$0.4\\{\tiny [$-$2.9, $+$3.6]}} & \shortstack{\textbf{$-$2.5}\\{\tiny [$-$4.2, $-$0.8]}} & \shortstack{\textbf{$+$8.4}\\{\tiny [$+$7.2, $+$9.5]}} & \shortstack{\textbf{$+$5.7}\\{\tiny [$+$4.1, $+$7.4]}} & \shortstack{$-$1.3\\{\tiny [$-$3.0, $+$0.4]}} & \shortstack{$-$0.3\\{\tiny [$-$1.6, $+$1.1]}} & \shortstack{$+$1.5\\{\tiny [$+$0.0, $+$3.0]}} & \shortstack{$+$1.0\\{\tiny [$-$0.6, $+$2.5]}} & \shortstack{\textbf{$-$3.3}\\{\tiny [$-$4.9, $-$1.7]}} & \shortstack{\textbf{$+$1.09}\\{\tiny [$+$0.36, $+$1.84]}} \\
w/o $\mathcal{L}_\mathrm{local}$ & \shortstack{$-$1.4\\{\tiny [$-$5.1, $+$2.4]}} & \shortstack{$+$0.3\\{\tiny [$-$3.1, $+$4.1]}} & \shortstack{\textbf{$-$4.0}\\{\tiny [$-$6.9, $-$1.0]}} & \shortstack{\textbf{$-$4.5}\\{\tiny [$-$7.5, $-$1.6]}} & \shortstack{$+$0.3\\{\tiny [$-$1.6, $+$2.3]}} & \shortstack{\textbf{$+$0.8}\\{\tiny [$+$0.3, $+$1.3]}} & \shortstack{$-$0.4\\{\tiny [$-$1.7, $+$1.4]}} & \shortstack{\textbf{$+$8.4}\\{\tiny [$+$6.7, $+$10.0]}} & \shortstack{\textbf{$+$1.3}\\{\tiny [$+$0.3, $+$2.1]}} & \shortstack{\textbf{$+$2.5}\\{\tiny [$+$0.9, $+$4.2]}} & \shortstack{$+$0.7\\{\tiny [$-$0.7, $+$2.0]}} & \shortstack{$-$1.0\\{\tiny [$-$2.6, $+$0.5]}} & \shortstack{$+$0.25\\{\tiny [$-$0.44, $+$1.07]}} \\
w/o $\mathcal{L}_\mathrm{order}$ & \shortstack{\textbf{$+$11.2}\\{\tiny [$+$6.4, $+$16.2]}} & \shortstack{\textbf{$+$18.1}\\{\tiny [$+$12.3, $+$24.1]}} & \shortstack{\textbf{$+$17.6}\\{\tiny [$+$13.5, $+$21.9]}} & \shortstack{\textbf{$+$20.7}\\{\tiny [$+$15.4, $+$26.2]}} & \shortstack{\textbf{$+$9.8}\\{\tiny [$+$7.6, $+$12.0]}} & \shortstack{\textbf{$+$0.6}\\{\tiny [$+$0.1, $+$1.0]}} & \shortstack{\textbf{$-$2.9}\\{\tiny [$-$4.1, $-$1.6]}} & \shortstack{$-$1.0\\{\tiny [$-$2.4, $+$0.4]}} & \shortstack{\textbf{$+$1.2}\\{\tiny [$+$0.3, $+$2.1]}} & \shortstack{\textbf{$+$2.8}\\{\tiny [$+$1.4, $+$4.3]}} & \shortstack{$+$0.2\\{\tiny [$-$1.2, $+$1.4]}} & \shortstack{\textbf{$-$2.3}\\{\tiny [$-$3.8, $-$0.8]}} & \shortstack{\textbf{$+$6.33}\\{\tiny [$+$5.12, $+$7.59]}} \\
w/o $\mathcal{L}_\mathrm{reg}$ & \shortstack{$-$0.3\\{\tiny [$-$3.0, $+$2.3]}} & \shortstack{$+$0.2\\{\tiny [$-$2.1, $+$2.5]}} & \shortstack{$+$0.8\\{\tiny [$-$1.6, $+$3.3]}} & \shortstack{$-$0.4\\{\tiny [$-$3.0, $+$2.2]}} & \shortstack{$-$0.3\\{\tiny [$-$1.8, $+$1.2]}} & \shortstack{$+$0.3\\{\tiny [$-$0.4, $+$1.0]}} & \shortstack{\textbf{$-$2.5}\\{\tiny [$-$3.9, $-$0.9]}} & \shortstack{$+$0.4\\{\tiny [$-$0.8, $+$1.8]}} & \shortstack{$-$0.6\\{\tiny [$-$1.2, $+$0.0]}} & \shortstack{$+$1.0\\{\tiny [$-$0.1, $+$2.3]}} & \shortstack{\textbf{$+$4.1}\\{\tiny [$+$2.4, $+$5.9]}} & \shortstack{$+$0.7\\{\tiny [$-$1.1, $+$2.3]}} & \shortstack{$+$0.28\\{\tiny [$-$0.31, $+$0.91]}} \\
Equal fusion & \shortstack{$+$0.7\\{\tiny [$-$1.3, $+$2.9]}} & \shortstack{$+$1.4\\{\tiny [$-$0.2, $+$3.2]}} & \shortstack{\textbf{$+$4.4}\\{\tiny [$+$2.1, $+$6.9]}} & \shortstack{$+$2.3\\{\tiny [$-$0.3, $+$5.2]}} & \shortstack{$-$0.2\\{\tiny [$-$1.3, $+$0.9]}} & \shortstack{\textbf{$+$1.7}\\{\tiny [$+$1.1, $+$2.3]}} & \shortstack{\textbf{$+$1.6}\\{\tiny [$+$0.7, $+$2.7]}} & \shortstack{\textbf{$-$0.9}\\{\tiny [$-$1.7, $-$0.1]}} & \shortstack{$-$0.1\\{\tiny [$-$0.6, $+$0.4]}} & \shortstack{$+$0.6\\{\tiny [$-$0.4, $+$1.7]}} & \shortstack{\textbf{$+$4.6}\\{\tiny [$+$2.7, $+$6.4]}} & \shortstack{$-$0.3\\{\tiny [$-$2.0, $+$1.1]}} & \shortstack{\textbf{$+$1.32}\\{\tiny [$+$0.76, $+$1.90]}} \\
Fixed fusion & \shortstack{$+$1.5\\{\tiny [$-$0.6, $+$3.8]}} & \shortstack{$+$1.4\\{\tiny [$+$0.0, $+$3.1]}} & \shortstack{\textbf{$+$4.3}\\{\tiny [$+$1.5, $+$7.3]}} & \shortstack{$+$2.5\\{\tiny [$-$0.5, $+$5.7]}} & \shortstack{$-$0.2\\{\tiny [$-$1.3, $+$1.0]}} & \shortstack{\textbf{$+$1.5}\\{\tiny [$+$0.9, $+$2.0]}} & \shortstack{\textbf{$+$1.4}\\{\tiny [$+$0.4, $+$2.4]}} & \shortstack{\textbf{$-$1.1}\\{\tiny [$-$1.9, $-$0.2]}} & \shortstack{$-$0.1\\{\tiny [$-$0.6, $+$0.3]}} & \shortstack{$+$0.3\\{\tiny [$-$0.7, $+$1.5]}} & \shortstack{\textbf{$+$4.1}\\{\tiny [$+$2.1, $+$5.9]}} & \shortstack{$-$0.7\\{\tiny [$-$2.3, $+$0.7]}} & \shortstack{\textbf{$+$1.24}\\{\tiny [$+$0.67, $+$1.87]}} \\
\bottomrule
\end{tabular*}
\end{table*}

\section{Analyses}
\label{sec:supp_analysis}
We examine how retrieval decisions change, whether fusion can be restricted to the top-ranked candidates, and how performance depends on segment length.

\subsection{Retrieval Margins and Error Transitions}
\label{sec:supp_margin}
\begin{figure}[t]
\centering
\includegraphics[width=\columnwidth]{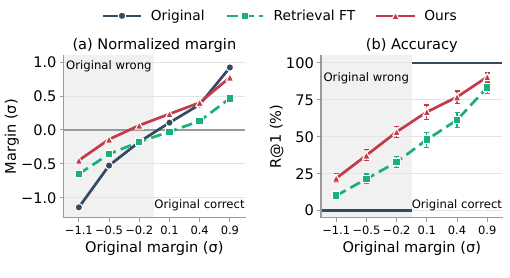}\par\vspace{-8pt}
\caption{CoM$^2$ retrieval by original-margin bin on WeMM 2B. (a) Normalized margin between the correct chunk and the highest-scoring incorrect chunk. (b) R@1 with query-level 95\% Wilson intervals. Margins are divided by each model's score standard deviation over the benchmark's candidate scores. Original and Retrieval FT use global similarity, and Ours denotes the fused similarity of \method{}.}
\label{fig:margin_wemm}
\vspace{-8pt}
\end{figure}

\begin{figure}[t]
\centering
\includegraphics[width=\columnwidth]{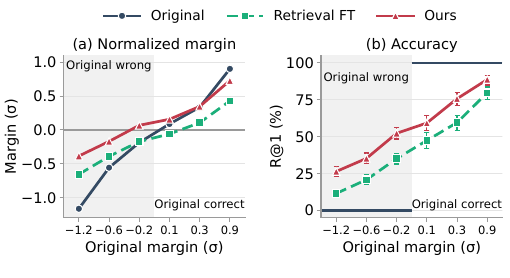}
\caption{Qwen 2B counterpart of \cref{fig:margin_wemm} on CoM$^2$. The binning, margin normalization, and query-level Wilson intervals follow \cref{fig:margin_wemm}. Ours denotes the fused similarity of \method{}.}
\label{fig:margin_qwen}
\end{figure}

We test whether \method{} corrects more original retrieval errors than Retrieval FT while retaining more correct retrievals.
\cref{fig:margin_wemm,fig:margin_qwen} compare original global similarity, Retrieval FT global similarity, and the fused similarity of \method{} on CoM$^2$.
For each query, the original margin is the original embedder's similarity to the correct chunk minus its highest similarity to an incorrect chunk, so it is negative when the original embedder retrieves a wrong chunk.
Queries are grouped into three bins of negative margins (original errors) and three of positive margins (original correct retrievals), and the three models are compared within each bin.
On WeMM, \method{} corrects 37.4\% of the original errors and retains 78.0\% of the original correct retrievals, compared with 21.4\% and 64.2\% for Retrieval FT.
On Qwen, the corresponding rates are 38.0\% and 74.6\% for \method{} and 22.5\% and 62.2\% for Retrieval FT.
\method{} therefore corrects more errors and retains more correct retrievals than Retrieval FT on both backbones.

\subsection{Fusion on Top-Ranked Candidates}
\label{sec:supp_shortlist}
Computing local and order similarities for every candidate adds cost in large galleries.
We therefore test a two-stage variant (\cref{tab:exp_shortlist}) that ranks all candidates by the trained global similarity and applies adaptive similarity fusion only to the top $k$.
Fusion features, including candidate count, are computed on the full candidate set.
The results in all other tables fuse all candidates.
With $k=10$, R@1 is within 0.6 of that obtained by fusing all candidates on the four benchmarks and both backbones, including the 4,917-video ActivityNet gallery. The top $k$ candidates contain the correct candidate for most queries, 91.1\% on CoM$^2$ with WeMM 2B.
These results support restricting fusion to the top $k$ candidates with little change in R@1 under the evaluated settings.
\begin{table}[t]
\centering
\caption{Performance of adaptive similarity fusion applied to the top-$k$ candidates by trained global similarity (R@1, \%). The last column fuses all candidates. CoM$^2$ has 39.7 candidate chunks per query on average.}
\label{tab:exp_shortlist}
\small
\setlength{\tabcolsep}{3pt}
\begin{tabular}{@{}lccccc@{}}
\toprule
Benchmark & Global & $k{=}5$ & $k{=}10$ & $k{=}20$ & All \\
\midrule
\multicolumn{6}{l}{\textit{Qwen 2B}} \\
CoM$^2$ & 38.9 & 49.2 & 50.0 & 50.5 & 50.6 \\
ActivityNet paragraph & 64.6 & 67.2 & 67.3 & 67.3 & 67.3 \\
DiDeMo & 58.9 & 58.1 & 57.9 & 57.9 & 57.9 \\
MSR-VTT & 53.4 & 52.4 & 52.2 & 52.1 & 52.1 \\
\midrule
\multicolumn{6}{l}{\textit{WeMM 2B}} \\
CoM$^2$ & 39.7 & 50.9 & 52.1 & 52.3 & 52.3 \\
ActivityNet paragraph & 75.4 & 76.1 & 76.1 & 76.1 & 76.1 \\
DiDeMo & 69.9 & 68.8 & 68.7 & 68.7 & 68.6 \\
MSR-VTT & 55.7 & 56.1 & 56.1 & 56.1 & 56.1 \\
\bottomrule
\end{tabular}
\end{table}

\subsection{Segment Length}
\label{sec:supp_segment_length}
We test how sensitive retrieval and event-order discrimination are to the temporal granularity of video representations.
\cref{tab:exp_segment_length} changes the video segments only at inference: the segment length for 1\,fps inputs in panel (a) and the number of segments for 16-frame clips in panel (b).
The embedder and adaptive similarity fusion stay trained with the default setting (\cref{sec:supp_input}).
In panel (a), R@1 of \method{} on CoM$^2$ changes little for segments of 4 to 30\,s, from 50.9 with the default 10\,s to 49.3 with 30\,s.
YouCook2 paragraph retrieval is more sensitive to coarse segments: R@1 is about 77 for segments of 4 to 10\,s but falls to 72.9 and 67.8 with 20 and 30\,s segments. ActivityNet paragraph retrieval changes little, from 67.3 with 10\,s to 65.7 with 30\,s.
In panel (b), using eight segments instead of four raises VideoComp accuracy by 1.1 on VC-ANet and 3.8 on VC-YC2, and two segments lower it by 0.9 and 2.4.
Without retraining, segments shorter than the default therefore leave R@1 almost unchanged on the three retrieval benchmarks, coarser segments notably lower YouCook2 paragraph retrieval, and more segments further improve VideoComp accuracy.
\begin{table}[t]
\centering
\caption{Performance by segment length at inference with Qwen 2B. The embedder and adaptive similarity fusion are trained with the default setting (10\,s segments, or 4 segments for 16-frame clips, marked $^\ast$) and are not retrained. Order and Local use the trained embedder. CoM$^2$ re-pools cached two-second token averages, so its default column differs slightly from \cref{tab:exp_partial_retrieval}.}
\label{tab:exp_segment_length}
\small
\setlength{\tabcolsep}{3pt}
\begin{tabular}{@{}lccccc@{}}
\toprule
\multicolumn{6}{l}{\textit{(a) Segment length, retrieval R@1 (\%)}} \\
 & 4\,s & 6\,s & 10\,s$^\ast$ & 20\,s & 30\,s \\
\midrule
CoM$^2$, Local & 48.6 & 48.3 & 48.6 & 49.3 & 48.2 \\
CoM$^2$, Order & 38.3 & 38.5 & 38.7 & 37.7 & 38.0 \\
\rowcolor{gray!12}
CoM$^2$, \method{} & 50.6 & 50.8 & 50.9 & 50.3 & 49.3 \\
\midrule
YouCook2 para., Order & 78.1 & 78.1 & 75.4 & 70.4 & 69.6 \\
\rowcolor{gray!12}
YouCook2 para., \method{} & 77.2 & 77.1 & 77.6 & 72.9 & 67.8 \\
\midrule
ActivityNet para., Order & 61.5 & 60.9 & 60.0 & 58.9 & 57.4 \\
\rowcolor{gray!12}
ActivityNet para., \method{} & 66.8 & 67.7 & 67.3 & 66.4 & 65.7 \\
\midrule
\multicolumn{6}{l}{\textit{(b) Segments per 16-frame clip, VideoComp (\%)}} \\
 & 2 & 4$^\ast$ & 8 & & \\
\midrule
VC-ANet, Order & 47.1 & 48.4 & 49.2 & & \\
\rowcolor{gray!12}
VC-ANet, \method{} & 44.0 & 44.9 & 46.0 & & \\
VC-YC2, Order & 43.3 & 46.3 & 49.7 & & \\
\rowcolor{gray!12}
VC-YC2, \method{} & 46.2 & 48.6 & 52.4 & & \\
\bottomrule
\end{tabular}
\end{table}

\section{Qualitative Examples}
\label{sec:supp_qualitative}

\begin{figure*}[tp]
\centering
\includegraphics[width=0.92\textwidth]{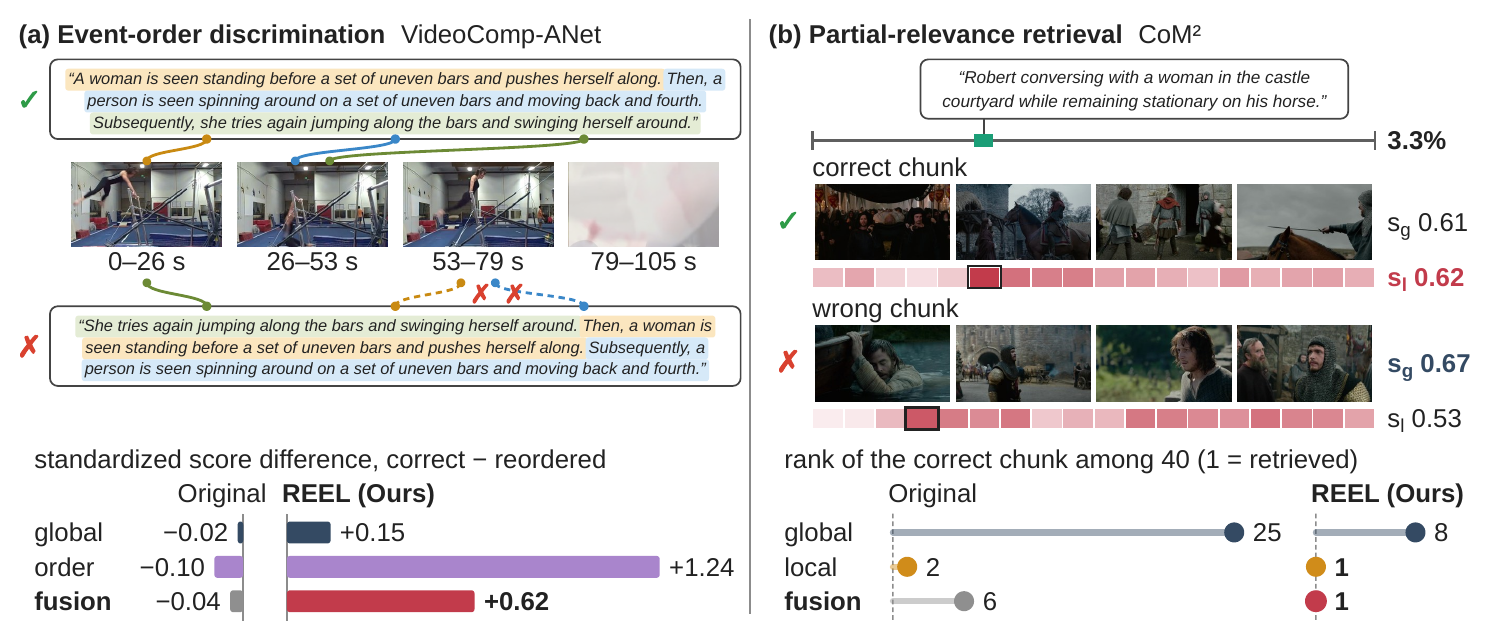}\par\vspace{3pt}
\includegraphics[width=0.92\textwidth]{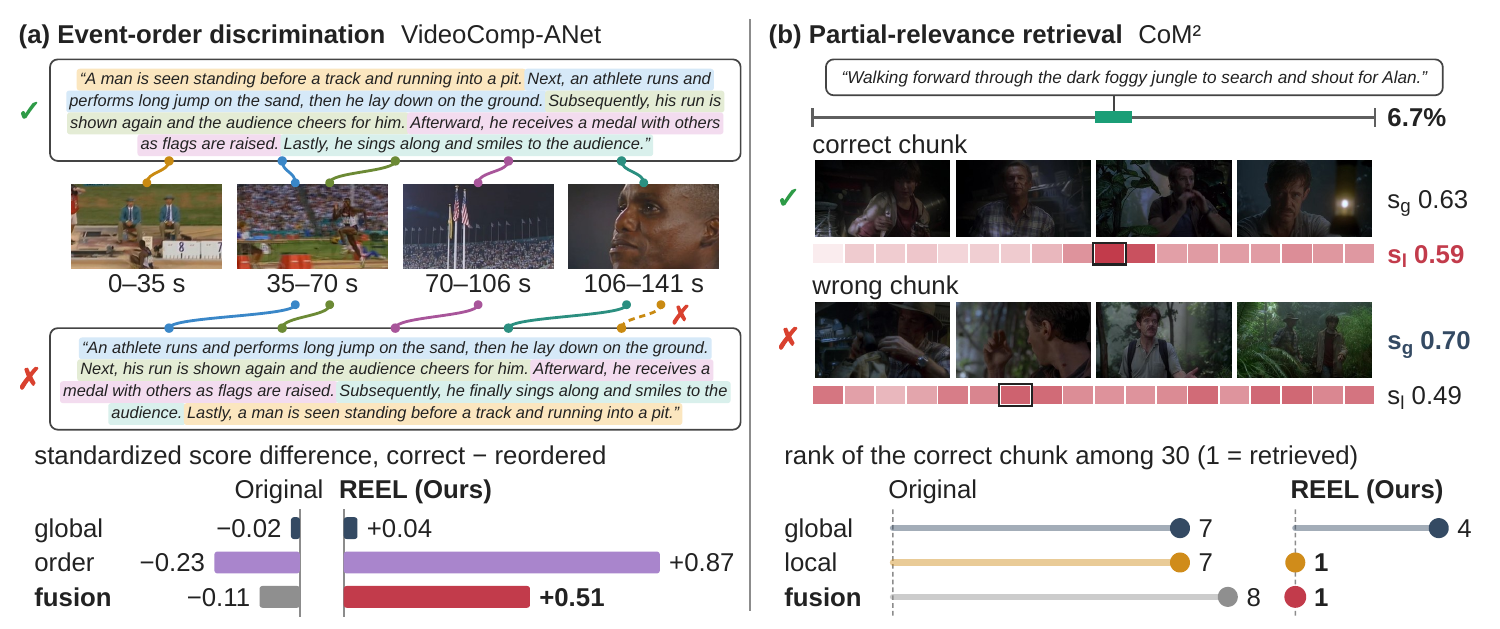}\par\vspace{3pt}
\includegraphics[width=0.92\textwidth]{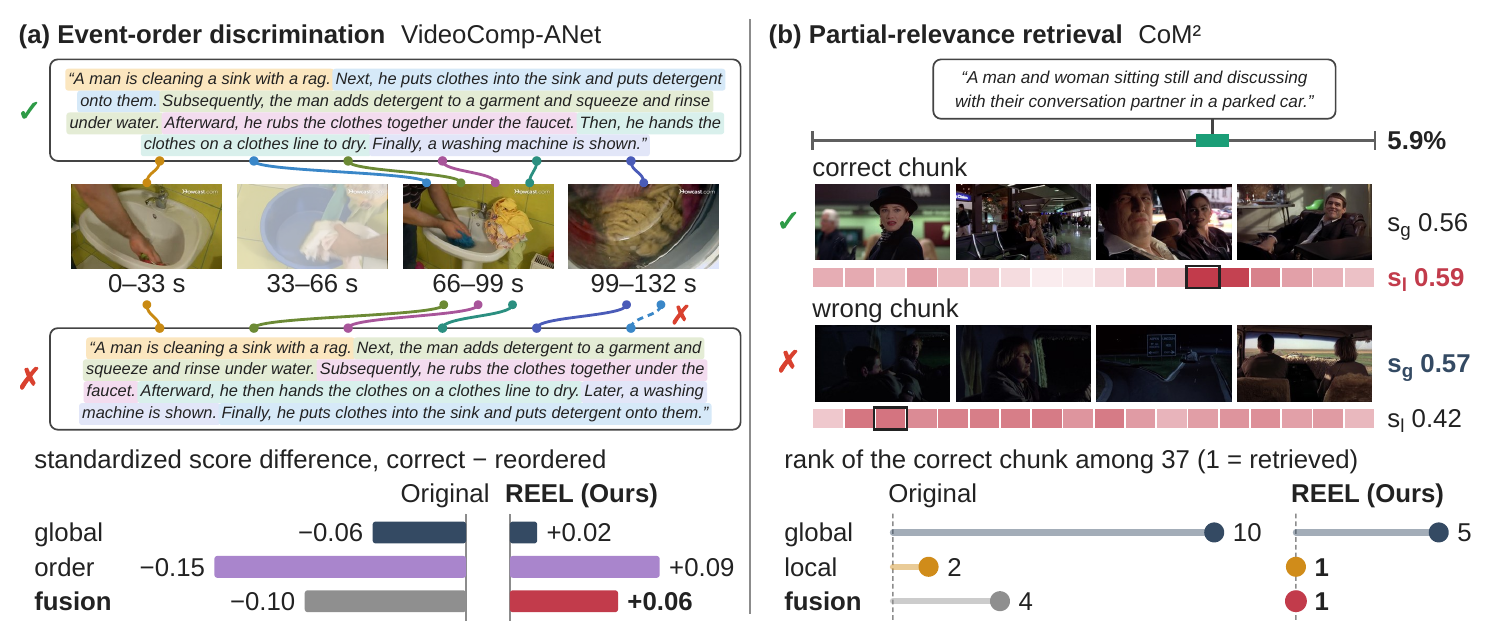}
\caption{Additional qualitative examples of \method{} with WeMM 2B. (a) Event-order discrimination on VideoComp-ANet: bars show standardized correct-minus-reordered similarity differences. (b) Partial-relevance retrieval on CoM$^2$: segment colors and $s_\mathrm{g}$ and $s_\mathrm{l}$ use the trained embedder, and outlines mark maximum local similarity. Percentages indicate the annotated query duration within the correct chunk divided by the chunk duration, and the rank plots show the rank of the correct chunk.}
\label{fig:qual_supp_wemm}
\end{figure*}

\begin{figure*}[tp]
\centering
\includegraphics[width=0.92\textwidth]{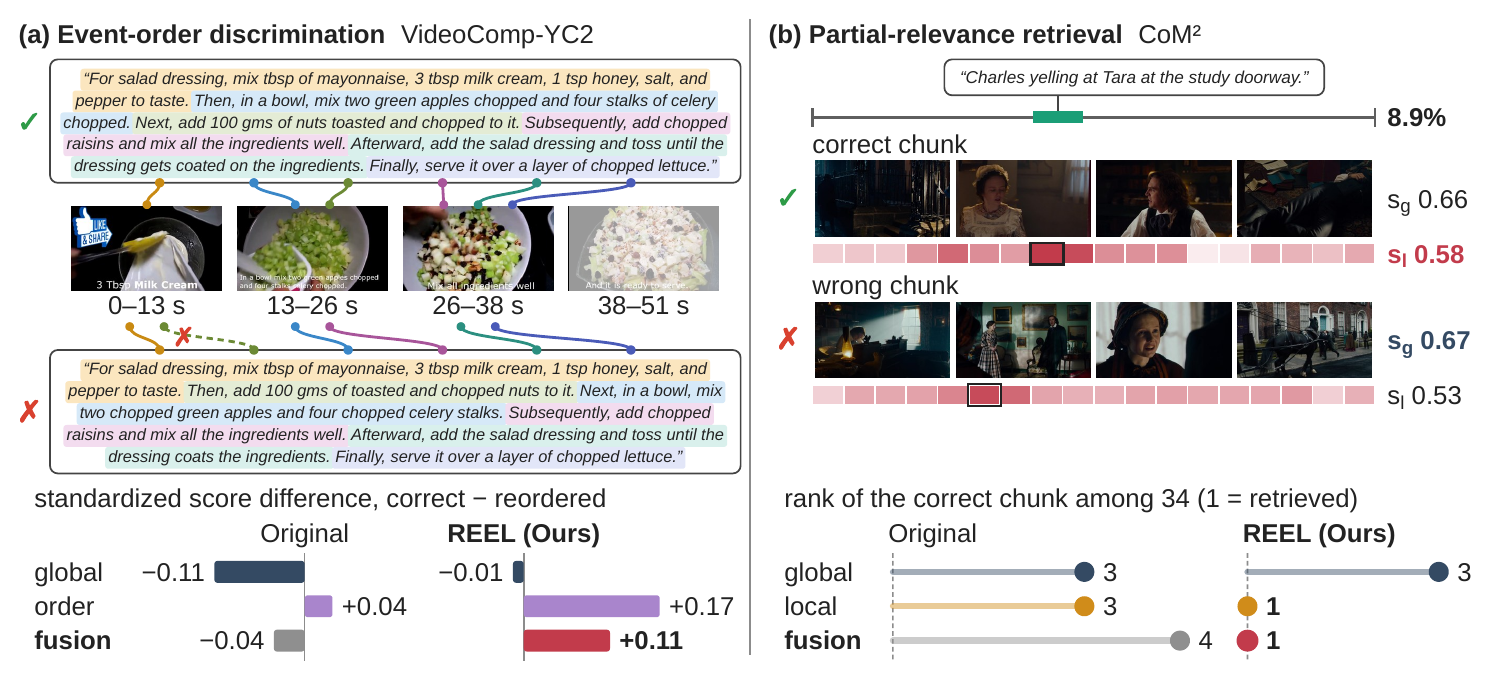}\par\vspace{4pt}
\includegraphics[width=0.92\textwidth]{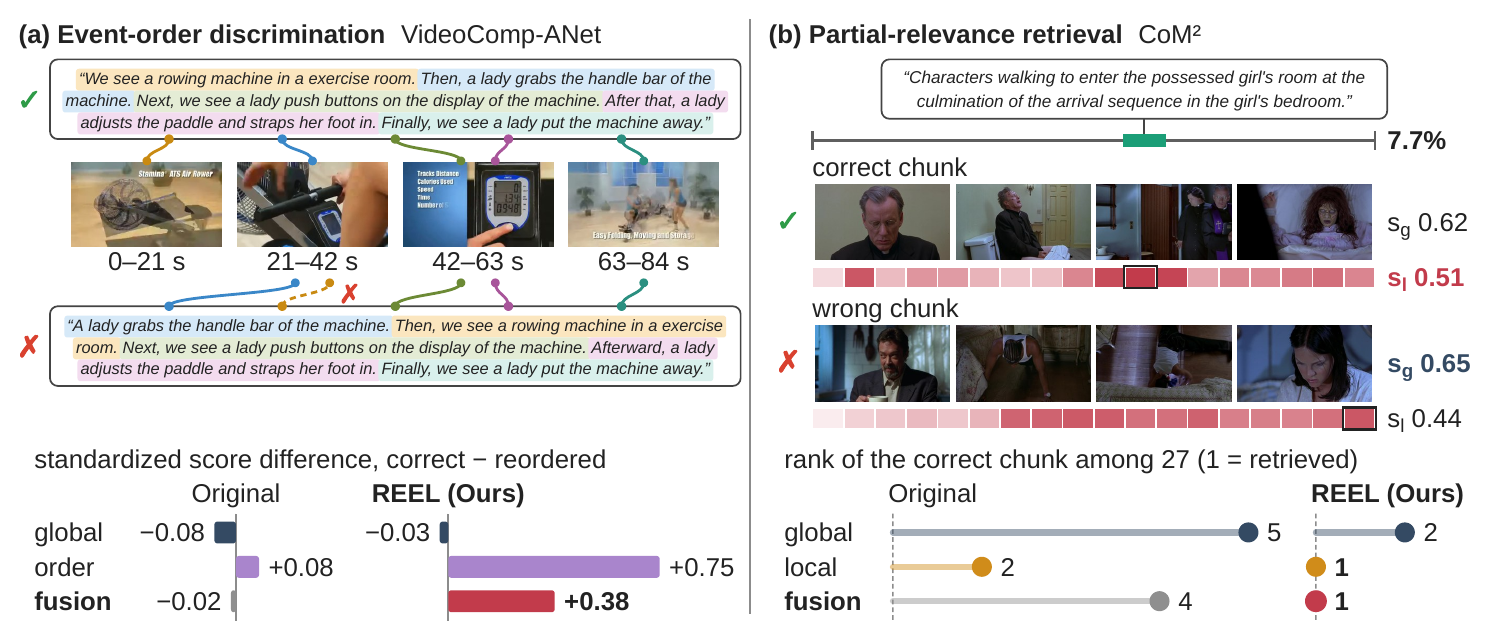}\par\vspace{4pt}
\includegraphics[width=0.92\textwidth]{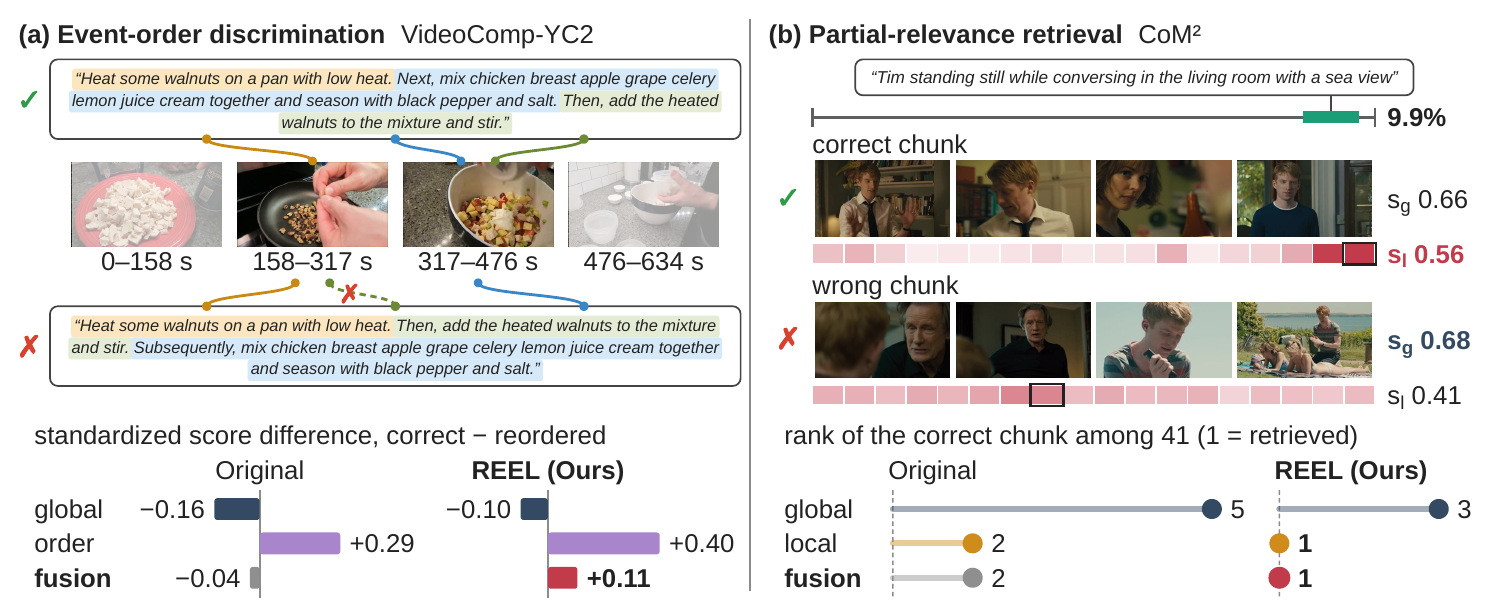}
\caption{Further qualitative examples of \method{} with WeMM 2B, in the format of \cref{fig:qual_supp_wemm}. The event-order examples are from VideoComp-YC2 (top and bottom) and VideoComp-ANet (middle).}
\label{fig:qual_supp_wemm_more}
\end{figure*}

\begin{figure*}[tp]
\centering
\includegraphics[width=0.92\textwidth]{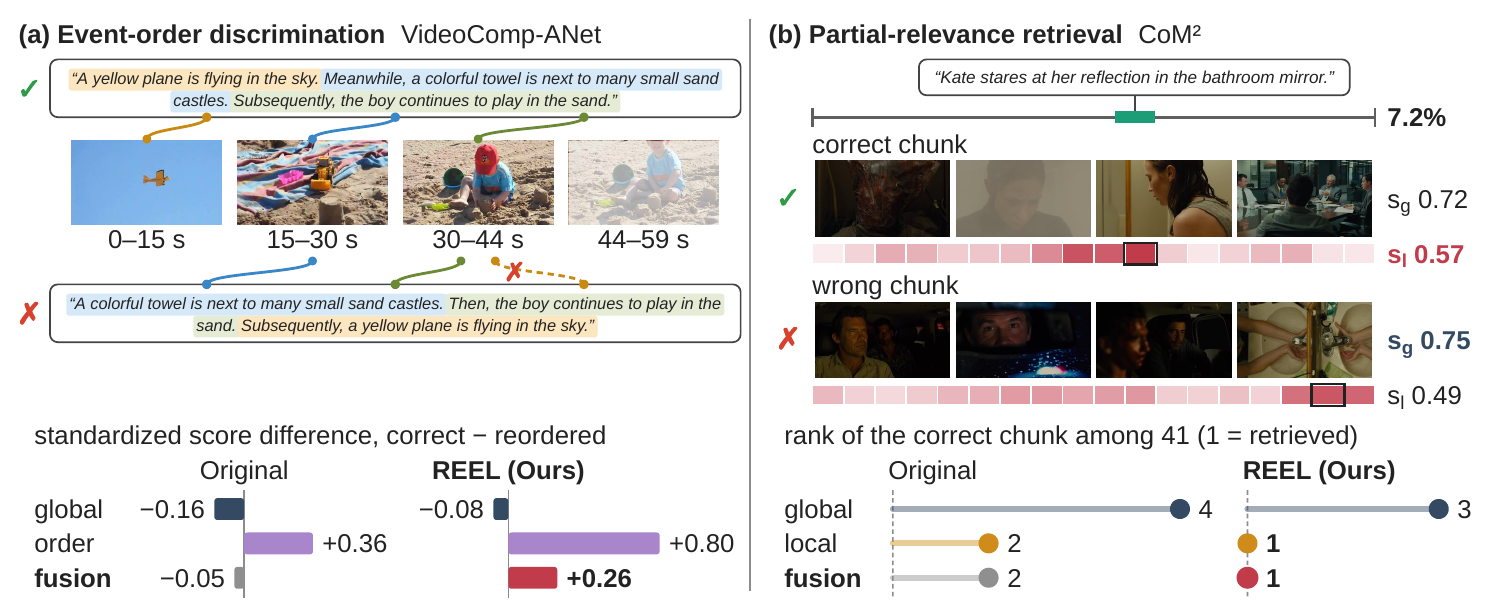}\par\vspace{4pt}
\includegraphics[width=0.92\textwidth]{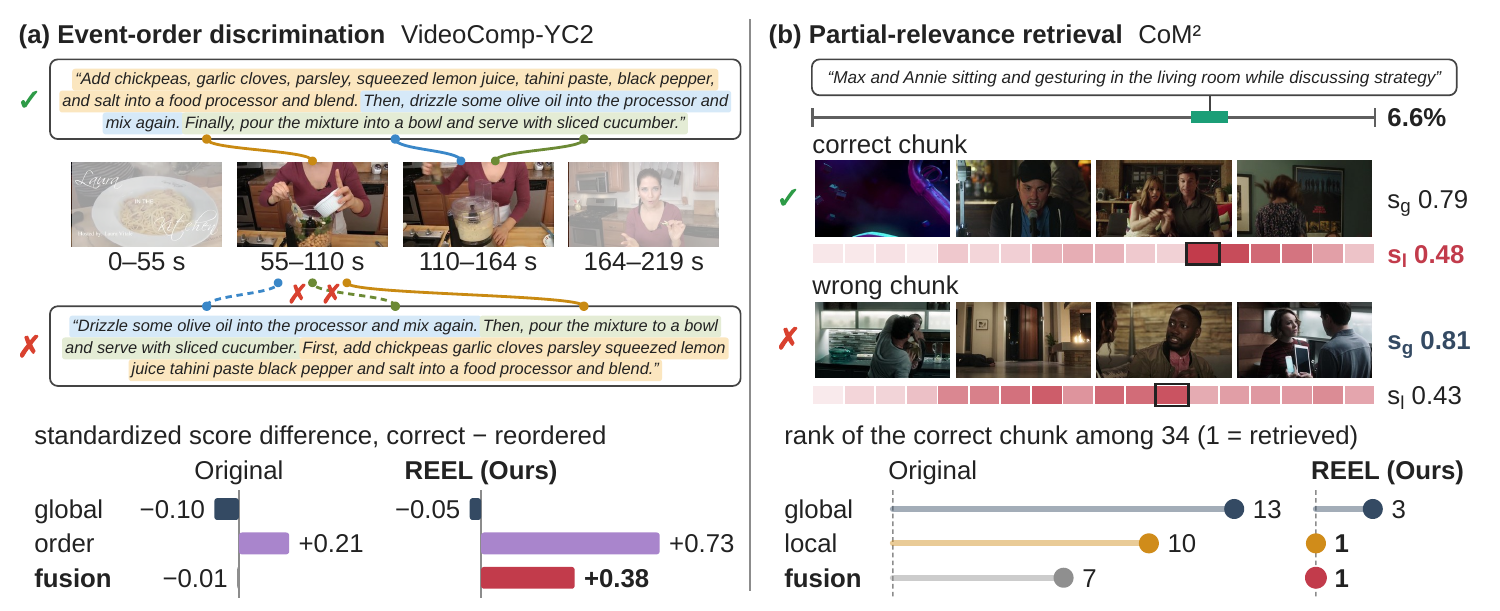}\par\vspace{4pt}
\includegraphics[width=0.92\textwidth]{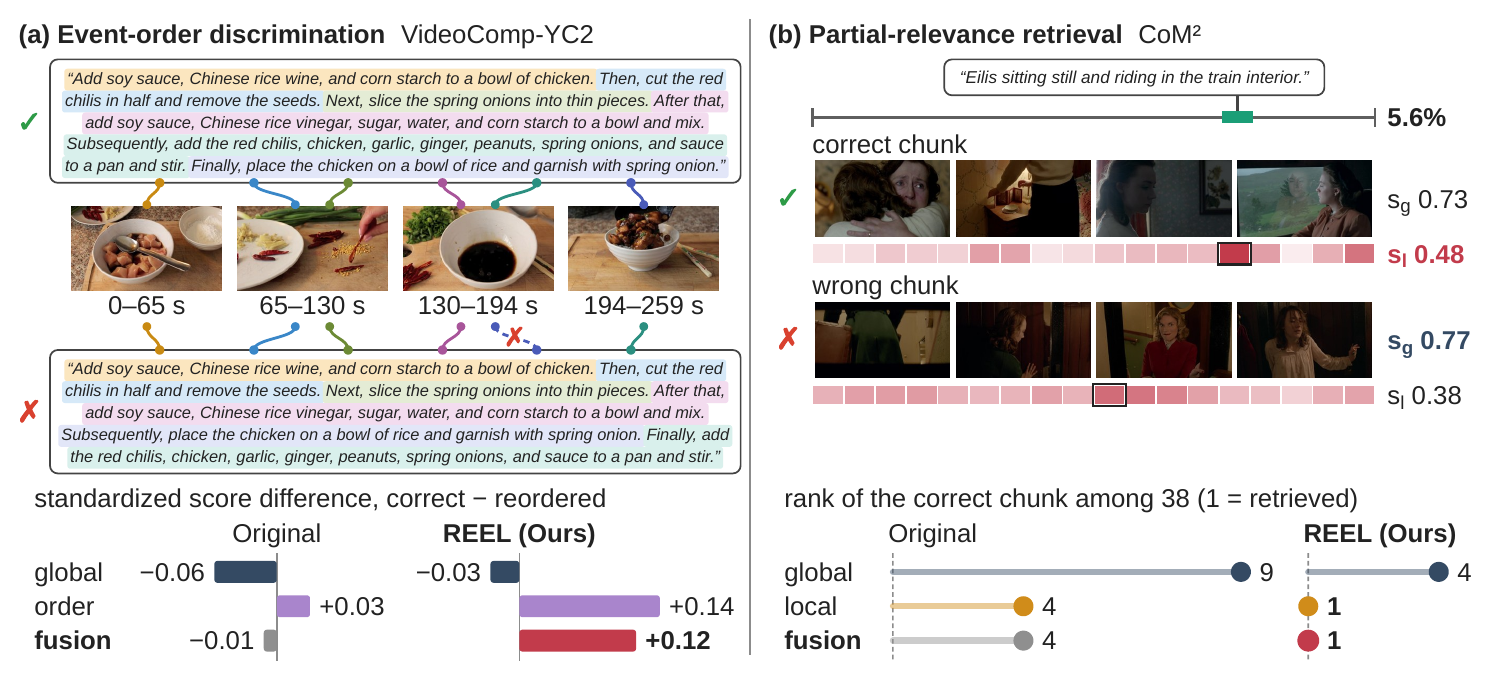}
\caption{Additional qualitative examples of \method{} with Qwen 2B, in the format of \cref{fig:qual_supp_wemm}. The event-order examples are from VideoComp-ANet (top) and VideoComp-YC2 (middle and bottom).}
\label{fig:qual_supp_qwen}
\end{figure*}

\begin{figure*}[tp]
\centering
\includegraphics[width=0.92\textwidth]{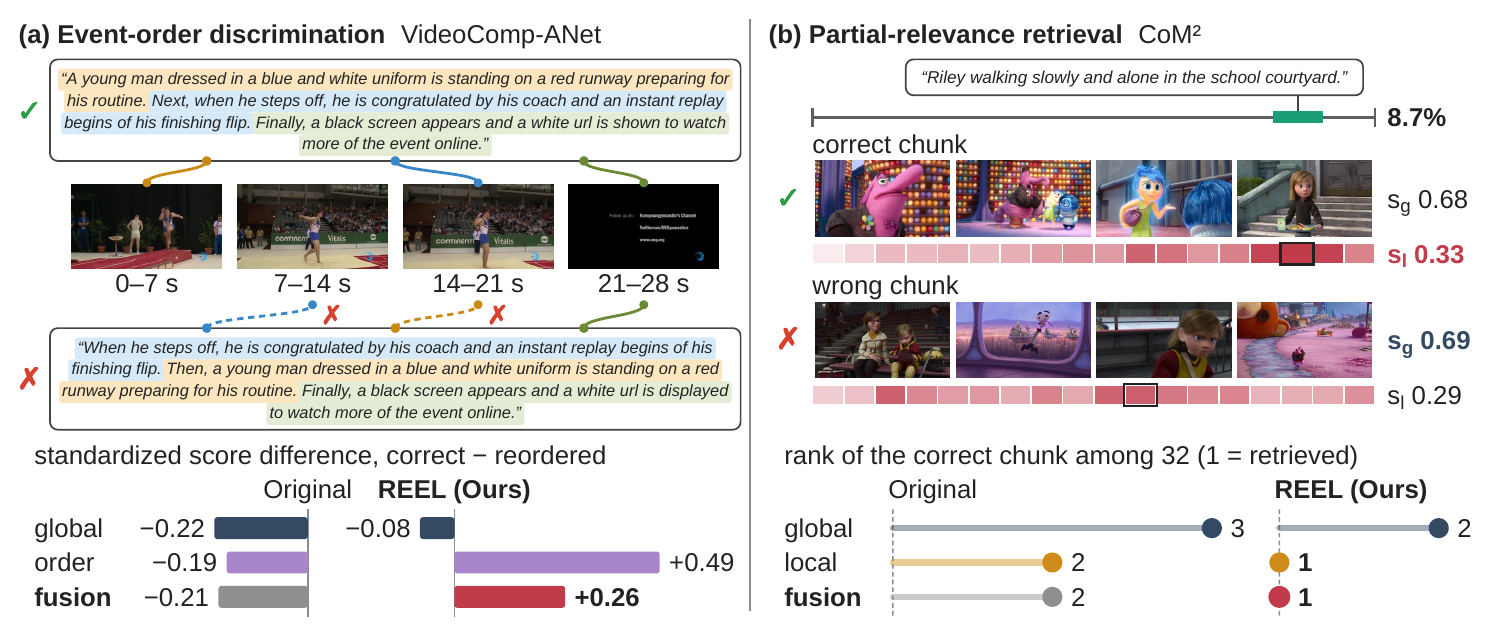}\par\vspace{4pt}
\includegraphics[width=0.92\textwidth]{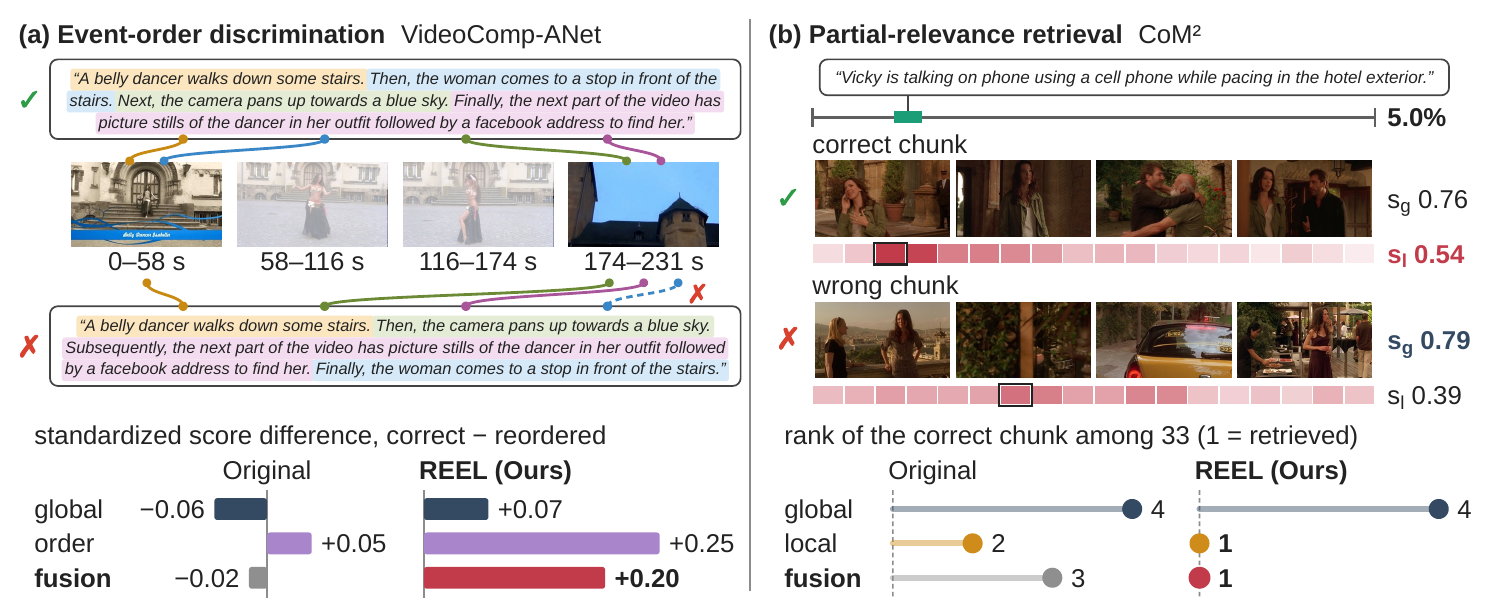}\par\vspace{4pt}
\includegraphics[width=0.92\textwidth]{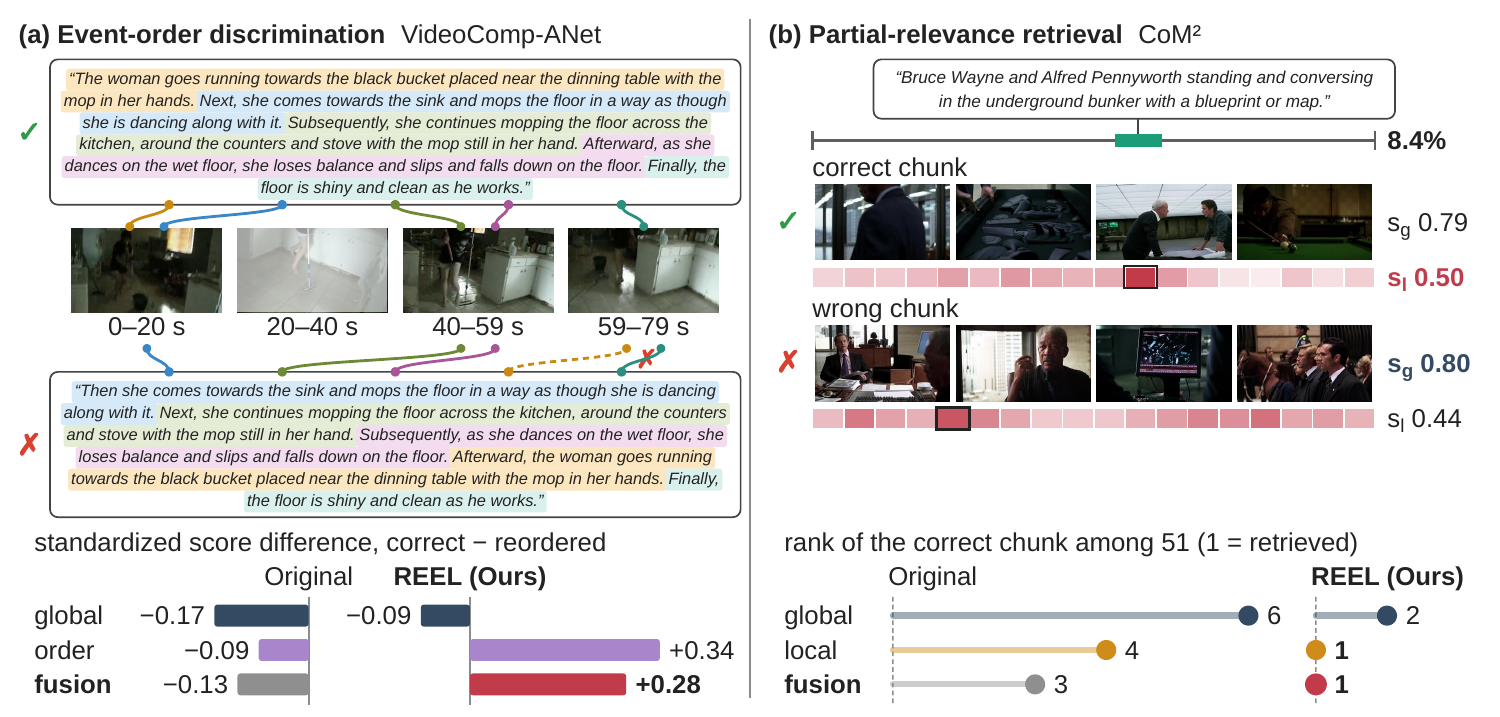}
\caption{Further qualitative examples of \method{} with Qwen 2B, in the format of \cref{fig:qual_supp_wemm}. The event-order examples are from VideoComp-ANet.}
\label{fig:qual_supp_qwen_more}
\end{figure*}

\cref{fig:qual_supp_wemm,fig:qual_supp_wemm_more,fig:qual_supp_qwen,fig:qual_supp_qwen_more} show six additional examples each for WeMM 2B and Qwen 2B in the layout of \cref{fig:qualitative}.
In the event-order examples, the trained order similarity favors the correct description, and fusion reverses the original global decision.
In the partial-relevance examples, trained local similarity ranks the correct chunk first even when trained global similarity does not.
In all twelve, the query covers less than 10\% of the correct chunk, the low-coverage regime in which global similarity is weakest (\cref{sec:supp_coverage}).
In each figure, the Original and \method{} columns use the original and trained embedders, respectively, and the fusion row applies adaptive similarity fusion to each.
These cases illustrate how order and local similarities resolve specific failures of global similarity.

\begin{figure*}[tp]
\centering
\includegraphics[width=\textwidth]{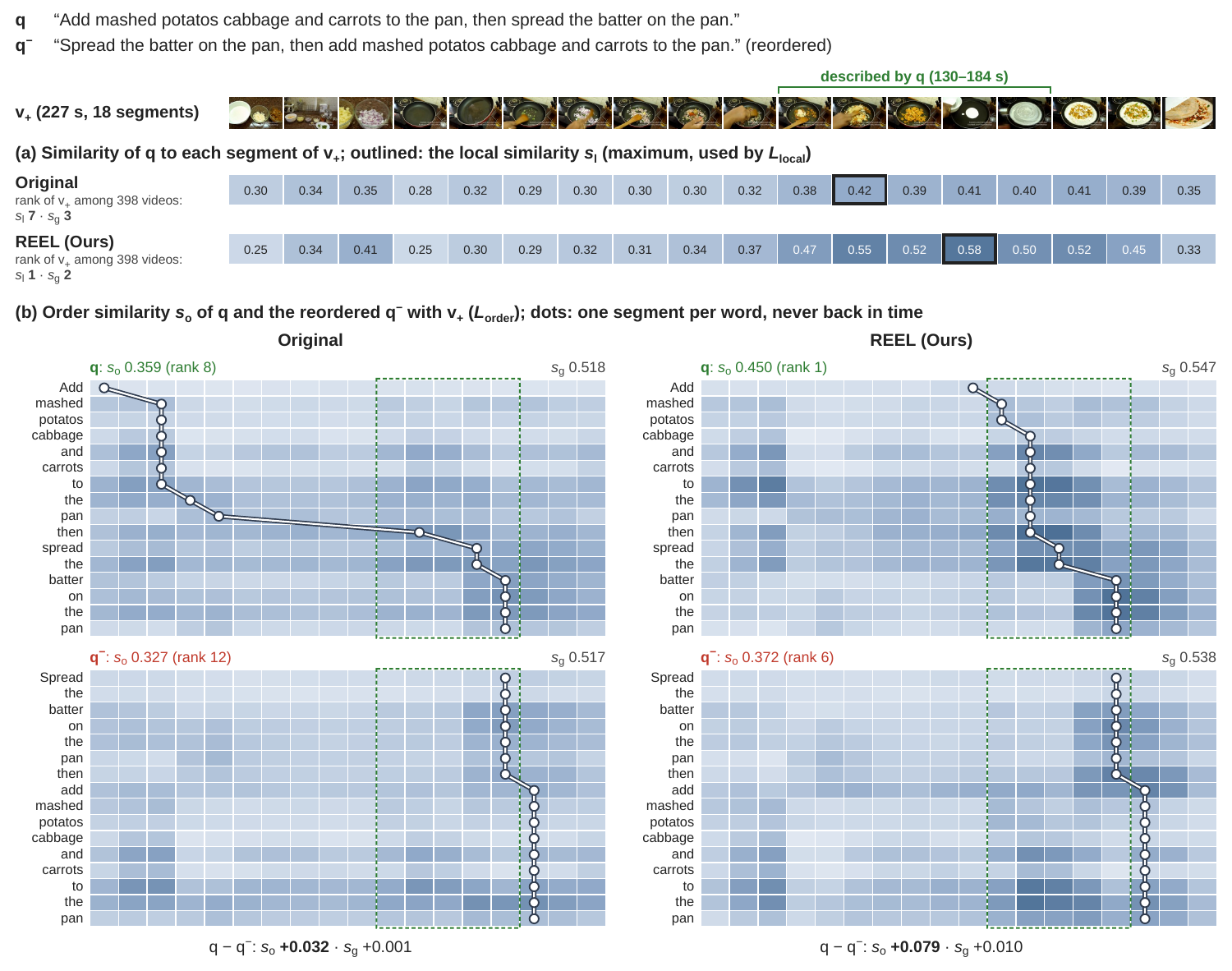}
\caption{Order-similarity alignment with WeMM 2B on a YouCook2 validation video. The query $q$ joins consecutive step annotations of the video in their annotated order, and the reordered query $q^-$ reverses the steps. (a) Similarity of $q$ to each segment of the video. The outlined cell is local similarity $s_\mathrm{l}$, and ranks are among the 398 YouCook2 validation videos. (b) Similarity between each word of $q$ (top) or $q^-$ (bottom), averaged over its tokens, and each video segment. Dots mark the segment that order similarity $s_\mathrm{o}$ matches to the last token of each word. Matched segments never move backward in time. The dashed box marks the annotated time of the steps in $q$. The Original and \method{} columns use the original and trained embedders, without fusion.}
\label{fig:qual_order_1}
\end{figure*}

\begin{figure*}[tp]
\centering
\includegraphics[width=\textwidth]{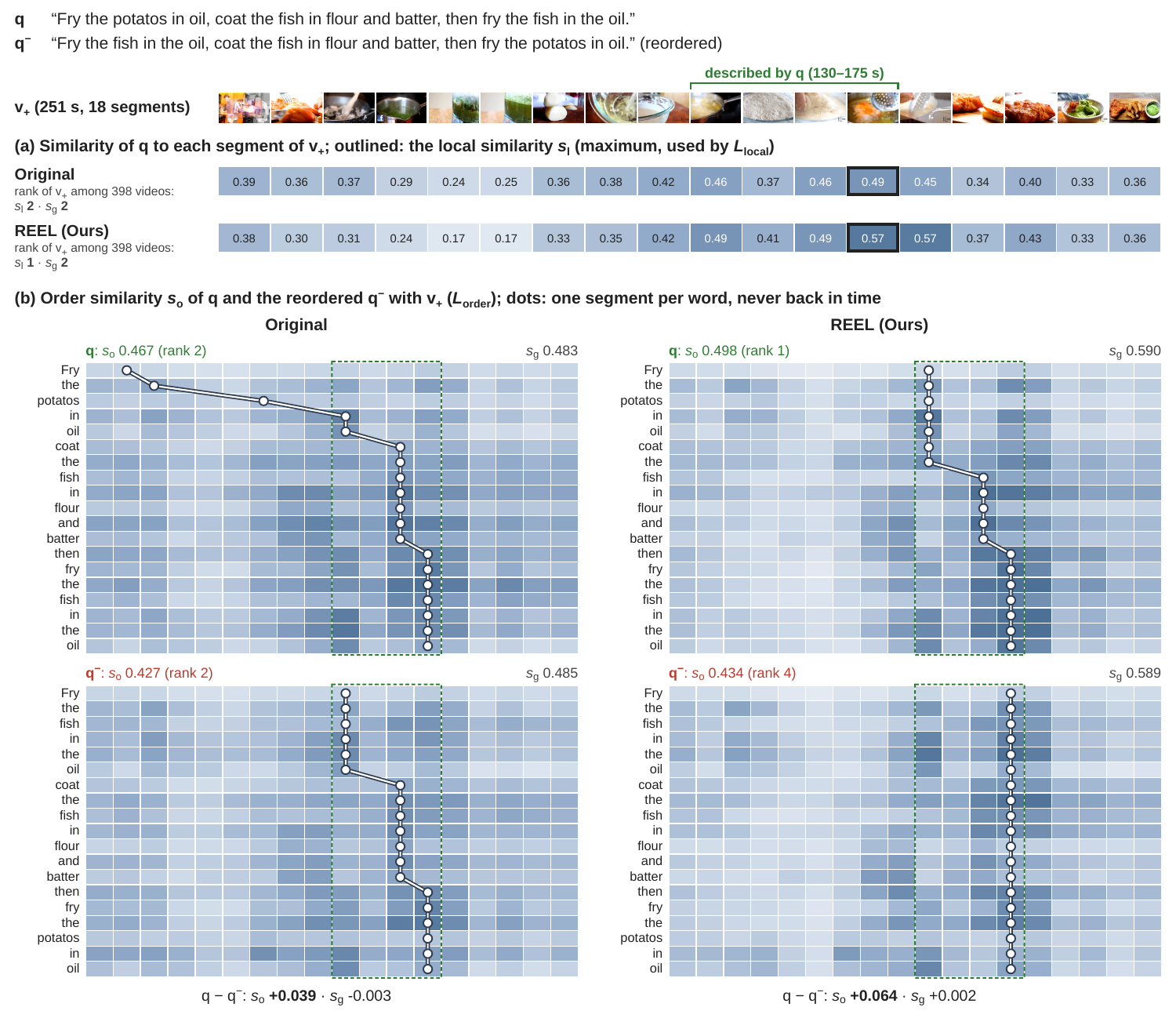}
\caption{Order-similarity alignment with WeMM 2B on a second YouCook2 validation video, in the format of \cref{fig:qual_order_1}.}
\label{fig:qual_order_2}
\end{figure*}

\begin{figure*}[tp]
\centering
\includegraphics[width=\textwidth]{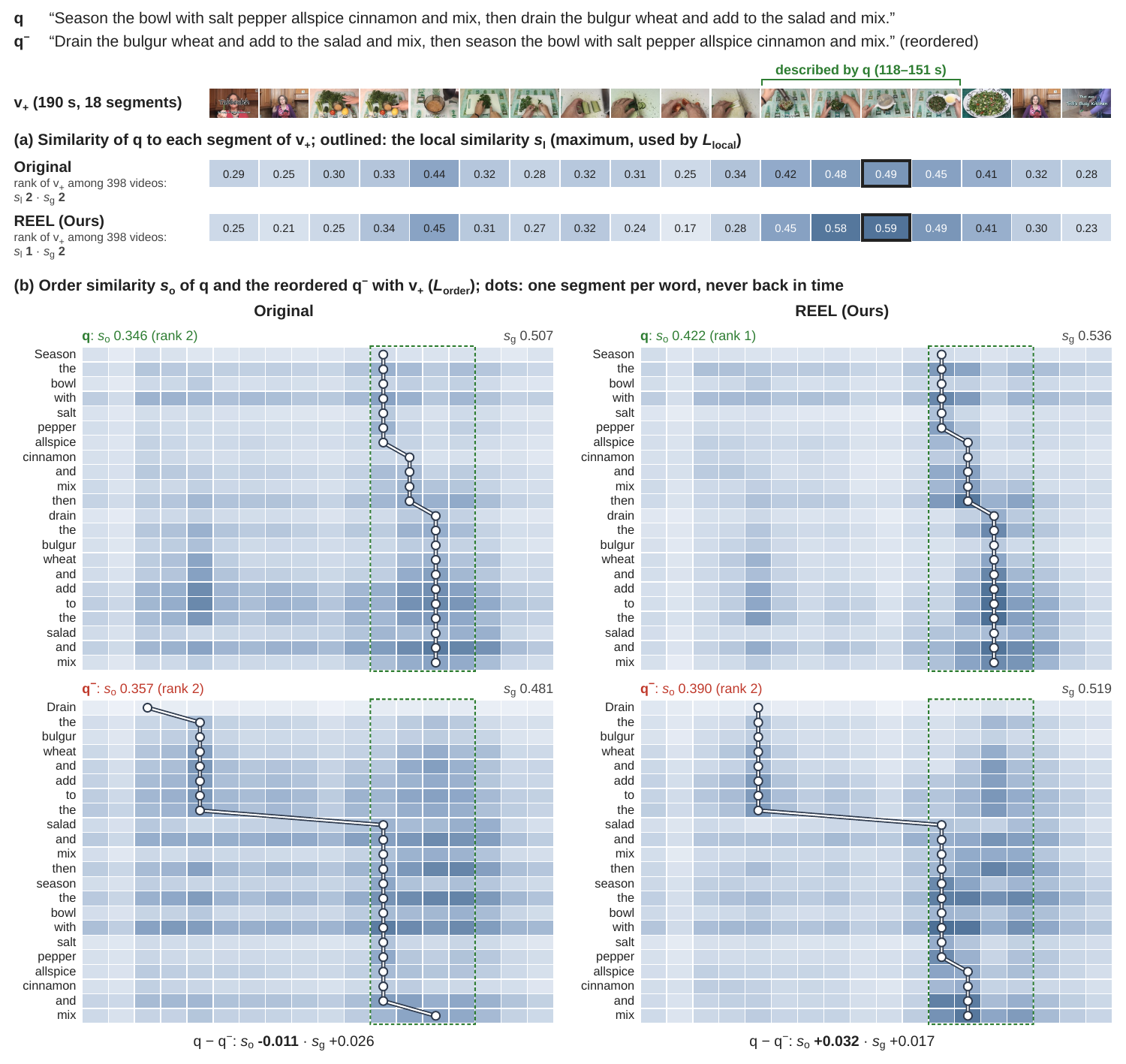}
\caption{Order-similarity alignment with WeMM 2B on a third YouCook2 validation video, in the format of \cref{fig:qual_order_1}.}
\label{fig:qual_order_3}
\end{figure*}

\begin{figure*}[tp]
\centering
\includegraphics[width=\textwidth]{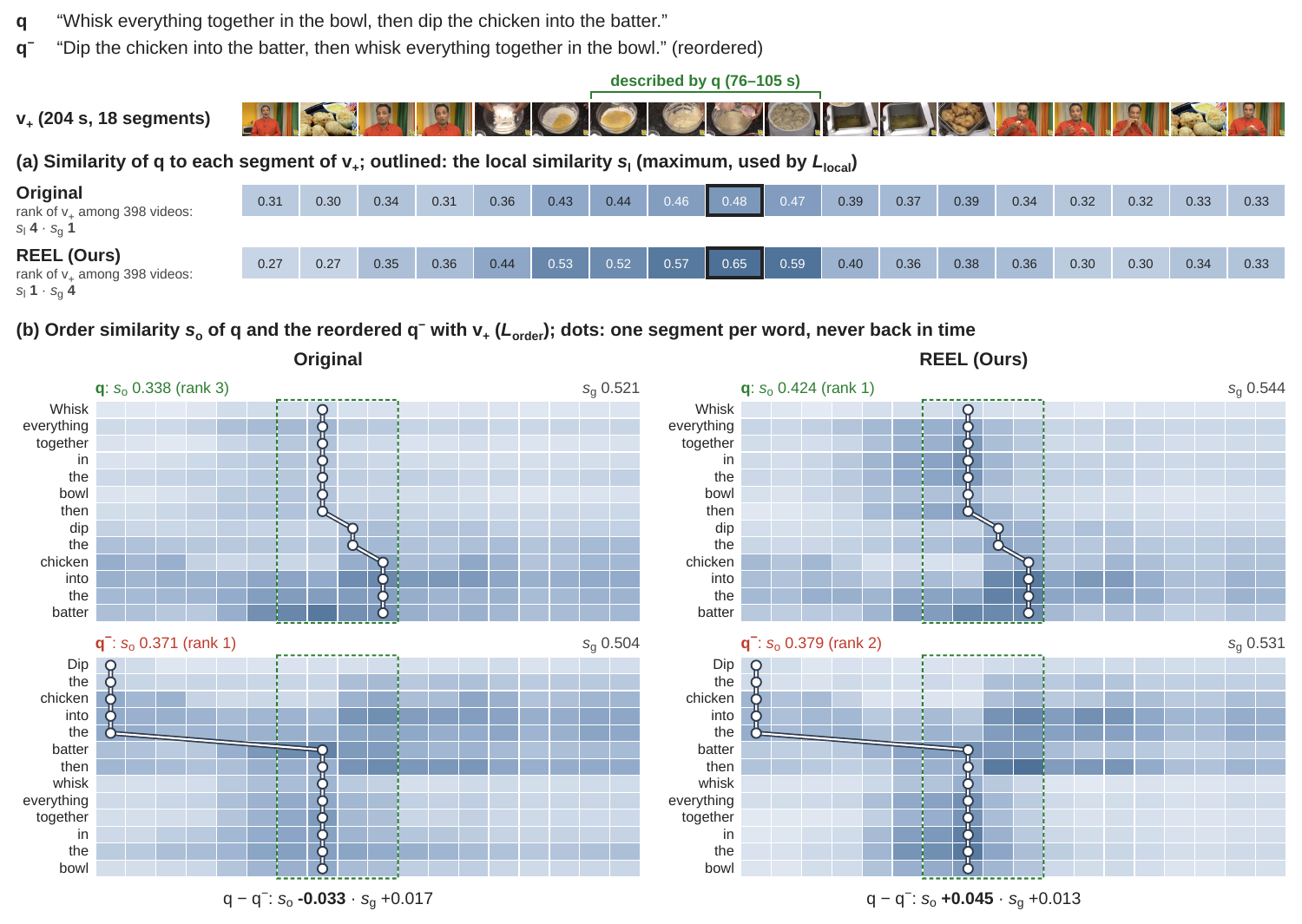}
\caption{Order-similarity alignment with WeMM 2B on a fourth YouCook2 validation video, in the format of \cref{fig:qual_order_1}.}
\label{fig:qual_order_4}
\end{figure*}

\cref{fig:qual_order_1,fig:qual_order_2,fig:qual_order_3,fig:qual_order_4} show the alignment behind order similarity with WeMM 2B on YouCook2 validation videos, without fusion.
Each query joins consecutive step annotations of one video, and the reordered query reverses the steps.
In all four examples, the trained embedder ranks the video first by order similarity for the correct query and widens the order-similarity margin between the correct and reordered queries, for example from $+0.032$ to $+0.079$ in \cref{fig:qual_order_1}.
In \cref{fig:qual_order_3,fig:qual_order_4}, the original embedder even prefers the reordered query, which the trained embedder corrects.
In \cref{fig:qual_order_1,fig:qual_order_2}, the original alignment matches the first words of the correct query to segments well before the annotated steps, whereas the trained alignment places all words but at most one within them.

\section{Computational Cost}
\label{sec:supp_efficiency}
\begin{table}[t]
\centering
\caption{Efficiency with Qwen 2B (top) and WeMM 2B (bottom) on the ActivityNet Captions val1 gallery of 4,917 videos (RTX 6000 Ada GPU, bfloat16, batch size 1). Total latency adds query encoding to scoring and excludes offline video indexing. Peak memory includes the embedder (3.96\,GiB for Qwen and 5.23\,GiB for WeMM). $^\dagger$SMART's token index does not fit on one GPU, so it is measured in six parts and its peak memory is estimated (\cref{sec:supp_efficiency}).}
\label{tab:exp_efficiency_full}
\small
\newcommand{\effhead}{Method & \shortstack{Index\\GiB} & \shortstack{Scoring\\ms/query} & \shortstack{Total latency\\p50 / p95 ms} & \shortstack{Peak\\GiB} \\}
\newcommand{\effqwen}{%
Qwen3-VL-Emb. & 0.02 & 0.03 & 25.6 / 26.2 & 5.49 \\
Global + local & 0.23 & 0.90 & 26.5 / 27.1 & 5.49 \\
SMART$^\dagger$ & 147.88 & 541.51 & 567.0 / 766.3 & 152.40 \\
Global + order & 0.23 & 1.47 & 27.1 / 29.1 & 5.61 \\
\rowcolor{gray!12}
\method{} & 0.23 & 2.46 & 28.1 / 29.6 & 5.61 \\}
\newcommand{\effwemm}{%
WeMM & 0.02 & 0.03 & 61.5 / 64.0 & 6.59 \\
Global + local & 0.23 & 0.90 & 62.4 / 64.8 & 6.59 \\
Global + order & 0.23 & 1.48 & 62.9 / 66.5 & 6.72 \\
\rowcolor{gray!12}
\method{} & 0.23 & 2.48 & 63.9 / 67.1 & 6.72 \\}
\setlength{\tabcolsep}{0pt}
\settowidth{\dimen255}{\begin{tabular}{lcccc}\effhead\effqwen\effwemm\end{tabular}}
\setlength{\tabcolsep}{\dimexpr(\columnwidth-\dimen255)/10\relax}
\begin{tabular}{lcccc}
\toprule
\effhead
\midrule
\effqwen
\midrule
\effwemm
\bottomrule
\end{tabular}
\end{table}

We quantify the inference cost of adding local and order similarities to global retrieval.
At inference, each video and each query is encoded once, as with the original embedder.
The index stores $1 + K$ vectors per video. For a query with $n$ tokens, each candidate requires $1 + K + nK$ dot products (one for global similarity, $K$ for local similarity, and $nK$ between query tokens and video segments for order similarity) and an $O(nK)$ alignment.
On the 4,917-video ActivityNet gallery, combining the three similarities increases median online latency from 25.6 to 28.1\,ms per query with Qwen 2B and from 61.5 to 63.9\,ms with WeMM 2B (\cref{tab:exp_efficiency_full}).
Storing video segment representations increases index size from 0.02 to 0.23\,GiB for both backbones, while peak GPU memory rises from 5.49 to 5.61\,GiB with Qwen 2B and from 6.59 to 6.72\,GiB with WeMM 2B.
\method{} thus adds only 2.4--2.5\,ms per query and 0.21\,GiB of index storage to either original embedder, whereas SMART, which stores every video token, requires a 147.88\,GiB index and 567.0\,ms per query with Qwen 2B.
Restricting fusion to the top 10 candidates (\cref{sec:supp_shortlist}) bounds the additional local and order computation per query, so only global scoring grows with the gallery, as with the original embedder.
With the ActivityNet index tiled to 100,000 videos, scoring all candidates takes 86.2\,ms per query, whereas global scoring of all candidates takes 1.0\,ms and fusion over 1,000 candidates already takes under 2\,ms.

Timings follow one warm-up pass over the queries.
With Qwen 2B, offline video encoding takes 1.41\,s per video for all methods with 1\,fps input (112 frames on average), excluding decoding and averaged over the gallery.
One query forward (25.6\,ms with Qwen 2B and 61.5\,ms with WeMM 2B) provides the global embedding and token states for all configurations.
Scoring includes similarity computation, alignment, standardization, and fusion with the index resident on the GPU.
SMART's token index (7,883 tokens per video) is measured in six parts. Its scoring time sums the parts, assuming full GPU residency and excluding host--device transfer, and its peak memory is the estimated requirement for the embedder, full index, and scoring buffers.

\section{Limitations and Broader Impact}
\label{sec:supp_limitations}

\paragraph{Limitations.}
Order similarity can misalign descriptions when the order in which events are mentioned differs from their chronological order.
Outside YouCook2 paragraphs, clip and paragraph retrieval changes little, with small decreases such as on DiDeMo (\cref{tab:exp_general}).
The generated movie descriptions used for training may contain errors or biases of the description model.

\paragraph{Broader impact.}
More accurate retrieval of brief moments and event sequences makes long video collections easier to search, but could also make it easier to locate specific people or activities in large video archives, including for surveillance.



\end{document}